\documentclass{article} 
\usepackage{arxiv,times}

\usepackage[utf8]{inputenc}  
\usepackage[T1]{fontenc}     
\usepackage{hyperref}
\usepackage{url}
\usepackage{booktabs}
\usepackage{amsmath}
\usepackage{amssymb}
\usepackage{amsfonts}
\usepackage{amsthm}
\usepackage{graphicx}
\usepackage{xcolor}
\usepackage{multirow}
\usepackage{nicefrac}
\usepackage{microtype}
\usepackage{booktabs}
\usepackage{makecell}
\usepackage{siunitx}
\usepackage{adjustbox}
\usepackage{wrapfig} 
\usepackage{subcaption}
\usepackage{tikz}
\usetikzlibrary{positioning, arrows.meta, calc}
\newtheorem{theorem}{Theorem}
\newtheorem{lemma}{Lemma}
\newtheorem{proposition}{Proposition}
\newtheorem{corollary}{Corollary}
\theoremstyle{remark}
\newtheorem{remark}{Remark}

\newcommand{\G}{\mathcal{G}}
\newcommand{\V}{\mathcal{V}}
\newcommand{\Edge}{\mathcal{E}}
\newcommand{\R}{\mathbb{R}}
\newcommand{\hh}{\tilde{h}}
\newcommand{\Emug}{E^{\sigma^2}}

\title{Molecular Uncertainty Gradients:\\ Exact Decomposition of Predictive Variance Onto Molecular Substructures}

\author{Łukasz Janisiów$^{1,2}$, Anna Bielawska$^{3}$, Aneta Pawelec$^{4,5}$, Bartosz Zieliński$^{1,6}$ \& Tomasz Danel$^{7,*}$ \\
$^1$ Faculty of Mathematics and Computer Science, Jagiellonian University, Kraków, Poland\\
$^2$ Doctoral School of Exact and Natural Sciences, Jagiellonian University, Kraków, Poland \\
$^3$ IDEAS Research Institute, Warsaw, Poland \\
$^4$ Institute of Applied Computer Science, Lodz University of Technology, Łódź, Poland \\
$^5$ Akces NCBR, Warsaw, Poland \\
$^6$ Jagiellonian Center for Artificial Intelligence, Jagiellonian University, Kraków, Poland \\
$^7$ Faculty of Chemistry, Jagiellonian University, Kraków, Poland\\
$^*$ \texttt{tomasz.danel@uj.edu.pl}
}

\iclrfinalcopy 

\begin{document}

\maketitle

\begin{abstract}
 Most explainability methods for molecular property prediction target predictions rather than uncertainty. Techniques for localizing predictive uncertainty to specific substructures remain comparatively underdeveloped, limiting our ability to identify which substructures drive uncertainty and which chemical patterns the model has not learned reliably. We present Molecular Uncertainty Gradients (MUG), a method that distributes a model's epistemic uncertainty, estimated as the variance across ensemble predictions, over the atoms of a molecule. By differentiating this variance with respect to intermediate atom representations, MUG computes signed atom-level contributions that sum exactly to the molecule’s predictive variance, up to a fixed constant. These attributions can be aggregated over any group of atoms using a single backward pass. MUG requires no retraining and works with the dropout-based uncertainty estimates already standard in practice. We show that MUG localizes uncertainty to molecular substructures absent from the training data. Across six molecular property prediction benchmarks, MUG is as faithful under occlusion as the best attribution we tested, and its decomposition holds. Crucially, masking the features of its highest-ranked atoms reduces model uncertainty substantially more than masking other fragments. We further demonstrate that MUG’s fragment-level uncertainty attributions can guide iterative library design toward compounds with favorable docking scores. Together, these results establish MUG as a complete and faithful approach to localizing predictive uncertainty, with practical applications in uncertainty-guided molecular design.
\end{abstract}

\section{Introduction}

Machine learning models for molecular property prediction are frequently applied to
out-of-distribution molecules in tasks such as virtual screening, generative design, and
multiparameter optimization. Standard uncertainty quantification (UQ) addresses this by
providing a predictive variance alongside each prediction. While useful, a single molecule-level
scalar is coarse: it signals that a prediction is uncertain, but cannot identify \emph{which}
substructure is responsible. Pinpointing the source of uncertainty is essential in practice---it
tells medicinal chemists which R-groups to modify, helps data curators select informative
fragments for training, and enables fragment-based active learning algorithms to select candidate
substructures efficiently.

Existing explainable AI (XAI) methods do not address this problem directly. Gradient-based
attribution methods for graph neural networks \citep{8954227, simonyan2014deep, Selvaraju_2019}
explain \emph{predictions} rather than uncertainties. Applying attribution to the predictive mean
highlights features that drive the target output value, not those that cause ensemble
\emph{disagreement}; as we show empirically (\S\ref{sec:distinct}), these two perspectives rank
atoms differently. While \citet{yang2023explainable} introduced an atom-level uncertainty
decomposition, their approach is restricted to a specific deep-ensemble architecture with dual
mean-variance outputs, lacks mathematical completeness guarantees, and offers no quantitative
ground-truth validation.

\begin{wrapfigure}{r}{0.46\textwidth}
    \vspace{-1em}
    \centering
    \resizebox{\linewidth}{!}{
        \usetikzlibrary{positioning, arrows.meta, shapes.geometric, calc, backgrounds}

\definecolor{deepblue}{RGB}{43, 76, 126}
\definecolor{crispgray}{RGB}{60, 70, 85}
\definecolor{warmcoral}{RGB}{232, 106, 106}
\definecolor{softblue}{RGB}{218, 232, 245}

\begin{tikzpicture}[x=1cm, y=1cm, >=Stealth]

    \useasboundingbox (-2.1, -1.8) rectangle (10.1, 9.4);

    \tikzset{
        atom/.style={
            circle, 
            draw=crispgray, 
            fill=white, 
            minimum size=12pt, 
            inner sep=0pt, 
            line width=1.5pt
        },
        bond/.style={
            draw=crispgray, 
            line width=2pt, 
            line cap=round
        },
        double bond/.style={
            draw=crispgray, 
            line width=2pt, 
            double, 
            double distance=3pt, 
            line cap=round
        },
        flow arrow/.style={
            ->, 
            line width=3pt, 
            draw=deepblue
        },
        model box/.style={
            draw=deepblue, 
            fill=softblue, 
            rounded corners=8pt, 
            line width=1.5pt
        }
    }

    \begin{scope}[shift={(-1.0, 6.5)}]
        \node[font=\LARGE\bfseries, text=crispgray, align=center] at (0.5, 2.6) {1. Input Molecule};
        
        \begin{scope}[scale=1.15]
            \node[atom] (a1) at (0, 1.0) {};
            \node[atom] (a2) at (0.86, 0.5) {};
            \node[atom] (a3) at (0.86, -0.5) {};
            \node[atom] (a4) at (0, -1.0) {};
            \node[atom] (a5) at (-0.86, -0.5) {};
            \node[atom] (a6) at (-0.86, 0.5) {};
            \draw[bond] (a1) -- (a2);
            \draw[double bond] (a2) -- (a3);
            \draw[bond] (a3) -- (a4);
            \draw[double bond] (a4) -- (a5);
            \draw[bond] (a5) -- (a6);
            \draw[double bond] (a6) -- (a1);

            \node[atom] (l1) at (-1.7, 1.0) {};
            \draw[bond] (a6) -- (l1);

            \node[atom] (r1) at (1.7, 0.5) {};
            \node[atom] (r2) at (2.4, -0.1) {};
            \node[atom] (r3) at (2.1, -1.0) {};
            \draw[bond] (a2) -- (r1) -- (r2) -- (r3);
        \end{scope}
    \end{scope}

    \draw[flow arrow] (2.5, 6.5) -- (4.6, 6.5);

    \begin{scope}[shift={(7.2, 6.5)}]
        \node[font=\LARGE\bfseries, text=crispgray, align=center] at (0, 2.6) {2. MC Dropout GNN};
        
        \draw[model box, fill=softblue!30] (-1.6, -1.3) rectangle (1.8, 1.5);
        \draw[model box, fill=softblue!60] (-1.9, -1.6) rectangle (1.5, 1.2);
        \draw[model box] (-2.2, -1.9) rectangle (1.2, 0.9);
        
        \node[font=\Large\bfseries, text=deepblue, align=center] at (-0.5, -0.5) {$T$ Stochastic\\[0.2em]Passes};
    \end{scope}

    \draw[flow arrow] (7.2, 4.3) -- (7.2, 3.2);

    \begin{scope}[shift={(7.2, 0.5)}]
        \node[font=\LARGE\bfseries, text=crispgray, align=center] at (0, 2.2) {3. Global Uncertainty};
        
        \draw[->, line width=1.5pt, crispgray] (-2.5, -1.2) -- (2.8, -1.2) node[right, font=\Large] {$y$};
        
        \draw[line width=2pt, draw=deepblue, fill=softblue, opacity=0.8] 
            plot[domain=-2.4:2.4, samples=50] (\x, {2.5*exp(-1.5*\x*\x) - 1.2}) -- cycle;
            
        \draw[<->, line width=1.5pt, crispgray] (-0.8, -0.3) -- (0.8, -0.3) 
            node[midway, above, font=\LARGE, text=crispgray] {$\sigma^2$};

        \foreach \x in {-1.8, -1.0, -0.5, 0.2, 0.8, 1.5, 2.0} {
            \fill[deepblue] (\x, -1.2) circle (3pt);
        }
    \end{scope}

    \draw[->, dashed, line width=2.5pt, draw=deepblue] (4.9, 0.5) -- (3.0, 0.5);
    
    \node[font=\large\bfseries, text=deepblue, align=center] 
        at (4.15, 1.4) {\Large Trace variance\\[-0.2em] \Large to atoms};

    \begin{scope}[shift={(-1.0, 0.5)}]
        \node[font=\LARGE\bfseries, text=crispgray, align=center] at (0.5, 2.2) {4. Localized Uncertainty\\ Map};
        
        \begin{scope}[scale=1.15] 
            \node[atom] (sa1) at (0, 1.0) {};
            \node[atom] (sa2) at (0.86, 0.5) {};
            \node[atom] (sa3) at (0.86, -0.5) {};
            \node[atom] (sa4) at (0, -1.0) {};
            \node[atom] (sa5) at (-0.86, -0.5) {};
            \node[atom] (sa6) at (-0.86, 0.5) {};
            \draw[bond] (sa1) -- (sa2);
            \draw[double bond] (sa2) -- (sa3);
            \draw[bond] (sa3) -- (sa4);
            \draw[double bond] (sa4) -- (sa5);
            \draw[bond] (sa5) -- (sa6);
            \draw[double bond] (sa6) -- (sa1);

            \node[atom] (sl1) at (-1.7, 1.0) {};
            \draw[bond] (sa6) -- (sl1);

            \node[atom, draw=warmcoral!80!black, line width=2.5pt] (ur1) at (1.7, 0.5) {};
            \node[atom, draw=warmcoral!80!black, line width=2.5pt] (ur2) at (2.4, -0.1) {};
            \node[atom, draw=warmcoral!80!black, line width=2.5pt] (ur3) at (2.1, -1.0) {};
            \draw[bond, draw=warmcoral!80!black, line width=2.5pt] (sa2) -- (ur1);
            \draw[bond, draw=warmcoral!80!black, line width=2.5pt] (ur1) -- (ur2) -- (ur3);

            \begin{pgfonlayer}{background}
                \foreach \r/\op in {0.9/0.15, 0.55/0.3} {
                    \fill[warmcoral, opacity=\op] (ur1) circle (\r);
                    \fill[warmcoral, opacity=\op] (ur2) circle (\r);
                    \fill[warmcoral, opacity=\op] (ur3) circle (\r);
                }
            \end{pgfonlayer}
        \end{scope}
    \end{scope}

\end{tikzpicture}
    }
    \caption{\textbf{Molecular Uncertainty Gradients (MUG).} Using backpropagated gradients with respect to predictive variance to pinpoint which chemical fragments cause model uncertainty.}
    \label{fig:graphical-abstract}
    \vspace{-2em}
\end{wrapfigure}
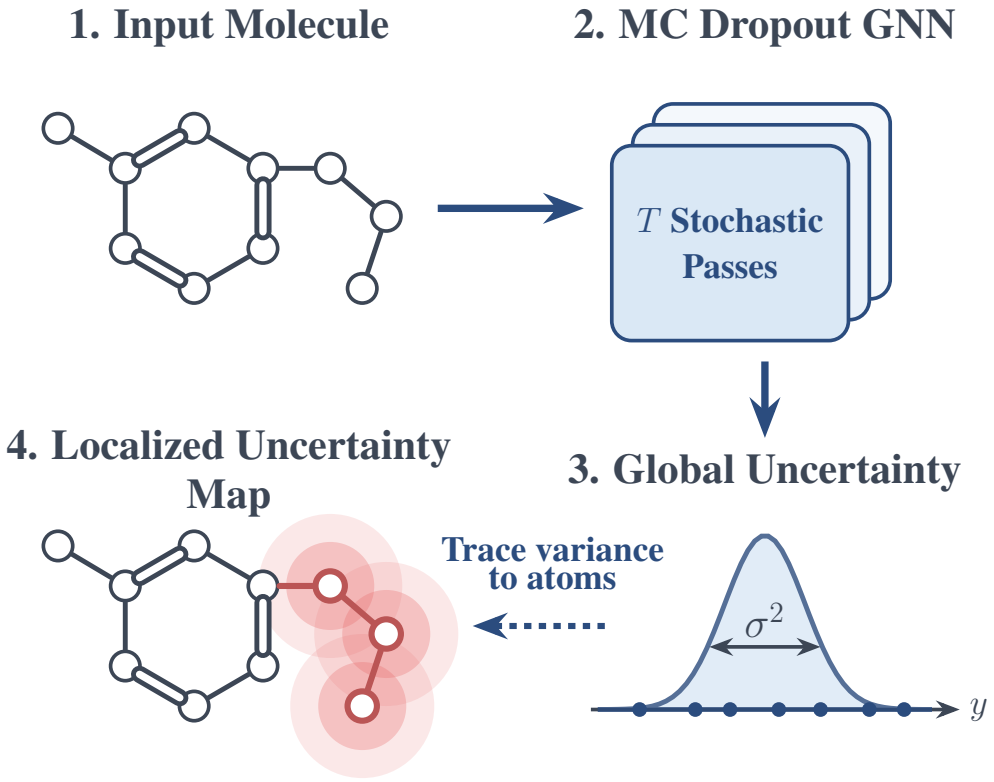

In this work, we present a principled attribution method based on a structural property of
ensemble model estimators. The predictive variance of an ensemble is a differentiable function of
its internal representations and is positively homogeneous of degree \emph{two} with respect to
the final-layer activations. Scaling these activations by $c>0$ scales every member's prediction
by $c$, scaling the ensemble variance by $c^2$. By Euler's homogeneous function theorem,
calculating $\text{Grad}\times\text{Input}$ on the variance yields an exact mathematical identity
rather than a heuristic approximation: the resulting attributions sum exactly to the predictive
variance. Each substructure receives a signed share reflecting its contribution to model
disagreement, providing an axiomatic completeness property analogous to Integrated Gradients
and Shapley values \citep{sundararajan2017axiomatic, lundberg2017unified}.

We name this method \textbf{Molecular Uncertainty Gradients} (MUG) and intuitively describe it in Figure~\ref{fig:graphical-abstract}. MUG requires no retraining,
architectural modifications, or auxiliary output heads. It attributes predictive variance to
molecular substructures using a single backward pass. Our key contributions are:

\begin{enumerate}
\itemsep1pt \parskip0pt
\item \textbf{Molecular Uncertainty Gradients (MUG)}, a method attributing predictive uncertainty to molecular substructures through signed gradient--activation products of predictive variance at the final node representations, yielding atom-level contributions in one backward pass.

\item \textbf{Theoretical guarantees.} We prove that MUG's attributions sum exactly to $\nicefrac{2}{T}$ times the predictive variance at the final node representations, whenever the pooling and output head scale proportionally with their input, leaving the layers beneath them free to be deep, nonlinear and biased. Unlike the input-space decomposition of \citet{bley2025explaining}, this needs a single differentiation rather than one explanation per ensemble member.

\item \textbf{Systematic empirical validation} across six molecular benchmarks and multiple GNN architectures. We validate our approach by removing (occluding) molecular fragments identified as high-uncertainty and measuring the resulting impact on model predictions and variance reduction. Finally, we demonstrate MUG's practical utility in drug discovery through simulated fragment-selection campaigns.
\end{enumerate}

The source code and accompanying data are available at
https://github.com/gmum/MUG.

\section{Related Work}
\label{sec:related}

\paragraph{Explaining graph neural networks.} Graph neural networks (GNNs)
\citep{bruna2014spectral, henaff2015deep} are widely used for molecular property prediction
because molecules are naturally structured as graphs \citep{duvenaud2015convolutional,
gaudelet2021utilising, schapin2023machine}. However, like most deep learning models, GNNs operate
as black-box models. Gradient-based attribution originated in computer vision with saliency maps
\citep{simonyan2014deep} and Grad-CAM \citep{Selvaraju_2019}, which weight intermediate feature
maps using backpropagated gradients, and was later extended to graphs by \citet{8954227}. Another
line of research trains auxiliary models to generate explanations \citep{ying2019gnnexplainer,
luo2020parameterized}; see \citet{yuan2023explainability} for a comprehensive taxonomy. Our work
builds on \emph{axiomatic} attribution methods, such as Integrated Gradients
\citep{sundararajan2017axiomatic}, DeepLIFT \citep{shrikumar2017learning}, and SHAP
\citep{lundberg2017unified}. These methods satisfy a completeness (or efficiency) axiom,
guaranteeing that the attributions sum exactly to the explained quantity. All of them explain model
\emph{predictions}. For \emph{predictive variance} the analogous property is due to
\citet{bley2025explaining}, which we come back to below. What we add is a condition under which a
single differentiation of the variance gives an exact decomposition, with no per-member
attributions, no path integrals and no sampling. It constrains only the pooling and the output head, which leaves the layers below them
arbitrarily deep and nonlinear.

\begin{figure}[tpb]
    \vspace{-2.0em}
    \centering
    \resizebox{0.92\textwidth}{!}{
        \begin{tikzpicture}[
    yscale=0.93,
    box/.style={draw=black!50, fill=cyan!60!gray!10, thick, minimum width=1.1cm, minimum height=0.65cm, align=center, font=\small},
    arrow/.style={->, semithick, black!80},
    gradarrow/.style={-Latex, dashed, thick, black!80},
    active node/.style={circle, draw=black!70, fill=cyan!80!gray!30, inner sep=1.3pt},
    dropped node/.style={circle, draw=black!30, fill=black!10, inner sep=1.3pt}
]

\tikzset{
  molecule/.pic={
    \coordinate (N1) at (90:0.3);
    \coordinate (N2) at (18:0.3);
    \coordinate (N3) at (-54:0.3);
    \coordinate (N4) at (-126:0.3);
    \coordinate (N5) at (162:0.3);
    \coordinate (N6) at ($(N1) + (90:0.35)$);
    \coordinate (N7) at ($(N6) + (145:0.3)$);
    \coordinate (N8) at ($(N6) + (35:0.3)$);
    \coordinate (N9) at ($(N3) + (-54:0.35)$);
    \draw[thick, black!70] (N1) -- (N2) -- (N3) -- (N4) -- (N5) -- cycle;
    \draw[thick, black!70] (N1) -- (N6);
    \draw[thick, black!70] (N7) -- (N6) -- (N8);
    \draw[thick, black!70] (N3) -- (N9);
    \foreach \n in {N1, N2, N3, N4, N5, N6, N7, N8, N9} {
      \filldraw[fill=white, draw=black!80, thick] (\n) circle (1.4pt);
    }
  },
  molemesspassone/.pic={
    \coordinate (N1) at (90:0.3); \coordinate (N2) at (18:0.3); \coordinate (N3) at (-54:0.3);
    \coordinate (N4) at (-126:0.3); \coordinate (N5) at (162:0.3); \coordinate (N6) at ($(N1) + (90:0.35)$);
    \coordinate (N7) at ($(N6) + (145:0.3)$); \coordinate (N8) at ($(N6) + (35:0.3)$); \coordinate (N9) at ($(N3) + (-54:0.35)$);
    \draw[thick, black!70] (N1) -- (N2) -- (N3) -- (N4) -- (N5) -- cycle;
    \draw[thick, black!70] (N1) -- (N6); \draw[thick, black!70] (N7) -- (N6) -- (N8); \draw[thick, black!70] (N3) -- (N9);
    \foreach \n/\shade in {N1/90, N2/35, N3/70, N4/20, N5/55, N6/80, N7/15, N8/45, N9/65} {
      \filldraw[fill=red!50!gray!\shade, draw=black!80, thick] (\n) circle (1.4pt);
    }
  },
  molemesspasstwo/.pic={
    \coordinate (N1) at (90:0.3); \coordinate (N2) at (18:0.3); \coordinate (N3) at (-54:0.3);
    \coordinate (N4) at (-126:0.3); \coordinate (N5) at (162:0.3); \coordinate (N6) at ($(N1) + (90:0.35)$);
    \coordinate (N7) at ($(N6) + (145:0.3)$); \coordinate (N8) at ($(N6) + (35:0.3)$); \coordinate (N9) at ($(N3) + (-54:0.35)$);
    \draw[thick, black!70] (N1) -- (N2) -- (N3) -- (N4) -- (N5) -- cycle;
    \draw[thick, black!70] (N1) -- (N6); \draw[thick, black!70] (N7) -- (N6) -- (N8); \draw[thick, black!70] (N3) -- (N9);
    \foreach \n/\shade in {N1/25, N2/85, N3/40, N4/95, N5/15, N6/60, N7/75, N8/30, N9/50} {
      \filldraw[fill=teal!80!black!\shade, draw=black!80, thick] (\n) circle (1.4pt);
    }
  },
  molemesspasslast/.pic={
    \coordinate (N1) at (90:0.3); \coordinate (N2) at (18:0.3); \coordinate (N3) at (-54:0.3);
    \coordinate (N4) at (-126:0.3); \coordinate (N5) at (162:0.3); \coordinate (N6) at ($(N1) + (90:0.35)$);
    \coordinate (N7) at ($(N6) + (145:0.3)$); \coordinate (N8) at ($(N6) + (35:0.3)$); \coordinate (N9) at ($(N3) + (-54:0.35)$);
    \draw[thick, black!70] (N1) -- (N2) -- (N3) -- (N4) -- (N5) -- cycle;
    \draw[thick, black!70] (N1) -- (N6); \draw[thick, black!70] (N7) -- (N6) -- (N8); \draw[thick, black!70] (N3) -- (N9);
    \foreach \n/\shade in {N1/65, N2/20, N3/85, N4/45, N5/90, N6/30, N7/70, N8/10, N9/55} {
      \filldraw[fill=yellow!35!olive!\shade, draw=black!80, thick] (\n) circle (1.4pt);
    }
  },
  vecone/.pic={
    \foreach \y/\shade in {-0.4/80, -0.25/30, -0.1/60, 0.05/15, 0.2/100, 0.35/45} {
        \fill[red!50!gray!\shade] (-0.11, \y) rectangle (0.11, \y+0.15);
    }
    \draw[black!50, thick] (-0.11, -0.4) rectangle (0.11, 0.5);
    \foreach \y in {-0.25, -0.1, 0.05, 0.2, 0.35} \draw[black!50, semithick] (-0.11, \y) -- (0.11, \y);
  },
  vectwo/.pic={
    \foreach \y/\shade in {-0.4/20, -0.25/90, -0.1/40, 0.05/80, 0.2/30, 0.35/70} {
        \fill[teal!80!black!\shade] (-0.11, \y) rectangle (0.11, \y+0.15);
    }
    \draw[black!50, thick] (-0.11, -0.4) rectangle (0.11, 0.5);
    \foreach \y in {-0.25, -0.1, 0.05, 0.2, 0.35} \draw[black!50, semithick] (-0.11, \y) -- (0.11, \y);
  },
  veclast/.pic={
    \foreach \y/\shade in {-0.4/60, -0.25/10, -0.1/90, 0.05/50, 0.2/70, 0.35/20} {
        \fill[olive!\shade] (-0.11, \y) rectangle (0.11, \y+0.15);
    }
    \draw[black!50, thick] (-0.11, -0.4) rectangle (0.11, 0.5);
    \foreach \y in {-0.25, -0.1, 0.05, 0.2, 0.35} \draw[black!50, semithick] (-0.11, \y) -- (0.11, \y);
  },
  gnnone/.pic={
    \node[active node] (l11) at (0, 0.3) {}; \node[dropped node] (l12) at (0, 0) {}; \node[active node] (l13) at (0, -0.3) {};
    \node[dropped node] (l21) at (0.45, 0.3) {}; \node[active node] (l22) at (0.45, 0) {}; \node[active node] (l23) at (0.45, -0.3) {};
    \node[active node] (l31) at (0.9, 0.3) {}; \node[active node] (l32) at (0.9, 0) {}; \node[dropped node] (l33) at (0.9, -0.3) {};
    \foreach \u in {1,3} \foreach \v in {2,3} \draw[black!60, thin] (l1\u) -- (l2\v);
    \foreach \u in {2,3} \foreach \v in {1,2} \draw[black!60, thin] (l2\u) -- (l3\v);
    \node[font=\scriptsize, yshift=-0.65cm, align=center, text width=1.8cm] at (0.45, -0.1) {GNN with\\MC dropout};
  },
  gnntwo/.pic={
    \node[active node] (l11) at (0, 0.3) {}; \node[active node] (l12) at (0, 0) {}; \node[dropped node] (l13) at (0, -0.3) {};
    \node[active node] (l21) at (0.45, 0.3) {}; \node[dropped node] (l22) at (0.45, 0) {}; \node[active node] (l23) at (0.45, -0.3) {};
    \node[dropped node] (l31) at (0.9, 0.3) {}; \node[active node] (l32) at (0.9, 0) {}; \node[active node] (l33) at (0.9, -0.3) {};
    \foreach \u in {1,2} \foreach \v in {1,3} \draw[black!60, thin] (l1\u) -- (l2\v);
    \foreach \u in {1,3} \foreach \v in {2,3} \draw[black!60, thin] (l2\u) -- (l3\v);
    \node[font=\scriptsize, yshift=-0.65cm, align=center, text width=1.8cm] at (0.45, -0.1) {GNN with\\MC dropout};
  },
  gnnlast/.pic={
    \node[dropped node] (l11) at (0, 0.3) {}; \node[active node] (l12) at (0, 0) {}; \node[active node] (l13) at (0, -0.3) {};
    \node[active node] (l21) at (0.45, 0.3) {}; \node[active node] (l22) at (0.45, 0) {}; \node[dropped node] (l23) at (0.45, -0.3) {};
    \node[active node] (l31) at (0.9, 0.3) {}; \node[dropped node] (l32) at (0.9, 0) {}; \node[active node] (l33) at (0.9, -0.3) {};
    \foreach \u in {2,3} \foreach \v in {1,2} \draw[black!60, thin] (l1\u) -- (l2\v);
    \foreach \u in {1,2} \foreach \v in {1,3} \draw[black!60, thin] (l2\u) -- (l3\v);
    \node[font=\scriptsize, yshift=-0.65cm, align=center, text width=1.8cm] at (0.45, -0.1) {GNN with\\MC dropout};
  }
}

\begin{scope}[shift={(-2.4, 0.3)}]
    \pic[scale=1.35, transform shape] (input) at (0,0) {molecule};
    \node[font=\Large, text=black!90] at (0, -1.2) {$\mathcal{G}$};
\end{scope}

\foreach \y/\i/\name/\net/\mol/\vecc in {
    2.0/1/1/gnnone/molemesspassone/vecone,
    0.3/2/2/gnntwo/molemesspasstwo/vectwo,
    -1.9/3/T/gnnlast/molemesspasslast/veclast} {
    
    \pic (gnn\i) at (0.0, \y) {\net};
    
    \pic (molB\i) at (2.0, \y - 0.12) {\mol};
    
    \node[box] (gpool\i) at (4.1, \y) {Graph\\Pooling};
    
    \pic (vec\i) at (5.7, \y - 0.05) {\vecc};
    \node[box] (mlp\i) at (7.1, \y) {MLP};
    \node (y\i) at (8.6, \y) {$\hat{y}_{\name}$};
    \draw[arrow] (1.05, \y) -- (1.55, \y);
    \draw[arrow] (2.5, \y) -- ([xshift=-1mm] gpool\i.west); 
    \draw[arrow] ([xshift=1mm] gpool\i.east) -- (5.5, \y);      
    \draw[arrow] (5.9, \y) -- ([xshift=-1mm] mlp\i.west);       
    \draw[arrow] ([xshift=1mm] mlp\i.east) -- (y\i.west);       
}

\draw[arrow] (-1.5, 0.5) to[out=35, in=180] (-0.15, 2.0);
\draw[arrow] (-1.4, 0.3) -- (-0.15, 0.3);
\draw[arrow] (-1.5, 0.1) to[out=-35, in=180] (-0.15, -1.9);

\foreach \x in {0.45, 4.1, 7.1} {
    \node[font=\Huge, black!60] at (\x, -0.95) {$\vdots$};
}

\draw[thick, -Latex] (10.0, -2.7) -- (10.0, 2.8) node[above] {$y$};

\draw[arrow, shorten >= 2pt] (y1) -- (9.9, 1.5);
\draw[arrow, shorten >= 2pt] (y2) -- (9.9, 0.6);
\draw[arrow, shorten >= 2pt] (y3) -- (9.9, -0.9);

\filldraw[fill=cyan!80!gray!20, draw=black!60, thick, fill opacity=0.7]
    (10.0, -2.2) -- plot[domain=-2.2:2.4, samples=60] ({10.0 + 1.25*exp(-0.5*((\x-0.3)/0.75)^2)}, \x) -- (10.0, -2.2);

\foreach \y in {-1.2, -0.8, -0.4, 0.0, 0.2, 0.4, 0.6, 0.9, 1.2, 1.5} {
    \filldraw[fill=cyan!80!gray!20, draw=black!60, thick] (10.0, \y) circle (2.0pt);
}

\draw[dashed, thick] (10.1, 0.3) -- (11.5, 0.3) node[right] {$\mu$};
\draw[<->, dashed, thick] (10.6, -0.45) -- (10.6, 1.05);
\node[right] at (10.55, 0.55) {$\sigma^2$};

\node[fill=white, inner sep=2pt] (mathnode) at (5.7, 3.3) {$\tilde{h} \circ \nabla_{\tilde{h}} \sigma^2$};
\node[font=\itshape, font=\small] at (5.7, 3.75) {molecular uncertainty gradient};

\draw[gradarrow, rounded corners=4pt] (10.6, 1.3) -- (10.6, 3.3) -- (mathnode.east);

\draw[gradarrow, rounded corners=4pt] (2.0, 2.8) -- (2.0, 3.3) -- (mathnode.west);

\end{tikzpicture}
    }
    \caption{\textbf{Overview of the MUG framework.} An ensemble of $T$ stochastic forward passes through a GNN with Monte-Carlo (MC) dropout maps an input molecular graph $\mathcal{G}$ to a set of predictions $\hat{y}_1, \dots, \hat{y}_T$. The prediction variance $\sigma^2$ is backpropagated to the final graph layer to compute the molecular uncertainty gradient with respect to node representations $\tilde{h}$. Element-wise multiplication ($\tilde{h} \circ \nabla_{\tilde{h}} \sigma^2$) yields signed atom attribution shares whose sum equals $\frac{2}{T}\sigma^2$, which aggregate additively into exact substructure shares.}
    \label{fig:mug-overview}
\end{figure}
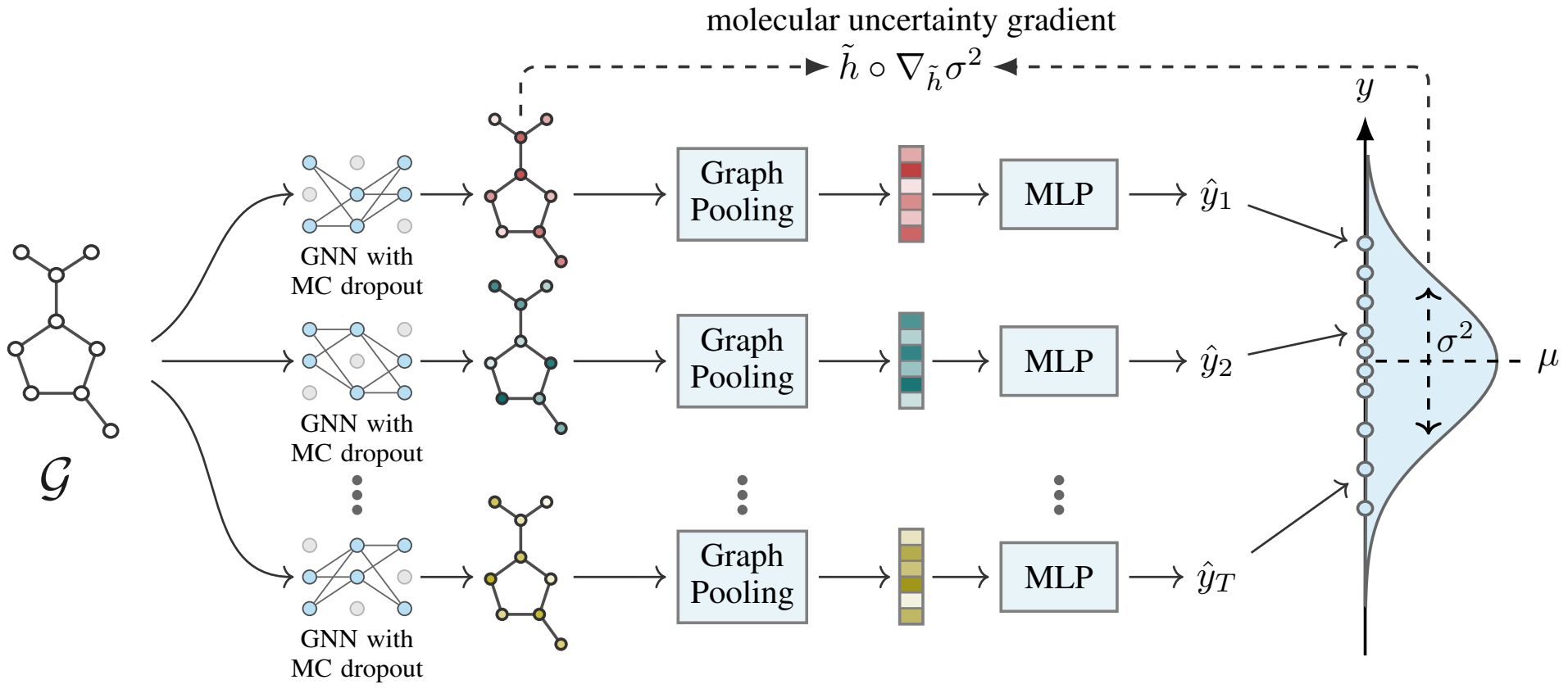

\paragraph{Uncertainty quantification.} Bayesian neural networks
\citep{Goan_2020, 7562516, kucukelbir2016automaticdifferentiationvariationalinference} place
probability distributions over model weights, but they incur high computational costs. More
practical approximations dominate real-world applications, including deep ensembles
\citep{lakshminarayanan2017simplescalablepredictiveuncertainty}, Monte-Carlo (MC) dropout
\citep{gal2016dropout}, evidential regression \citep{amini2020deep}, and conformal prediction
\citep{angelopoulos2022gentle}. These methods estimate aleatoric uncertainty (data noise) and
epistemic uncertainty (model uncertainty due to limited training data coverage)
\citep{kendall2017uncertainties, valdenegrotoro2022deeper}. In molecular property prediction, deep
ensemble and MC dropout variance are the standard metrics for epistemic uncertainty and have been
evaluated extensively \citep{hirschfeld2020uncertainty, scalia2020evaluating}. In this paper, we
focus on epistemic uncertainty estimated via MC dropout and deep ensembles;
however, MUG is agnostic to the underlying uncertainty estimator.

\paragraph{Explaining uncertainty.} Few studies explain uncertainty at the atom level.
\citet{yang2023explainable} decompose uncertainty with a deep ensemble whose members each
predict a mean and a variance, so the method depends on this two-head architecture.
AUINet~\citep{qian2026atomic} estimates atom-level uncertainty from the MC-dropout variance of
atom representations and averages it into a molecular score. Neither method guarantees that the
atom scores add up to the model's predictive variance. MUG works with any GNN that has a
homogeneous readout, needs no retraining, and gives an exact decomposition.

\paragraph{Second-order attribution of predictive variance.} \citet{bley2025explaining} explain the
variance of an ensemble rather than its mean, by taking the covariance across members of ordinary
first-order attributions. With LRP or $\text{Grad}\times\text{Input}$ underneath this gives CovLRP
and CovGI, a table whose entries say how much a pair of input features contributes to the variance by
varying together across the ensemble. They collapse it by keeping the diagonal, \texttt{diag}, which
need not sum to the variance and, being non-negative, shows features only as sources of uncertainty
and never as inhibitors, or by summing columns, \texttt{marg}, which recovers the variance whenever
the underlying attribution is conservative, meaning each member's scores already sum to its
prediction. That hypothesis is sufficient but not necessary: the covariance cancels what each
member's attribution misses whenever every member misses the same amount, as with a shared head
bias at the final layer (Appendix~\ref{app:covgi}). MUG differs in where it attributes. At the final node representations a
single differentiation is exact, because the variance scales quadratically with those
representations, and each atom carries one signed score, so a fragment's share is the sum over its
atoms (\S\ref{sec:mug}, Eq.~\ref{eq:fragment-attribution}). There \texttt{marg} equals those shares up to the factor $\nicefrac{2}{T}$
(Appendix~\ref{app:covgi}).

\section{Molecular Uncertainty Gradients}
\label{sec:mug}

\subsection{Preliminaries}
\label{sec:background}

\paragraph{Graph neural networks.} A molecule is defined as an undirected graph
$\G=(\V,\Edge,\mathbf{X})$ with $M$ nodes representing atoms, edges representing bonds, and node
features $\mathbf{X}\in\R^{M\times d}$ encoding atomic properties. Message-passing networks update
node representations over multiple layers. Let $m \in \{1, \dots, M\}$ denote the atom index and
$l \in \{1, \dots, L\}$ denote the layer index. Starting from initial node features $h_m^{(0)}=x_m$,
each layer updates the node state $h_m^{(l)}$ by aggregating messages from neighboring nodes. After
$L$ message-passing layers, a permutation-invariant readout function $\rho$ aggregates the node
states into a graph-level representation, which is then mapped to a scalar prediction $f(\G)$
by a prediction head $\psi$: $f(\G) \;=\; \psi\!\left(\rho\!\left(\{h_m^{(L)}\}_{m=1}^{M}\right)\right)$.
The depth $L$ defines the receptive field of the network: each final-layer representation $h_m^{(L)}$ aggregates features within the $L$-hop neighborhood of atom $m$, encoding a connected molecular substructure rather than an isolated atom. Attributing predictive variance to final-layer node representations therefore directly reflects the contributions of coherent local chemical environments.

\paragraph{Monte-Carlo dropout.} Epistemic uncertainty can be estimated using ensembles.
Monte-Carlo dropout \citep{gal2016dropout} constructs an implicit ensemble from a single network
by maintaining active dropout at inference, resulting in sampling $T$ stochastic forward passes
$\{f_t\}_{t=1}^{T}$. The predictive mean $\mu(\G)$ and predictive variance $\sigma^2(\G)$ across these
passes are defined as:
\begin{equation}
\label{eq:mu-sigma}
\mu(\G) \;=\; \frac{1}{T}\sum_{t=1}^{T} f_t(\G),
\qquad
\sigma^2(\G) \;=\; \frac{1}{T-1}\sum_{t=1}^{T}\bigl(f_t(\G)-\mu(\G)\bigr)^2 .
\end{equation}
The ensemble need not be implicit. The set $\{f_t\}_{t=1}^T$ can equally represent $T$ independently trained
networks, provided they share a readout bias. MC dropout satisfies this condition automatically
because all stochastic passes share a single output head (Proposition~\ref{prop:bias}).

\paragraph{Gradient-based explanations.} Grad-CAM \citep{Selvaraju_2019, 8954227} computes node
importance by backpropagating the gradient of a scalar model prediction $\hat{y}$ to an
intermediate layer and multiplying it by the corresponding layer activations. Let $\hh_{mk}$
denote the $k$-th feature channel of node $m$'s representation in the final layer (and $\hh^{(t)}_{mk}$
for pass $t$). Grad-CAM computes node attribution $E_m$ as:
\begin{equation}
\label{eq:gradcam}
\alpha_k = \frac{1}{M}\sum_{m=1}^{M}\frac{\partial \hat{y}}{\partial \hh_{mk}},
\qquad
E_m = \sum_{k=1}^{K}\alpha_k\,\hh_{mk},
\end{equation}
where $K$ is the number of feature channels. Standard implementations apply a Rectified Linear
Unit (ReLU) to $E_m$ to keep only positive evidence. That step is effective for prediction
attribution, but it is incompatible with an exact decomposition of variance, as we show below.

\subsection{Attributing the Variance}

We propose how gradients can be used to explain model uncertainty. MUG differentiates the \emph{predictive variance} $\sigma^2(\G)$ instead of a single prediction (Figure~\ref{fig:mug-overview}).
Let
\begin{equation}
\label{eq:mug}
\varsigma^{(t)}_{mk} \;=\; \frac{\partial\,\sigma^2(\G)}{\partial\,\hh^{(t)}_{mk}},
\qquad
\Emug_m \;=\; \frac{1}{T}\sum_{t=1}^{T}\sum_{k=1}^{K} \varsigma^{(t)}_{mk}\,\hh^{(t)}_{mk} .
\end{equation}
Because each stochastic forward pass $t$ yields distinct activations $\hh^{(t)}$, gradients are
computed with respect to $T$ separate feature tensors and averaged across passes. Each
$\hh^{(t)}_m$ is an atom's representation after $L$ message-passing layers, so a share is attributed
to atom $m$ together with its $L$-hop environment rather than in chemical isolation. Two key
mathematical properties follow directly from this formulation (proven in Appendices~\ref{app:deviation} and \ref{app:completeness}).

\begin{lemma}[Deviation proportionality]
\label{lem:deviation}
With $\sigma^2(\G)$ defined as in Eq.~\ref{eq:mu-sigma},
$\;\varsigma^{(t)}_{mk} = \frac{2}{T-1}\bigl(f_t(\G)-\mu(\G)\bigr)\,
\frac{\partial f_t(\G)}{\partial \hh^{(t)}_{mk}}$.
Consequently, $\Emug_m = \sum_{t=1}^{T} c_{m,t}$ with $c_{m,t} \propto f_t(\G) - \mu(\G)$: each
member's contribution is weighted by its deviation from the mean prediction, so members
agreeing with the consensus contribute zero.
\end{lemma}

\begin{corollary}[Zero uncertainty, zero attribution]
\label{cor:zero}
If $\sigma^2(\G)=0$ then $\Emug_m = 0$ for every $m$.
\end{corollary}
\begin{proof}
By Lemma~\ref{lem:deviation} every $\varsigma^{(t)}_{mk}$ carries the factor $f_t(\G)-\mu(\G)$,
and $\sigma^2(\G)=0$ forces every such factor to vanish. No assumption on $\rho$ or $\psi$ is
needed, so the corollary holds even where Theorem~\ref{thm:completeness} below does not.
\end{proof}

\begin{theorem}[Completeness]
\label{thm:completeness}
Assume the composition of readout $\rho$ and head $\psi$ is positively homogeneous of degree one
in the final-layer activations (e.g., mean- or sum-pooling followed by a linear head or a
bias-free ReLU MLP), and that the prediction head is shared across all $T$ ensemble members.
Then the following equation holds exactly:
\begin{equation}
\label{eq:completeness}
\sum_{m=1}^{M}\Emug_m \;=\; \frac{2}{T}\,\sigma^2(\G).
\end{equation}
\end{theorem}

\paragraph{Relationship to Integrated Gradients.}
Let $\Phi=\{\hh^{(t)}_{mk}\}_{t,m,k}$ denote the joint final-layer
activations. Under the assumptions of
Theorem~\ref{thm:completeness}, predictive variance is positively
homogeneous of degree two. Zero-baseline Integrated Gradients
therefore satisfies
\[
\operatorname{IG}_{\mathrm{final}}(\Phi;0)
=
\Phi\odot\int_0^1\nabla\sigma^2(\alpha\Phi)\,\mathrm{d}\alpha
=
\frac{1}{2}\Phi\odot\nabla\sigma^2(\Phi).
\]
Aggregating over stochastic passes and feature channels gives
the atom-level attribution
\[
\operatorname{IG}_m
=
\frac{1}{2}\sum_{t=1}^{T}\sum_{k=1}^{K}
\hh^{(t)}_{mk}\,\varsigma^{(t)}_{mk}
=
\frac{T}{2}\Emug_m,
\]
where the last equality follows from Eq.~\ref{eq:mug}.
Thus, variance-rescaled MUG is a closed-form evaluation of
final-layer Integrated Gradients, requiring one backward pass
without numerical path integration.

Theorem~\ref{thm:completeness} establishes MUG as an exact mathematical decomposition. We define
the \emph{normalized share} of atom $m$ as:
\begin{equation}
\label{eq:share}
\boxed{\;\hat{E}_m \;=\; \frac{\Emug_m}{\sum_{m'=1}^M\Emug_{m'}} \;=\; \frac{T\,\Emug_m}{2\,\sigma^2(\G)}\;}\,,
\end{equation}
which represents the exact fraction of total predictive variance assigned to atom $m$. This
normalized share is invariant to the constant $\nicefrac{2}{T}$, pooling normalization, and the
variance estimator convention (biased vs.\ unbiased; see Appendix~\ref{app:completeness}). Crucially,
these shares are \emph{signed}: a negative share $\Emug_m < 0$ indicates that atom $m$ reduces
ensemble disagreement and stabilizes the model's prediction. The signs are not a stylistic
choice but a consequence of exactness (Remark~\ref{rmk:signs}, Appendix~\ref{app:signs}). 

Because MUG attributions are additive, the uncertainty attributed to any molecular substructure or fragment $F \subseteq \V$ is defined by summing its constituent atom shares:
\begin{equation}
\label{eq:fragment-attribution}
\Emug_F \;=\; \sum_{m \in I_F} \Emug_m,
\qquad
\hat{E}_F \;=\; \sum_{m \in I_F} \hat{E}_m \;=\; \frac{T\,\Emug_F}{2\,\sigma^2(\G)},
\end{equation}
where $I_F \subseteq \{1, \dots, M\}$ denotes the set of atom indices comprising fragment $F$.

Exactness also limits what may be done to the shares afterwards. If every atom's attribution is the
same function of its contribution, and the attributions must still sum to the variance, then for a
rich enough model class that function has to be proportional to the contribution. A non-negative version of it, such as the ReLU that Grad-CAM applies (Eq.~\ref{eq:gradcam}), the absolute value, or squaring, therefore cannot be exact once an atom's contribution is negative. The size of the error depends on $T$. With few samples, rectification
inflates the completeness residual by orders of magnitude. As $T$ grows fewer atoms
receive negative shares, which mitigates the problem, and between $T{=}500$ and $T{=}1000$, which bracket the $T{=}800$ we use, the inflation falls
from about $3.6\times$ to $1.7\times$ (Appendix~\ref{app:relu}).

\begin{proposition}[Bias invariance and ensemble-bias correction]
\label{prop:bias}
Let member $t$ have a linear head $\psi_t(z)=w_t^{\!\top}z+b_t$, and let
$\mathrm{Cov}_t(u_t,v_t)=\frac{1}{T-1}\sum_{t=1}^{T}(u_t-\bar u)(v_t-\bar v)$ denote the sample
covariance over members, the convention of Eq.~\ref{eq:mu-sigma}. Then:
\begin{equation}
\label{eq:biascorr}
\sum_{m=1}^{M}\Emug_m \;=\; \frac{2}{T}\,\sigma^2(\G)
\;-\; \frac{2}{T}\,\mathrm{Cov}_t\!\left(f_t(\G),\,b_t\right).
\end{equation}
Thus, the identity in Eq.~\ref{eq:completeness} holds exactly whenever a member's head bias is uncorrelated
with its prediction, specifically when the head bias is shared ($b_t \equiv b$, as in MC dropout)
or zero.
\end{proposition}

Proposition~\ref{prop:bias} (proof in Appendix~\ref{app:bias}) states that a bias in the head does no harm as long as
every member has the same one. The variance only sees differences between members, and a shared
bias drops out of every difference. Monte-Carlo dropout is exactly this case, since all passes
share one head. 
Prediction attribution is less forgiving: $\text{Grad}\times\text{Input}$ on a single prediction sums to $f-b$, so any bias breaks it. 
In a deep ensemble, each member trains
its own head, so its bias moves with its prediction and the attributions fall short by the
covariance term in Eq.~\ref{eq:biascorr}. That term is cheap to compute and can be subtracted,
or the biases can be tied or removed when the ensemble is trained.

\subsection{Scope of the Guarantee}
\label{sec:scope}

The completeness guarantee holds for a specific class of network architectures outlined below.

\begin{center}
\fbox{\begin{minipage}{0.95\linewidth}
\small
\textbf{A1 (Homogeneous readout).} $\rho$ is mean-, sum-, or max-pooling. Softmax attention
pooling violates degree-1 homogeneity.\\[1pt]
\textbf{A2 (Homogeneous head).} $\psi$ is linear (shared biases permitted via
Prop.~\ref{prop:bias}) or a bias-free ReLU MLP. Internal biases, BatchNorm running statistics,
and non-homogeneous activations (sigmoid, tanh, GELU) violate degree-1 homogeneity.\\[1pt]
\textbf{A3 (Signed attribution).} $\Emug_m$ is unrectified, as defined in Eq.~\ref{eq:mug}
(Appendix~\ref{app:relu}).\\[1pt]
\textbf{A4 (Logit space).} For classification tasks, $\sigma^2$ is computed on pre-sigmoid logits.
Under delta-method linearization, normalized shares $\hat{E}_m$ are preserved, though the scaling
constant changes.\\[1pt]
\textbf{A5 (Shared readout bias).} Ensemble members share a head or use bias-free heads (satisfied
by MC dropout). Deep ensembles with independent heads incur the closed-form correction in
Eq.~\ref{eq:biascorr}.
\end{minipage}}
\end{center}

\section{Experiments}
\label{sec:experiments}

Evaluating uncertainty attributions is challenging because no ground-truth atom-level decomposition of predictive uncertainty exists. We therefore evaluate MUG through complementary tests of \textbf{sensitivity to chemical novelty} (\S\ref{sec:unseen-atoms},\S\ref{sec:groundtruth}), \textbf{faithfulness} (\S\ref{sec:faithful}), \textbf{specificity} (\S\ref{sec:distinct}), and \textbf{completeness} (\S\ref{sec:completeness-scope}), before demonstrating its \textbf{utility for molecular design} (\S\ref{sec:application}).

\paragraph{Experimental setup.}
We evaluate MUG on six Therapeutics Data Commons benchmarks \citep{huang2021therapeutics}: three regression tasks (Caco2, Lipophilicity, and AqSolDB) and three binary classification tasks (BBBP, Tox21 NR-ER, and CYP3A4). Unless stated otherwise, we use $70\%/10\%/20\%$ train/validation/test Bemis--Murcko scaffold splits \citep{bemis1996properties}, a GCN backbone, five model seeds, and $T=800$ MC dropout samples. We additionally test completeness with GIN \citep{xu2019powerfulgraphneuralnetworks}, D-MPNN \citep{yang2019analyzing}, and R-MAT \citep{maziarka2021relative}. Dataset references, experimental details, and sensitivity to $T$ are shown in Appendix~\ref{app:details}.

\paragraph{Evaluation metrics.}
In our experiments, we use four core metrics to assess the completeness and faithfulness of uncertainty attributions.
\textbf{(i) Relative completeness residual} measures the relative discrepancy between summed atom-level attributions and the scaled molecule-level predictive variance (Eq.~\ref{eq:residual}); lower values indicate better completeness. \textbf{(ii) Top-ranked occlusion fidelity} ($\mathrm{Fid}^{\downarrow}$, Eq.~\ref{eq:fid}) measures the relative reduction in predictive uncertainty after masking the highest-ranked atoms. \textbf{(iii) Controlled fidelity} ($\Delta\mathrm{Fid}=\mathrm{Fid}^{\downarrow}
-\mathrm{Fid}^{\uparrow}$, Eq.~\ref{eq:controlled-fid}) compares this reduction with that
obtained by masking the same number of lowest-ranked atoms.
\textbf{(iv) Selectivity rate} (Eq.~\ref{eq:selectivity}) measures how often top-ranked masking yields lower uncertainty than bottom-ranked masking. Formal definitions and masking details are provided in
Appendix~\ref{app:evaluation-metrics}; experiment-specific
metrics are introduced where used.

\subsection{What the model has not seen: localized uncertainty around unseen atoms}
\label{sec:unseen-atoms}

\begin{figure}[t]
  \centering
  \vspace{-2em}
  \includegraphics[width=0.7\linewidth]{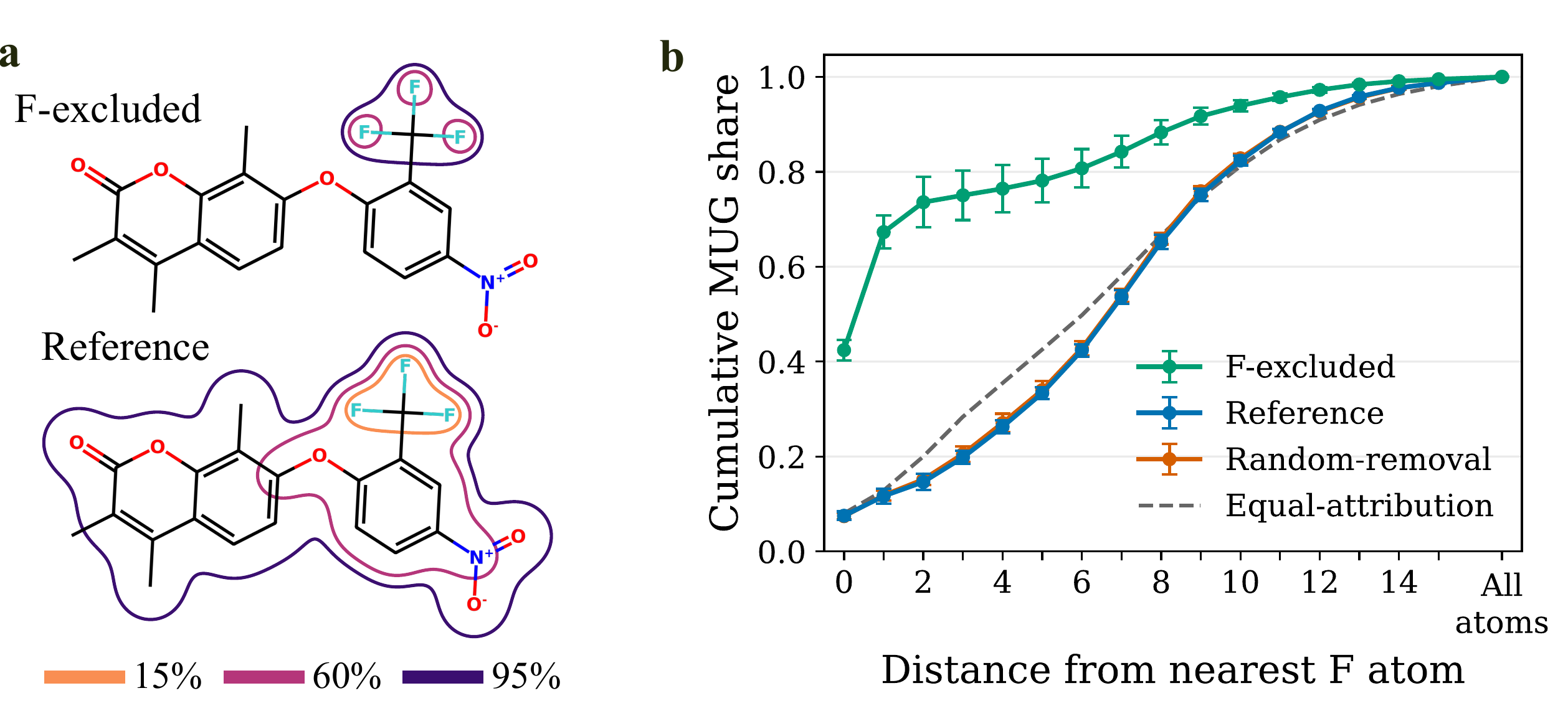}
  \caption{\textbf{Withholding fluorinated training molecules localizes uncertainty attribution near fluorine across CYP3A4 test molecules.} \textbf{(a)} Attribution for a single test molecule. Contours enclose 15\%, 60\%, and 95\% of total MUG attribution. The F-excluded model has a substantially higher predictive uncertainty than the reference model ($1.40$ vs.\ $0.32$) and concentrates its uncertainty attribution around the trifluoromethyl group. \textbf{(b)} Cumulative MUG attribution within $r$ bonds of fluorine across fluorine-containing test molecules. The F-excluded model concentrates attribution near fluorine, whereas the reference and random-removal models have nearly identical profiles close to the equal-per-atom baseline. Mean $\pm$ SD over five independently trained seeds.}
\label{fig:witholding_fluorine}
\end{figure}

We investigate whether MUG localizes uncertainty around an atom type absent from the training data. On CYP3A4, we compare an \emph{F-excluded model} with a \emph{reference model} trained on the complete training set. We also include a \emph{random-removal control}, for which the same number of training molecules is removed at random, to account for the reduction in training-set size. All three models are evaluated on the same fluorine-containing test molecules.

For a single test molecule, Figure~\ref{fig:witholding_fluorine}a shows the region containing 95\% of total MUG attribution concentrated around the trifluoromethyl group under the F-excluded model, but spread across the molecule under the reference model. This localization is accompanied also by an increase in predictive uncertainty from $0.32$ to $1.40$.

Figure~\ref{fig:witholding_fluorine}b summarizes cumulative MUG attribution by topological distance from the nearest fluorine atom across fluorine-containing CYP3A4 test molecules. The F-excluded model assigns approximately 42\% of attribution directly to fluorine and two thirds within one bond, compared with only 8\% directly to fluorine for the reference and random-removal models, whose profiles nearly overlap the equal-per-atom baseline. These results show that, on average, MUG attribution is more concentrated near the excluded atom type.

Appendix Fig.~\ref{fig:CYP3A4_uncertainty_histogram} further shows that fluorine exclusion increases predictive uncertainty for fluorinated test molecules, with the strongest shift for molecules containing three or more fluorine atoms. We also observe similar localization of uncertainty for larger functional groups, such as sulfone, when molecules containing the group are excluded from training (Appendix~\ref{app:unseen-atoms}).

\subsection{Occlusion Fidelity of Uncertainty Attributions}
\label{sec:faithful}

If an attribution is faithful, masking the atoms it ranks highest should lower the
predictive uncertainty more than masking the atoms it ranks lowest. For each test
molecule, we rank atoms by their signed score, zero the input features of the top and
the bottom $k=\lceil 0.1M\rceil$ atoms in two separate runs, and recompute $\sigma$
without retraining. Masking any atom moves the molecule away from the training data and
can change $\sigma$ on its own. We therefore focus on $\Delta\mathrm{Fid}$ (Eq.~\ref{eq:controlled-fid}), which compares
two masks of the same size, and report $\mathrm{Fid}^{\downarrow}$ (Eq.~\ref{eq:fid}) and the selectivity rate (Eq.~\ref{eq:selectivity})
next to it.

We compare MUG with a random and an atom-degree ranking, with Saliency and
GNNExplainer applied to the same MC-dropout variance, and with two atom-level
uncertainty methods, Yang \& Li~\citep{yang2023explainable} and
AUINet~\citep{qian2026atomic}. The last two use their own uncertainty estimators, so for
them we test estimator and attribution together. \citet{yang2023explainable} supports regression only.

\begin{table*}[tb]
\setlength{\aboverulesep}{0.3ex}
\setlength{\belowrulesep}{0.3ex}
\caption{\textbf{Occlusion fidelity across regression and classification tasks.}
Top- and bottom-ranked atoms are masked using $k=\lceil0.1M\rceil$. Three-task macro-averages are reported for regression and classification (mean $\pm$ SD over five seeds). Best means are bold; second-best are underlined.}
\label{tab:occlusion-fidelity-task-groups}
\centering
\scriptsize
\setlength{\tabcolsep}{3.0pt}
\renewcommand{\arraystretch}{1.0}
\begin{adjustbox}{max width=\textwidth}
\begin{tabular}{lcccccc}
\toprule
& \multicolumn{3}{c}{Regression}
& \multicolumn{3}{c}{Classification} \\
\cmidrule(lr){2-4}
\cmidrule(lr){5-7}
Atom attribution
& $\Delta\mathrm{Fid}\uparrow$
& $\mathrm{Fid}^{\downarrow}\uparrow$
& \makecell{Selectivity rate (\%)$\uparrow$}
& $\Delta\mathrm{Fid}\uparrow$
& $\mathrm{Fid}^{\downarrow}\uparrow$
& \makecell{Selectivity rate (\%)$\uparrow$} \\
\midrule

Random
& $-0.001 \pm 0.005$
& $0.000 \pm 0.021$
& $50.21 \pm 0.89$
& $0.004 \pm 0.004$
& $-0.033 \pm 0.016$
& $50.70 \pm 0.76$ \\

Degree
& $0.183 \pm 0.123$
& $0.016 \pm 0.094$
& $74.55 \pm 9.44$
& $0.058 \pm 0.056$
& $-0.078 \pm 0.047$
& $57.31 \pm 4.83$ \\

Saliency
& $\underline{0.228 \pm 0.028}$
& $\underline{0.137 \pm 0.025}$
& $\underline{89.73 \pm 2.70}$
& $\underline{0.168 \pm 0.019}$
& $\mathbf{0.103 \pm 0.014}$
& $\mathbf{83.29 \pm 1.57}$ \\

GNNExplainer
& $0.016 \pm 0.007$
& $0.008 \pm 0.022$
& $55.10 \pm 1.83$
& $0.016 \pm 0.005$
& $-0.025 \pm 0.015$
& $52.07 \pm 1.17$ \\

Yang \& Li (aleatoric)
& $0.085 \pm 0.014$
& $0.005 \pm 0.039$
& $80.21 \pm 5.10$
& --
& --
& -- \\

Yang \& Li (epistemic)
& $-0.067 \pm 0.034$
& $-0.188 \pm 0.059$
& $38.85 \pm 2.80$
& --
& --
& -- \\

AUINet
& $0.000 \pm 0.004$
& $0.031 \pm 0.005$
& $53.38 \pm 3.24$
& $-0.002 \pm 0.004$
& $0.036 \pm 0.004$
& $53.05 \pm 5.26$ \\

\midrule

MUG
& $\mathbf{0.229 \pm 0.037}$
& $\mathbf{0.145 \pm 0.034}$
& $\mathbf{90.23 \pm 4.35}$
& $\mathbf{0.172 \pm 0.019}$
& $\underline{0.101 \pm 0.021}$
& $\underline{82.25 \pm 1.69}$ \\

\bottomrule
\end{tabular}
\end{adjustbox}
\end{table*}

\begin{wrapfigure}{r}{0.45\textwidth}
    \vspace{-1.0em}
    \centering\includegraphics[width=1.0\linewidth]{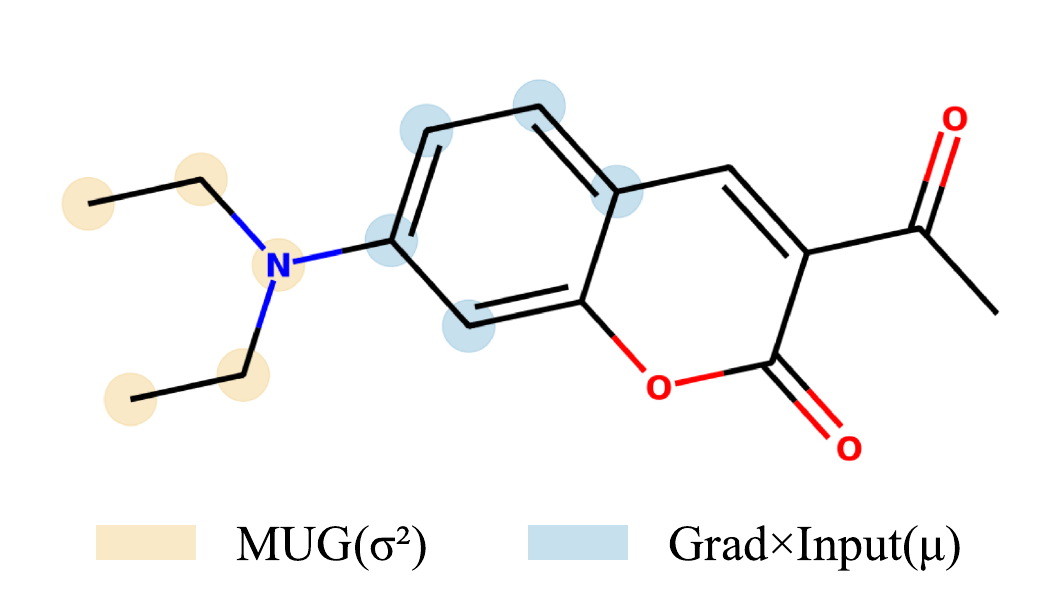}
    \vspace{0.3em}
    {\scriptsize
    \renewcommand{\arraystretch}{1.15}
    \setlength{\tabcolsep}{3pt}
    \begin{tabular*}{\linewidth}{
        @{\extracolsep{\fill}}lcc@{}
    }
        \toprule
        Attribution
        & $\Delta\mathrm{Fid}_{\mu}$
        & $\Delta\mathrm{Fid}_{\sigma}$ \\
        \midrule
        MUG($\sigma^2$)
        & $-0.333 \pm 0.227$
        & $\mathbf{+0.355 \pm 0.160}$ \\
        Grad$\times$Input($\mu$)
        & $\mathbf{+0.372 \pm 0.312}$
        & $-0.400 \pm 0.077$ \\
        \bottomrule
    \end{tabular*}
    }
    \caption{\textbf{Prediction and uncertainty highlight distinct substructures.}
    Final-layer MUG highlights the N,N-diethylamino substituent (orange), while Grad$\times$Input highlights the aromatic core (blue). Atoms are ranked by absolute mean attribution across seeds. Fidelity uses $k=5$ masked atoms (mean $\pm$ SD over five seeds).
    }
    \vspace{-2.0em}
    \label{fig:prediction_uncertainty_example}
\end{wrapfigure}

MUG and Saliency come out on top in
Table~\ref{tab:occlusion-fidelity-task-groups} and sit within one standard deviation of each other on
both task groups
($0.229$ for regression, $0.172$ for classification). Masking its top atoms lowers the
uncertainty by $14.5\%$ and $10.1\%$, and the top mask beats the bottom mask in $90\%$ and
$82\%$ of molecules. Existing uncertainty attributions do much worse. AUINet and
GNNExplainer stay close to the random rate of $50\%$. Yang \& Li's aleatoric component reaches $80\%$ selectivity with a near-zero $\mathrm{Fid}^{\downarrow}$. Its positive $\Delta\mathrm{Fid}$ is driven mainly by the increase in uncertainty after masking the bottom-ranked atoms. The epistemic component has $39\%$ selectivity and a negative $\Delta\mathrm{Fid}$ ($-0.067$). The degree
ranking behaves the same way and fails on CYP3A4 ($\Delta\mathrm{Fid}=-0.241$), while MUG is positive on all six datasets (Appendix~\ref{app:occlusion}).

Saliency scores about as well as MUG. This is expected, since both differentiate the same
variance. Together with \S\ref{sec:distinct}, it shows that the target of the gradient
matters more than the attribution rule. What MUG adds is an exact, signed decomposition:
its completeness residual is about $10^{-5}$, compared with about $10^{3}$ for Saliency
(Appendix~\ref{app:variance_decomposition}). 

\subsection{Uncertainty Attribution Is Not Prediction Attribution}
\label{sec:distinct}

A natural concern is that uncertainty attribution may simply reproduce prediction attribution. We compare MUG, which attributes the predictive variance $\sigma^2$, with Grad$\times$Input, which attributes the predictive mean $\mu$. We compute both methods at the final GNN layer, using the same molecular representation to isolate the effect of the attribution target. We also evaluate input-layer Grad$\times$Input as a conventional prediction-attribution baseline.

\begin{table}[t]
\centering
\small
\setlength{\tabcolsep}{5pt}
\caption{
\textbf{Prediction and uncertainty attributions rank atoms differently.}
Grad$\times$Input at each layer is compared with final-layer MUG($\sigma^2$). Spearman's $\rho$ uses absolute atom-level attributions;
top-atom disagreement denotes disjoint sets of top-ranked atoms,
including ties. Results are six-task macro-averages
(mean $\pm$ SD over five seeds).
}
\label{tab:distinct-rankings}
\begin{tabular}{lcc}
\toprule
Prediction attribution
& Mean $\rho$ $\downarrow$
& Top disagreement $\uparrow$ \\
\midrule
Final GNN layer
& $0.403 \pm 0.024$
& $(70.8 \pm 0.6)\%$ \\
Input layer
& $0.376 \pm 0.012$
& $(80.2 \pm 1.2)\%$ \\
\bottomrule
\end{tabular}
\end{table}

\begin{table}[t]
\centering
\small
\setlength{\tabcolsep}{5pt}
\caption{
\textbf{Fidelity depends on the attribution target.} We mask the top- and bottom-ranked 10\% of atoms
($k=\lceil0.1M\rceil$) and evaluate fidelity to the predictive
mean ($\Delta\mathrm{Fid}_{\mu}$) and uncertainty
($\Delta\mathrm{Fid}_{\sigma}$).
Results are six-task macro-averages
(mean $\pm$ SD over five seeds).}
\label{tab:distinct-fidelity}
\begin{tabular}{lcc}
\toprule
\cmidrule(lr){2-3}
Attribution
& Prediction
$\Delta\mathrm{Fid}_{\mu}$
& Uncertainty
$\Delta\mathrm{Fid}_{\sigma}$ \\
\midrule
Grad$\times$Input($\mu$), final
& $+0.259 \pm 0.005$
& $-0.100 \pm 0.015$ \\
Grad$\times$Input($\mu$), input
& $\mathbf{+0.417 \pm 0.023}$
& $-0.075 \pm 0.029$ \\
MUG($\sigma^2$)
& $+0.209 \pm 0.025$
& $\mathbf{+0.199 \pm 0.026}$ \\
\bottomrule
\end{tabular}
\end{table}

Figure~\ref{fig:prediction_uncertainty_example} shows the distinction for a Lipophilicity test molecule. Grad$\times$Input($\mu$) highlights the conjugated aromatic core (blue), whereas MUG($\sigma^2$) identifies the N,N-diethylamino substituent (orange). We found that this substituent's direct attachment to an aromatic ring is absent from the training set. The two methods' opposing fidelity scores support this distinction: Grad$\times$Input is faithful to the predictive mean, whereas MUG is faithful to predictive uncertainty.

We next compare the two attribution targets across six tasks. For each molecule, we compute Spearman's rank correlation between absolute atom-level attributions. Table~\ref{tab:distinct-rankings} shows partial rank agreement and frequent top-atom disagreement. Table~\ref{tab:distinct-fidelity} further shows that each method achieves higher fidelity to its own attribution target. On average across tasks, Grad$\times$Input achieves positive prediction fidelity at both layers but negative uncertainty fidelity. MUG achieves positive uncertainty fidelity, while its prediction fidelity is positive but lower than that of both prediction baselines. Together, these results show that prediction attribution does not substitute for uncertainty attribution in these experiments. Comparison details and dataset-level results are provided in Appendix~\ref{app:distinct}.

\subsection{MUG Highlights Training-Unseen Substructures}
\label{sec:groundtruth}

\begin{wraptable}{r}{0.38\textwidth}
\vspace{-12pt}
\centering
\small
\setlength{\tabcolsep}{4pt}
\caption{\textbf{Unseen fragments receive higher attributions.}
Unseen-to-seen ratios of means across five seeds.}
\label{tab:brics-seen-unseen-across-seeds}
\begin{tabular}{lcc}
\toprule
Dataset & MUG & MUG/\#atoms  \\
\midrule
BBBP          & $6.6$ & $4.6$ \\
CYP3A4        & $4.0$ & $1.5$ \\
Caco2         & $4.4$ & $1.3$ \\
Lipophilicity & $3.7$ & $1.5$ \\
AqSolDB       & $5.7$ & $1.6$ \\
Tox21         & $5.9$ & $2.4$ \\
\bottomrule
\end{tabular}
\end{wraptable}

Motivated by the hypothesis that rarer structural features receive larger uncertainty attributions (\S\ref{sec:distinct}), and supported by the results of the controlled atom-type withholding experiment, we next ask whether the same pattern arises under standard dataset splits. 
We decompose molecules into BRICS fragments, computing fragment-level attributions by aggregating atom shares (Eq.~\ref{eq:fragment-attribution}), and classify each test fragment as seen or unseen by exact canonical SMILES matching against training fragments. Across six datasets, unseen fragments receive $3.7$--$6.6$ times higher mean attributions of uncertainty (Table~\ref{tab:brics-seen-unseen-across-seeds}). Although unseen fragments are larger, their mean per-atom attributions remain $1.3$--$4.6$ times higher after dividing each fragment's attribution by its atom count. These results support an association between exact-fragment novelty and higher MUG attribution beyond simple size accumulation. Appendix~\ref{app:seenvsunseen} reports the full results and shows that elevated MUG uncertainty can also occur in compounds similar to those in the training set.

\subsection{Scope and Limits of the Completeness Guarantee}
\label{sec:completeness-scope}

\begin{wraptable}{r}{0.47\textwidth}
\vspace{-15pt}
\centering
\small
\caption{\textbf{Completeness across architectures.}
Relative completeness residual and occlusion fidelity,
averaged across six datasets.}
\label{tab:backbones}
\begin{tabular}{llcc}
\toprule
Backbone & Pooling & Residual $\downarrow$
& $\Delta\mathrm{Fid}\uparrow$ \\
\midrule
GCN    & Mean      & $1.10\times10^{-5}$ & $0.182$  \\
GIN    & Mean      & $1.17\times10^{-5}$ & $0.194$  \\
D-MPNN & Sum       & $3.28\times10^{-6}$ & $0.157$  \\
R-MAT  & Attention & $1.69\times10^{-1}$ & $-0.024$ \\
\bottomrule
\vspace{-23pt}
\end{tabular}
\end{wraptable}

We test the scope of Theorem~\ref{thm:completeness} across four GNN architectures. GCN, GIN, and D-MPNN configurations satisfying its homogeneity assumptions yield completeness residuals of $10^{-6}$--$10^{-5}$, compared with approximately $0.17$ for R-MAT with nonhomogeneous attention pooling (Table~\ref{tab:backbones}).

Controlled GCN ablations further isolate these limits: attention pooling, biased ReLU heads, and input-level attribution produce larger residuals, whereas changing the MC-dropout sample
count or variance normalization preserves completeness
(Appendix~\ref{app:scope}). Rectifying the shares likewise enlarges the residual, by orders of magnitude at small $T$ and less as $T$ grows (Appendix~\ref{app:relu}). 

\section{Case Study: Uncertainty-Guided Fragment Library Design}
\label{sec:application}

Combinatorial libraries are built from reusable building blocks. When a model is unsure
about a compound, MUG tells us which building block causes the doubt, and we can test more
products of that block. We check whether this helps in a simulated active-learning campaign.

\paragraph{Setup.}
The library contains 13,176 acid--amine products from 91 acids and 120 amines of Enamine's
Essential Fragment Library \citep{enamine_fragments}. We dock every product against human CDK6
(PDB \texttt{5L2S}; \citealp{chen2016spectrum}) with AutoDock Vina \citep{eberhardt2021autodock}
and call a compound a hit if it is in the top 10\% of the library ($\leq -9.193$ kcal/mol).
Each campaign starts from 50 labelled compounds and runs 50 rounds of 25 acquisitions, over five
seeds. In every round we retrain a three-layer GCN, score 500 random unlabelled candidates, and
select a batch.

\begin{wrapfigure}{r}{0.40\textwidth}
    \vspace{-1.0em}
    \centering\includegraphics[width=0.92\linewidth]{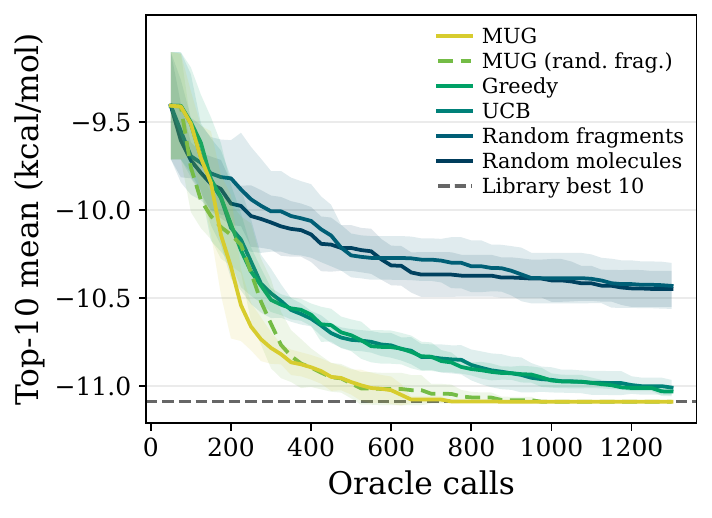}
    \caption{\textbf{Mean docking score of the 10 best compounds acquired so far for 5L2S (lower is better).} The gray dashed line marks the library’s top-10 mean.
    }
    \vspace{-2.0em}
    \label{fig:docking}
\end{wrapfigure}

\paragraph{Acquisition rules.}
Greedy selects the lowest predicted scores $\mu$. UCB selects the lowest $\mu-\sigma$, with
$\sigma$ from MC dropout. A building block's share is defined as its normalized fragment attribution $\hat{E}_F$ (Eq.~\ref{eq:fragment-attribution}), which Theorem~\ref{thm:completeness} guarantees to be an exact fraction of total predictive variance. MUG ranks candidates by two criteria with equal weight: a low $\mu$ and
a large share on one of the two building blocks. For each top candidate, it takes the block
with the larger share and acquires up to five other products of that block from the whole pool,
choosing the ones with the lowest $\mu$. In the MUG (random fragment) ablation, the block is
picked by a coin flip. Random fragments also picks the candidates at random, and Random molecules
samples compounds uniformly. Details are in Appendix~\ref{app:active_learning}.

\paragraph{Results.}
MUG finds the most hits (Table~\ref{tab:docking_5l2s}). Its hit rate is $56.2\%$, against
$45.4\%$ for greedy and $10.9\%$ for random sampling. That is about 700 hits instead of 570 from
the same 1,250 docking calls, and MUG matches greedy's final count after about 1,050 calls. It
also finds good compounds sooner. The mean of its ten best compounds reaches that of the whole
library after about 650 calls, while greedy and UCB still fall short after 1,250
(Fig.~\ref{fig:docking}). On a second target, \texttt{8PJK}, MUG reaches $52.3\%$ hits against
$42.8\%$ for greedy (Appendix~\ref{app:active_learning}).

\begin{table}[t]
\caption{\textbf{Uncertainty-guided library design for 5L2S.}
50 initial compounds, followed by 50 rounds of 25 acquisitions. Hits score $\leq -9.193$ kcal/mol (top 10\% of the docked library). Results are mean $\pm$ SD over five seeds. Best means are bold and second-best means are underlined.}
\label{tab:docking_5l2s}
\centering
\small
\begin{tabular}{lccc}
\toprule
Acquisition
& Avg.\ score (kcal/mol) $\downarrow$
& Best score (kcal/mol) $\downarrow$
& Hit rate $\uparrow$ \\
\midrule
Random molecules
& $-8.326 \pm 0.021$
& $-10.922 \pm 0.363$
& $0.109 \pm 0.007$ \\
Greedy
& $-9.123 \pm 0.010$
& $-11.404 \pm 0.104$
& $0.454 \pm 0.010$ \\
UCB
& $-9.106 \pm 0.018$
& $-11.366 \pm 0.104$
& $0.442 \pm 0.009$ \\
Random fragments
& $-8.324 \pm 0.035$
& $-10.958 \pm 0.256$
& $0.100 \pm 0.014$ \\
MUG (random fragment)
& $-9.134 \pm 0.018$
& $\mathbf{-11.480 \pm 0.000}$
& $0.472 \pm 0.010$ \\
\midrule
MUG
& $\mathbf{-9.283 \pm 0.027}$
& $\mathbf{-11.480 \pm 0.000}$
& $\mathbf{0.562 \pm 0.019}$ \\
\bottomrule
\end{tabular}
\end{table}

\section{Conclusion}
\label{sec:limitations}

MUG connects molecule-level uncertainty estimates to the substructures that contribute to them. Using a single backward pass without retraining, it assigns signed atom-level contributions that can be aggregated into fragments and, under the stated architectural assumptions, rescaled to sum exactly to predictive variance. Across six molecular property benchmarks, MUG identifies substructures absent from training and is as faithful under occlusion as the best attribution we tested, though it is the only one that also gives an exact signed decomposition, revealing chemical patterns the model has not learned reliably. In a simulated library-design study, attribution-guided fragment selection increases the docking hit rate from 47.2\% to 56.2\% compared with random fragment selection under the same acquisition framework, demonstrating its potential for uncertainty-guided molecular design.

\subsection*{Acknowledgments}

This study was carried out within the "AI-Based Virtual Screening Assistant" project (LIDER15/0033/2024) funded by the National Center for Research and Development (Poland) under the LIDER XV program. The work of B.Z. was funded by "Interpretable and Interactive Multimodal Retrieval in Drug Discovery" project. The „Interpretable and Interactive Multimodal Retrieval in Drug Discovery” project (FENG.02.02-IP.05-0040/23) is carried out within the First Team programme of the Foundation for Polish Science co-financed by the European Union under the European Funds for Smart Economy 2021-2027 (FENG). We gratefully acknowledge Polish high-performance computing infrastructure PLGrid (HPC Center: ACK Cyfronet AGH) for providing computer facilities and support within computational grant no. PLG/2026/019478.

\subsubsection*{Reproducibility Statement}
To ensure the reproducibility of our theoretical claims and empirical findings, we take the following measures:
\begin{itemize}
    \item \textbf{Theoretical Results:} Complete, step-by-step mathematical proofs for all theoretical guarantees, including Theorem~1 regarding the exact summation of molecular uncertainty shares to $\frac{2}{T}\sigma^2(\mathcal{G})$, are provided in Appendix~\ref{app:completeness}.
    \item \textbf{Source Code \& Environment:} The MUG implementation and its environment specifications are available at \url{https://github.com/gmum/MUG}.
    \item \textbf{Datasets \& Preprocessing:} All experiments are conducted on standard, publicly available molecular benchmarks from Therapeutics Data Commons. Data splitting protocols, canonicalization steps (via RDKit), and filtering criteria are detailed in Appendix~\ref{app:datasets} and~\ref{app:training_details}.
    \item \textbf{Hyperparameters \& Training Details:} A comprehensive list of hyperparameters, including GNN architecture choices, learning rates, MC dropout rates, the number of stochastic passes $T$, random seeds, and compute hardware, is documented in Appendix~\ref{app:details}.
\end{itemize}

\subsubsection*{Ethics Statement}
This work uses public, non-human molecular property datasets and involves no human subjects.
Its intended effect is to make failures of molecular property models legible, which supports
rather than undermines safe deployment. We note the dual-use character common to all molecular
property prediction: an acquisition function that designs a focused library toward a
therapeutic target could in principle be pointed at a harmful one. The method confers no
capability that molecule-level uncertainty and standard docking do not already confer, and we
release no models trained on toxicity data for offensive use. The docking study in
\S\ref{sec:application} is computational; docking scores are not affinity measurements and none of
the designed compounds were synthesized.

\bibliographystyle{iclr2027_conference}
\bibliography{references}

\appendix

\section{Proof of Lemma \ref{lem:deviation}}
\label{app:deviation}

\begin{proof}
The activations $\hh^{(j)}$ of pass $j$ influence $\sigma^2$ only through $f_j$ and, via $f_j$,
through $\mu$. Differentiating Eq.~\ref{eq:mu-sigma},
\begin{gather}
\frac{\partial \sigma^2(\G)}{\partial \hh^{(j)}_{mk}}
= \frac{2}{T-1}\sum_{t=1}^{T}\bigl(f_t(\G)-\mu(\G)\bigr)
  \left(\frac{\partial f_t(\G)}{\partial \hh^{(j)}_{mk}}
      - \frac{\partial \mu(\G)}{\partial \hh^{(j)}_{mk}}\right) .
\end{gather}
Since $\partial f_t/\partial \hh^{(j)}_{mk} = 0$ for $t\neq j$ and
$\partial \mu/\partial \hh^{(j)}_{mk} = \frac{1}{T}\,\partial f_j/\partial \hh^{(j)}_{mk}$,
\begin{gather}
\frac{\partial \sigma^2(\G)}{\partial \hh^{(j)}_{mk}}
= \frac{2}{T-1}\left[\bigl(f_j-\mu\bigr)\frac{\partial f_j}{\partial \hh^{(j)}_{mk}}
  - \frac{1}{T}\,\frac{\partial f_j}{\partial \hh^{(j)}_{mk}}\sum_{t=1}^{T}\bigl(f_t-\mu\bigr)\right]
= \frac{2}{T-1}\bigl(f_j-\mu\bigr)\frac{\partial f_j}{\partial \hh^{(j)}_{mk}},
\end{gather}
because $\sum_t (f_t-\mu)=0$. Substituting into Eq.~\ref{eq:mug},
\begin{align}
\Emug_m
&= \frac{1}{T}\sum_{t=1}^{T}\sum_{k=1}^{K} \varsigma^{(t)}_{mk}\,\hh^{(t)}_{mk}
 = \sum_{t=1}^{T}\underbrace{\frac{2}{T(T-1)}}_{\text{constant}}
   \underbrace{\bigl(f_t(\G)-\mu(\G)\bigr)}_{\text{deviation}}
   \sum_{k=1}^{K}\frac{\partial f_t(\G)}{\partial \hh^{(t)}_{mk}}\,\hh^{(t)}_{mk},
\end{align}
which exhibits $\Emug_m$ as $\sum_t c_{m,t}$ with $c_{m,t}\propto f_t-\mu$.
\end{proof}

\section{Proof of Theorem \ref{thm:completeness}}
\label{app:completeness}

We give both the direct derivation, which yields the constant, and the Euler argument, which
explains it.

\paragraph{Direct derivation.} Assume mean-pooling and a linear head shared across the ensemble
members (assumption A5; Appendix~\ref{app:bias} treats per-member heads),
$f_t(\G) = w^{\!\top}\bigl(\frac{1}{M}\sum_m \hh^{(t)}_m\bigr) + b$, so that
$\partial f_t/\partial \hh^{(t)}_{mk} = w_k/M$. Write
$p^{(t)}_m := \frac{1}{M}\sum_k w_k \hh^{(t)}_{mk}$ for the contribution of atom $m$ to
pass $t$, whence $\sum_m p^{(t)}_m = f_t - b$. By Lemma~\ref{lem:deviation},
\begin{equation}
\Emug_m = \frac{2}{T(T-1)}\sum_{t=1}^{T}\bigl(f_t-\mu\bigr)\,p^{(t)}_m .
\end{equation}
Summing over atoms,
\begin{align}
\sum_{m=1}^{M}\Emug_m
&= \frac{2}{T(T-1)}\sum_{t=1}^{T}\bigl(f_t-\mu\bigr)\bigl(f_t - b\bigr) \\
&= \frac{2}{T(T-1)}\left[\sum_{t=1}^{T}\bigl(f_t-\mu\bigr)^2
   + (\mu - b)\underbrace{\sum_{t=1}^{T}\bigl(f_t-\mu\bigr)}_{=\,0}\right] \\
&= \frac{2}{T(T-1)}\,(T-1)\,\sigma^2(\G) \;=\; \frac{2}{T}\,\sigma^2(\G). \qquad\blacksquare
\end{align}

\paragraph{Euler argument.} Let $\Phi = \{\hh^{(t)}_{mk}\}$ denote all final-layer activations
across passes. If $\psi\circ\rho$ is positively homogeneous of degree one, then
$f_t(c\,\Phi) = c\,f_t(\Phi)$ for $c>0$, hence $\mu(c\Phi)=c\,\mu(\Phi)$ and
$\sigma^2(c\Phi) = c^2\,\sigma^2(\Phi)$. Euler's homogeneous function theorem applied to
$\sigma^2$, which is homogeneous of degree two, gives
\begin{equation}
\sum_{t=1}^{T}\sum_{m=1}^{M}\sum_{k=1}^{K}\hh^{(t)}_{mk}\,
\frac{\partial \sigma^2}{\partial \hh^{(t)}_{mk}} \;=\; 2\,\sigma^2(\G),
\end{equation}
and dividing by $T$ (the averaging convention of Eq.~\ref{eq:mug}) yields
Eq.~\ref{eq:completeness}. This route makes clear that the constant $2$ is the degree of
homogeneity of the variance, and that the result does not depend on the head being linear, only
on it being degree-1 homogeneous, which a bias-free ReLU MLP is. It also shows immediately that
the identity holds for sum-pooling (degree-1 homogeneous) and, more surprisingly, for
max-pooling, since $\max(c\,x)=c\max(x)$ for $c>0$.

\paragraph{Invariance to the variance convention.} Repeating the direct derivation with the
biased estimator $\sigma_{\text{b}}^2 = \frac{1}{T}\sum_t (f_t-\mu)^2$ gives
$\partial\sigma_{\text{b}}^2/\partial \hh^{(j)}_{mk} = \frac{2}{T}(f_j-\mu)\,\partial f_j/\partial \hh^{(j)}_{mk}$
and therefore $\sum_m \Emug_m = \frac{2}{T^2}\sum_t (f_t-\mu)^2 = \frac{2}{T}\,\sigma_{\text{b}}^2$.
The constant is unchanged; the identity holds against \emph{whichever} variance was
differentiated. Mixing conventions, backpropagating $\sigma_{\text{b}}^2$ while normalizing by
$\sigma^2$, introduces a spurious factor $\nicefrac{(T-1)}{T}$. The normalized shares
$\hat{E}_m$ of Eq.~\ref{eq:share} are invariant to the choice.

\section{Proof of Proposition \ref{prop:bias}}
\label{app:bias}

\begin{proof}
Let member $t$ have head $\psi_t(z)=w_t^{\!\top}z+b_t$, so
$\partial f_t/\partial \hh^{(t)}_{mk} = w_{t,k}/M$ and
$p^{(t)}_m := \frac{1}{M}\sum_k w_{t,k}\hh^{(t)}_{mk}$ satisfies $\sum_m p^{(t)}_m = f_t - b_t$.
None of these involve $b_t$ differentiably, so by Lemma~\ref{lem:deviation} the value of
$\Emug_m$ depends on the biases only through $f_t-\mu$. Summing over atoms as in
Appendix~\ref{app:completeness},
\begin{align}
\sum_{m}\Emug_m
&= \frac{2}{T(T-1)}\sum_{t}\bigl(f_t-\mu\bigr)\bigl(f_t - b_t\bigr)\\
&= \frac{2}{T(T-1)}\left[\sum_{t}\bigl(f_t-\mu\bigr)^2 - \sum_{t}\bigl(f_t-\mu\bigr)b_t\right]\\
&= \frac{2}{T}\,\sigma^2(\G) \;-\; \frac{2}{T}\,\mathrm{Cov}_t\!\left(f_t,\,b_t\right),
\end{align}
using $\sum_t (f_t-\mu)b_t = \sum_t (f_t-\mu)(b_t-\bar b) = (T-1)\,\mathrm{Cov}_t(f_t,b_t)$, since
$\sum_t (f_t-\mu)=0$. If the bias is shared, $b_t\equiv b$,
the covariance vanishes because $\sum_t(f_t-\mu)=0$, recovering Eq.~\ref{eq:completeness}; the
same holds if $b_t\equiv 0$.
\end{proof}

\section{Exactness and Non-Negative Attribution}
\label{app:signs}

The shares are signed, and one may ask why the positive part alone is not reported, as in Grad-CAM.
Exactness and non-negativity are incompatible for any attribution that is a fixed function of an
atom's own share: the only such attribution summing to the predictive variance is
proportional to that share, so rectification, absolute value and squaring each forfeit the
decomposition as soon as one atom contributes negatively. This appendix states that precisely,
delimits the class of attributions it excludes, and gives one non-negative
attribution lying outside that class.

\paragraph{Setup.} Fix a class of models satisfying the assumptions of
Theorem~\ref{thm:completeness}. Write $s_m=\mathrm{Cov}_t(f_t,p^{(t)}_m)\in\R$ for atom $m$'s \emph{variance share}: a single
number per atom, obtained from its final-layer representation by summing over channels
(giving $p^{(t)}_m$) and taking the covariance over passes. Then $\Emug_m=\nicefrac{2}{T}\,s_m$
by Lemma~\ref{lem:deviation} and $\sum_m s_m=\sigma^2$ by Theorem~\ref{thm:completeness}. We
consider attributions obtained by applying one \emph{pointwise transform} $g$ to every share,
$A_m=g(s_m)$, such as the ReLU, the absolute value or the square. Let $\mathcal{S}\subseteq\R$
be the set of values a share takes across the models in the class and their inputs, which is
all $g$ needs to be defined on, and call a vector of shares $(s_1,\dots,s_M)$ \emph{achievable}
if some model and input produce it.

\begin{remark}[Exactness and non-negative attribution]
\label{rmk:signs}
Let $A_m=g(s_m)$ for a fixed $g:\mathcal{S}\to\R$. Assume the model class is rich enough that any
two values $u_1,u_2\in\mathcal{S}$ are achievable for one atom while the shares of the other atoms
stay the same: up to relabeling the atoms, there are $\xi_2,\dots,\xi_M$ with
$(u_1,\xi_2,\dots,\xi_M)$ and $(u_2,\xi_2,\dots,\xi_M)$ both achievable.
If $\sum_m A_m = c\,\sigma^2$ for every model in the class and every input, with $c\neq0$ constant,
then $g(u)=c\,u$ on $\mathcal{S}$. Hence no non-negative $g$ is complete once some atom attains $s_m<0$.
\end{remark}

\begin{proof}
By Theorem~\ref{thm:completeness}, $\sigma^2=\sum_m s_m$, so the hypothesis
$\sum_m A_m = c\,\sigma^2$ reads
\begin{equation}
\label{eq:signs-hyp}
\sum_{m=1}^{M} g(s_m) \;=\; c\sum_{m=1}^{M} s_m
\qquad\text{for every achievable } (s_1,\dots,s_M).
\end{equation}
Put $\varphi(u)=g(u)-c\,u$, so that Eq.~\ref{eq:signs-hyp} becomes $\sum_m \varphi(s_m)=0$ on
every achievable vector. Fix $u_1,u_2\in\mathcal{S}$ and take $\xi_2,\dots,\xi_M$ as in the
assumption. Applying $\sum_m\varphi(s_m)=0$ to the two achievable vectors
$(u_1,\xi_2,\dots,\xi_M)$ and $(u_2,\xi_2,\dots,\xi_M)$ and subtracting gives
$\varphi(u_1)=\varphi(u_2)$, since the sum does not depend on the order of the atoms and every
shared term cancels. As $u_1,u_2$ were arbitrary, $\varphi$
is constant on $\mathcal{S}$, say $\varphi\equiv\varphi_0$; applying $\sum_m\varphi(s_m)=0$ to any one
achievable vector then gives $M\varphi_0=0$, so $\varphi\equiv0$ and $g(u)=c\,u$. (No regularity
assumption on $g$ is needed: varying one coordinate replaces the measurability condition a
Cauchy-equation argument would otherwise require.)

For the consequence, let $g\geq0$ and suppose some input attains $s_{m_0}<0$. That input has
$\sigma^2>0$ by Corollary~\ref{cor:zero}, so a positive value is achievable too. If $c>0$ then
$g(s_{m_0})=c\,s_{m_0}<0$. If $c<0$ then $g(u)=c\,u<0$ at any achievable $u>0$, and
$\sum_m s_m=\sigma^2>0$ supplies one. Either way $g\geq0$ fails. On a set containing both a negative and a positive value, none of $g=\mathrm{ReLU}$,
$g=|\cdot|$ and $g=(\cdot)^2$ has the form $c\,u$ with $c\neq0$, which gives the three stated cases.
\end{proof}

\paragraph{Scope of the remark.} The constraint applies only to attributions that are a fixed
function of an atom's own share. The input-dependent renormalization
$A_m = c\,\sigma^2\,\mathrm{ReLU}(s_m)\big/\sum_{m'}\mathrm{ReLU}(s_{m'})$ with $c>0$, and with
$A_m\equiv0$ on the inputs where the denominator vanishes, is non-negative and sums to
$c\,\sigma^2$. Those inputs are precisely the ones with $\sigma^2=0$: if every $s_m\le0$, then
$\sum_m s_m=\sigma^2\geq0$ forces every $s_m=0$, and the converse is Corollary~\ref{cor:zero}. It
lies outside the remark because $A_m$ does not depend on $s_m$ alone. Two properties are
surrendered in exchange. An atom's value is no longer
comparable across molecules, and every negative share is mapped to zero, so atoms that
stabilise the ensemble become indistinguishable from atoms with no influence on it. Where a
non-negative map is required, a renormalization of this kind is one suitable construction, provided
magnitudes are not compared across inputs.

That rectification is incompatible with conservation is not a new observation, and it applies to the
final rectification in Grad-CAM whenever its output is read as a decomposition. The contribution of
Remark~\ref{rmk:signs} is its scope: it identifies the full class of fixed rectifications that are
excluded, and shows that input-dependent normalizations are not. It does not quantify the departure from exactness, which
diminishes as $T$ grows because negative shares become less frequent (Appendix~\ref{app:relu}).

\section{Relationship to the Second-Order Decomposition of \citet{bley2025explaining}}
\label{app:covgi}

\paragraph{Their construction.}
\citet{bley2025explaining} attribute the predictive variance
$s^2=\frac{1}{T}\sum_t (y_t-\bar y)^2$ of a $T$-member ensemble to pairs of input features. Writing
$E(\cdot)$ for any first-order attribution, they attribute a product of two member outputs as the
outer product of the two members' explanations, which turns the variance into a covariance over
those explanations, $R = E(s^2;xx^\top) = \mathrm{Cov}_t\!\left(E(y_t;x)\right)$, a $d\times d$
matrix. Putting $\text{Grad}\times\text{Input}$ or LRP in place of $E$ gives their CovGI and CovLRP.
A reader who wants a heatmap rather than a matrix can keep the diagonal (\texttt{diag}), or fold
each off-diagonal term back into the two features it belongs to,
$r^{\mathrm{marg}}_i = R_{ii} + \sum_{j\neq i}\tfrac{1}{2}(R_{ij}+R_{ji})$, which is the column sum
(\texttt{marg}). Below we use the $1/(T-1)$ convention of Eq.~\ref{eq:mu-sigma} for both the
variance and the covariance; the normalized shares do not depend on that choice.

\paragraph{Equivalence at the final layer.}
Now build that matrix at the final-layer node representations $\hh^{(t)}$ instead of at the input,
taking $p^{(t)}_m=\sum_k (\partial f_t/\partial \hh^{(t)}_{mk})\,\hh^{(t)}_{mk}$ as the first-order
attribution of atom $m$ in pass $t$. A covariance matrix is symmetric, so the marginal summary is
its column sum,
\begin{equation}
r^{\mathrm{marg}}_m \;=\; \sum_j R_{mj} \;=\; \mathrm{Cov}_t\Big(p^{(t)}_m,\ \textstyle\sum_j p^{(t)}_j\Big),
\end{equation}
which is how the authors read it themselves: the covariance between one feature's relevance and the
total being explained. Under A1--A2 and A5, Euler's theorem gives $\sum_j p^{(t)}_j = f_t - b$ with
$b$ the shared head bias, so $r^{\mathrm{marg}}_m = \mathrm{Cov}_t(p^{(t)}_m, f_t)$.
Lemma~\ref{lem:deviation} puts $\Emug_m$ at $\nicefrac{2}{T}$ times that same covariance, so
\begin{equation}
\Emug_m \;=\; \frac{2}{T}\, r^{\mathrm{marg}}_m ,
\label{eq:covgi-equivalence}
\end{equation}
and the normalized shares (Eq.~\ref{eq:share}) agree exactly. The covariance form, the signed
contributions and conservation of predictive variance are theirs, and we do not claim them.

\paragraph{When each is exact.}
Their conservation holds when the attribution underneath already sums to the member's output,
$\sum_i E(y_t;x)_i = y_t$, and they are explicit that the choice of technique is otherwise free
``except for the satisfaction of basic conservation properties''. That hypothesis is sufficient but
not necessary: it is enough that the shortfall $y_t-\sum_i E(y_t;x)_i$ be the \emph{same for every
member}, since a quantity constant across members drops out of a covariance over them. At the final
layer this holds under A1--A2 and A5, where the shortfall is the shared head bias, which is why
Eq.~\ref{eq:covgi-equivalence} is exact. At the input, $\text{Grad}\times\text{Input}$ on a network
whose message-passing layers carry biases leaves a shortfall that is not shared: each such bias
passes through that pass's dropout mask, so it varies from pass to pass, and conservation is no
longer guaranteed. Exactness at the input is then assured only by a base attribution that is itself
conservative there; we have not evaluated CovLRP.

\paragraph{One differentiation in place of $T$ explanations.}
At the final layer the covariance need not be formed at all. Only $\psi\circ\rho$ has to be degree-1
homogeneous, the message-passing stack below it can be as deep, nonlinear and biased as one likes,
and a single backpropagation of $\sigma^2(\G)$ through the $T$ passes yields every atom's share
(\S\ref{sec:mug}), with no per-member explanations to store and no matrix to build. The compute is
of the same order as theirs, which they put at $T$ times the cost of explaining one member. Where
the differentiation is applied matters: on trained models it leaves a completeness residual of
$1.26\times 10^{-5}$ at the last GCN layer against $1.96\times 10^{-1}$ at the input
(Table~\ref{tab:ablations}), where the variance is not degree-two homogeneous. The single
differentiation also has a limit their construction does not: where members each have their own
head bias, its sum differs from $\nicefrac{2}{T}\,\sigma^2(\G)$ by exactly
$-\nicefrac{2}{T}\,\mathrm{Cov}_t(f_t,b_t)$ (our Proposition~\ref{prop:bias}), whereas their own
Proposition~1 still applies to such ensembles given a conservative base attribution.

\paragraph{Which summary conserves.}
Conservation belongs to the matrix as a whole, $\sum_{ij} R_{ij} = \sigma^2(\G)$, so keeping only
the diagonal discards exactly the off-diagonal mass:
\begin{equation}
\label{eq:diag-gap}
\sum_m R_{mm} \;=\; \sigma^2(\G) \;-\; \sum_{m\neq j} R_{mj} .
\end{equation}
The diagonal summary is therefore conservative precisely when the off-diagonal covariances sum to
zero, which a message-passing network gives no reason to expect: adjacent atoms share a receptive
field, so their contributions move together. The diagonal is also non-negative by construction,
which its authors note leaves it unable to report a feature that inhibits uncertainty. That it
nonetheless ranks features better in their experiments is not in tension with this: ranking
faithfulness and exactness are different properties, and in our own Table~\ref{tab:ablations}
input-level attribution and a ReLU MLP head with biases both break exactness yet have higher
fidelity than their exact counterparts.
The conservative summary is \texttt{marg}, the one Eq.~\ref{eq:covgi-equivalence} identifies with MUG.

\section{Experimental Details}
\label{app:details}

\subsection{Python environment.}
All experiments were carried out using Python 3.11.5. The principal software dependencies are listed in Table~\ref{tab:software_versions}; the complete set of requirements is provided in the code repository.

\begin{table}[htbp]
    \centering
    \caption{\textbf{Key libraries used in the experiments.}}
    \label{tab:software_versions}
    \begin{tabular}{ll}
        \toprule
        \textbf{Library} & \textbf{Version} \\
        \midrule
        PyTorch          & 2.7.1      \\
        PyTorch Geometric& 2.5.0      \\
        PyTDC            & 0.4.1      \\
        RDKit            & 2022.9.5   \\
        Scikit-learn     & 1.9.0      \\
        Pandas           & 2.2.1      \\
        NumPy            & 1.26.4     \\
        \bottomrule
    \end{tabular}
\end{table}

\subsection{Computational resources.}
Experiments were conducted using a single 72-core NVIDIA Grace CPU operating at 3.1~GHz and a single NVIDIA GH200 GPU with 96~GB of memory. Individual runs used up to 32.0~GB of system RAM.

\subsection{Molecular graph representation.}
Molecules were converted from SMILES strings into undirected molecular graphs using RDKit. Atoms were represented by the 38-dimensional feature vectors listed in Table~\ref{tab:node_features}. Bonds determined the graph connectivity.

\begin{table*}[htbp]
    \centering
    \caption{\textbf{Atom features used by the GCN models.} Each atom is represented by a 38-dimensional feature vector. Neighbor and hydrogen counts exceeding the listed ranges are mapped to the final category.}
    \label{tab:node_features}
    \begin{tabular}{p{0.18\textwidth}p{0.52\textwidth}p{0.18\textwidth}}
        \toprule
        \textbf{Feature} & \textbf{Description} & \textbf{Encoding} \\
        \midrule
        Atomic element
            & Chemical element encoded by atomic number:
              Be, B, C, N, O, F, Na, Mg, P, S, Cl, K, Ca, Br, I,
              or ``other''
            & One-hot (16) \\
        Heavy-neighbor count
            & Number of directly bonded non-hydrogen atoms
            & One-hot (6) \\
        Hydrogen count
            & Total number of attached hydrogens
            & One-hot (5) \\
        Formal charge
            & Formal atomic charge
            & Scalar (1) \\
        Ring membership
            & Whether the atom belongs to a ring
            & Binary (1) \\
        Aromaticity
            & Whether the atom is aromatic
            & Binary (1) \\
        Explicit valence
            & Explicit atomic valence
            & Scalar (1) \\
        Atomic descriptors
            & Crippen contributions to logP and molar refractivity, TPSA
              contribution, Labute ASA contribution, EState index, Gasteiger
              partial charge, and Gasteiger hydrogen partial charge
            & Continuous (7) \\
        \bottomrule
    \end{tabular}
\end{table*}

\subsection{Datasets.}
\label{app:datasets}
We evaluate MUG on six benchmarks from the Therapeutics Data Commons \citep{huang2021therapeutics}: \textbf{three regression tasks}---Caco-2 permeability (Caco2) \citep{wang2016adme}, lipophilicity (Lipophilicity) \citep{wenlock2015experimental}, and aqueous solubility (AqSolDB) \citep{sorkun2019aqsoldb}---and \textbf{three binary classification tasks}---blood--brain barrier penetration (BBBP) \citep{martins2012bayesian}, Tox21 NR-ER \citep{huang2016tox21challenge}, and CYP3A4 inhibition (CYP3A4) \citep{veith2009comprehensive}.

\subsection{Model architecture.}
Unless otherwise stated, each predictor was a graph convolutional network (GCN). Each graph convolutional layer was followed by dropout and a ReLU activation. The resulting node embeddings after the final ReLU activation were aggregated using global mean pooling, and a linear output layer produced one scalar per molecule.

\subsection{Training and model selection.}
\label{app:training_details}
Data were scaffold-split into training, validation, and test sets ($70/10/20\%$). Models were trained with AdamW using binary cross-entropy with logits for classification and mean-squared error for
regression. A StepLR scheduler halved the learning rate every 30 epochs, and weight decay was fixed at $5\times10^{-4}$. Models were selected on the
validation set using RMSE for regression, AUPRC for BBBP and Tox21, and ROC-AUC for CYP3A4, with early stopping after 15 epochs without improvement.

Hyperparameters were selected independently for each dataset based on validation-set performance, using the search space in Table~\ref{tab:hyperparameter_search_space}. The selected configurations are reported in Table~\ref{tab:final_hyperparameters}. Predictive performance of the final models is reported in Table~\ref{tab:predictive-performance-classification} for binary classification and Table~\ref{tab:predictive-performance-regression} for regression.

\begin{table}[htbp]
    \centering
    \caption{\textbf{Hyperparameter search space.}
    For AqSolDB and CYP3A4, batch sizes $\{64,128\}$ were used.}
    \label{tab:hyperparameter_search_space}
    \begin{tabular}{ll}
        \toprule
        \textbf{Hyperparameter} & \textbf{Candidate values} \\
        \midrule
        Learning rate
            & $\{1\times10^{-3},\ 3\times10^{-3},\ 5\times10^{-3}\}$ \\
        Batch size
            & $\{32,\ 64,\ 128\}$ \\
        Number of GCN layers
            & $\{2,\ 3\}$ \\
        Hidden dimension
            & $\{128,\ 256\}$ \\
        Dropout probability
            & $\{0.1,\ 0.2,\ 0.3\}$ \\
        \bottomrule
    \end{tabular}
\end{table}

\begin{table*}[htbp]
    \centering
    \caption{\textbf{Hyperparameters selected for the final models.}
    LR: learning rate; BS: batch size; $L$: number of GCN layers;
    $d_h$: hidden dimension; $p$: dropout probability.}
    \label{tab:final_hyperparameters}
    \begin{tabular}{lccccc}
        \toprule
        \textbf{Dataset}
        & \textbf{LR}
        & \textbf{BS}
        & $\boldsymbol{L}$
        & $\boldsymbol{d_h}$
        & $\boldsymbol{p}$ \\
        \midrule
        Caco-2  & $5 \times 10^{-3}$ & 32  & 3 & 128 & 0.2 \\
        Lipo.   & $3 \times 10^{-3}$ & 32  & 3 & 256 & 0.3 \\
        AqSolDB & $3 \times 10^{-3}$ & 128 & 3 & 256 & 0.1 \\
        BBBP    & $1 \times 10^{-3}$ & 32  & 3 & 256 & 0.1 \\
        Tox21   & $5 \times 10^{-3}$ & 64  & 3 & 256 & 0.3 \\
        CYP3A4  & $3 \times 10^{-3}$ & 128 & 3 & 256 & 0.1 \\
        \bottomrule
    \end{tabular}
\end{table*}

\begin{table}[htbp]
  \centering
  \caption{\textbf{Predictive performance on the binary-classification datasets.}
  Values are reported as mean $\pm$ sample standard deviation over five model
  seeds.}
  \label{tab:predictive-performance-classification}
  \begin{tabular}{llccc}
    \toprule
    Dataset & Partition & Accuracy $\uparrow$ & ROC--AUC $\uparrow$ & AUPRC $\uparrow$ \\
    \midrule
    \multirow{3}{*}{BBBP}
      & Train      & $0.902 \pm 0.007$ & $0.959 \pm 0.004$ & $0.985 \pm 0.002$ \\
      & Validation & $0.891 \pm 0.010$ & $0.918 \pm 0.003$ & $0.974 \pm 0.001$ \\
      & Test       & $0.834 \pm 0.017$ & $0.882 \pm 0.003$ & $0.958 \pm 0.002$ \\
    \addlinespace
    \multirow{3}{*}{Tox21 (NR-ER)}
      & Train      & $0.715 \pm 0.029$ & $0.808 \pm 0.010$ & $0.474 \pm 0.012$ \\
      & Validation & $0.615 \pm 0.041$ & $0.693 \pm 0.005$ & $0.419 \pm 0.006$ \\
      & Test       & $0.620 \pm 0.037$ & $0.701 \pm 0.008$ & $0.413 \pm 0.025$ \\
    \addlinespace
    \multirow{3}{*}{CYP3A4}
      & Train      & $0.848 \pm 0.012$ & $0.926 \pm 0.009$ & $0.884 \pm 0.013$ \\
      & Validation & $0.784 \pm 0.007$ & $0.868 \pm 0.004$ & $0.834 \pm 0.006$ \\
      & Test       & $0.792 \pm 0.007$ & $0.875 \pm 0.006$ & $0.845 \pm 0.008$ \\
    \bottomrule
  \end{tabular}
\end{table}

\begin{table}[htbp]
  \centering
  \caption{\textbf{Predictive performance on the regression datasets.} Values are
  reported as mean $\pm$ sample standard deviation over five model seeds.}
  \label{tab:predictive-performance-regression}
  \begin{tabular}{llccc}
    \toprule
    Dataset & Partition & RMSE $\downarrow$ & MAE $\downarrow$ & $R^2$ $\uparrow$ \\
    \midrule
    \multirow{3}{*}{Caco-2}
        & Train      & $0.498 \pm 0.017$ & $0.402 \pm 0.014$ & $0.613 \pm 0.027$ \\
        & Validation & $0.518 \pm 0.012$ & $0.392 \pm 0.014$ & $0.546 \pm 0.020$ \\
        & Test       & $0.558 \pm 0.023$ & $0.460 \pm 0.021$ & $0.336 \pm 0.054$ \\
    \addlinespace
    \multirow{3}{*}{Lipophilicity}
      & Train      & $0.675 \pm 0.036$ & $0.532 \pm 0.032$ & $0.686 \pm 0.033$ \\
      & Validation & $0.774 \pm 0.016$ & $0.587 \pm 0.020$ & $0.566 \pm 0.018$ \\
      & Test       & $0.771 \pm 0.029$ & $0.619 \pm 0.031$ & $0.577 \pm 0.031$ \\
    \addlinespace
    \multirow{3}{*}{AqSolDB}
      & Train      & $1.005 \pm 0.056$ & $0.703 \pm 0.048$ & $0.801 \pm 0.022$ \\
      & Validation & $1.169 \pm 0.021$ & $0.861 \pm 0.014$ & $0.798 \pm 0.007$ \\
      & Test       & $1.287 \pm 0.024$ & $0.962 \pm 0.015$ & $0.664 \pm 0.013$ \\
    \bottomrule
  \end{tabular}
\end{table}

\subsection{Number of Monte Carlo Dropout Samples} 
\label{app:mc-samples}
\begin{table*}[t]
    \centering
    \caption{
        \textbf{Influence of the number of Monte Carlo samples on $\Delta$Fid.} Values are reported as mean $\pm$ sample standard deviation over five model seeds.
    }
    \label{tab:mc-samples-ablation}
    \resizebox{\textwidth}{!}{%
    \begin{tabular}{lcccccccc}
        \toprule
        & \multicolumn{8}{c}{Number of MC samples} \\
        \cmidrule(lr){2-9}
        Dataset
        & 30
        & 50
        & 100
        & 400
        & 600
        & 800
        & 1600
        & 2000 \\
        \midrule
        AqSolDB
        & $0.253 \pm 0.051$
        & $0.272 \pm 0.054$
        & $0.290 \pm 0.054$
        & $0.299 \pm 0.063$
        & $0.305 \pm 0.059$
        & $0.303 \pm 0.063$
        & $0.308 \pm 0.063$
        & $0.307 \pm 0.063$ \\

        BBBP
        & $0.150 \pm 0.017$
        & $0.156 \pm 0.015$
        & $0.163 \pm 0.010$
        & $0.170 \pm 0.012$
        & $0.176 \pm 0.017$
        & $0.172 \pm 0.015$
        & $0.176 \pm 0.014$
        & $0.177 \pm 0.011$ \\

        CYP3A4
        & $0.109 \pm 0.024$
        & $0.110 \pm 0.030$
        & $0.114 \pm 0.029$
        & $0.118 \pm 0.031$
        & $0.119 \pm 0.025$
        & $0.118 \pm 0.024$
        & $0.121 \pm 0.026$
        & $0.119 \pm 0.027$ \\

        Caco2
        & $0.101 \pm 0.025$
        & $0.118 \pm 0.030$
        & $0.149 \pm 0.038$
        & $0.185 \pm 0.047$
        & $0.188 \pm 0.053$
        & $0.196 \pm 0.046$
        & $0.197 \pm 0.049$
        & $0.198 \pm 0.048$ \\

        Lipophilicity
        & $0.159 \pm 0.019$
        & $0.172 \pm 0.018$
        & $0.178 \pm 0.017$
        & $0.188 \pm 0.015$
        & $0.190 \pm 0.019$
        & $0.189 \pm 0.015$
        & $0.191 \pm 0.017$
        & $0.191 \pm 0.019$ \\

        Tox21
        & $0.164 \pm 0.037$
        & $0.185 \pm 0.041$
        & $0.199 \pm 0.040$
        & $0.214 \pm 0.047$
        & $0.218 \pm 0.043$
        & $0.221 \pm 0.048$
        & $0.223 \pm 0.042$
        & $0.225 \pm 0.047$ \\
        \bottomrule
    \end{tabular}%
    }
\end{table*}

Table~\ref{tab:mc-samples-ablation} examines the sensitivity of $\Delta\mathrm{Fid}$ to the number of Monte Carlo dropout samples. Fidelity generally improves as the number of samples increases, with the largest gains occurring between 30 and 400 samples. Beyond approximately 800 samples, the results stabilize: increasing the sample count from 800 to 2000 changes the macro-average $\Delta\mathrm{Fid}$ only from $0.200$ to $0.203$, and the differences for individual datasets are small relative to the variation across trained models. We therefore use $T=800$ throughout the main experiments, as it provides a reliable estimate of predictive uncertainty while avoiding the substantially greater computational cost of 1600 or 2000 stochastic forward passes.

\clearpage
\section{Evaluation metrics}
\label{app:evaluation-metrics}

Let $\sigma(\G)$ denote the predictive standard deviation for
molecule $\G$. For occlusion metrics, we rank atoms by signed
attribution and set $k=\lceil0.1M\rceil$, where $M$ is the number
of atoms. The sets $\mathrm{top}_k$ and $\mathrm{bot}_k$ contain
the $k$ highest- and lowest-ranked atoms, respectively.
We write $\G\setminus S$ for the graph with the input features
of atoms in $S$ zeroed, leaving topology unchanged.

\paragraph{(i) Relative completeness residual.}
We measure the relative discrepancy between summed atom-level
attributions and the scaled predictive variance specified by
Theorem~\ref{thm:completeness}:
\begin{equation}
\label{eq:residual}
r(\G)=
\frac{\left|\sum_m \Emug_m-\frac{2}{T}\sigma^2(\G)\right|}
     {\frac{2}{T}\sigma^2(\G)}.
\end{equation}
Lower values indicate better completeness. For MUG, the residual
is zero up to numerical precision when the theorem's assumptions
hold. The relative residual is defined for $\sigma^2(\G)>0$.

\paragraph{(ii) Top-ranked occlusion fidelity.}
We measure the relative reduction in predictive standard
deviation after masking the highest-ranked atoms:
\begin{equation}
\label{eq:fid}
\mathrm{Fid}^{\downarrow}(\G,k)=
\frac{\sigma(\G)-\sigma(\G\setminus\mathrm{top}_k)}
     {\sigma(\G)}.
\end{equation}
Positive values indicate reduced uncertainty; negative values
indicate increased uncertainty.

\paragraph{(iii) Controlled fidelity.}
To control for the number of masked atoms, we compare top-ranked
occlusion with masking the same number of lowest-ranked atoms:
\begin{equation}
\label{eq:controlled-fid}
\begin{aligned}
\mathrm{Fid}^{\uparrow}(\G,k)
&=
\frac{\sigma(\G)-\sigma(\G\setminus\mathrm{bot}_k)}
     {\sigma(\G)},\\
\Delta\mathrm{Fid}(\G,k)
&=
\mathrm{Fid}^{\downarrow}(\G,k)
-\mathrm{Fid}^{\uparrow}(\G,k).
\end{aligned}
\end{equation}
Positive controlled fidelity indicates that top-ranked masking
yields lower uncertainty than bottom-ranked masking.

\paragraph{(iv) Selectivity rate.}
To complement the magnitude-sensitive fidelity scores, we
measure how often top-ranked masking yields lower uncertainty
than bottom-ranked masking, assigning half credit to ties.
For $N$ molecules with valid scores, let
$\Delta_i=\Delta\mathrm{Fid}(\G_i,k_i)$. We define
\begin{equation}
\label{eq:selectivity}
\mathrm{SR}
=
\frac{1}{N}\sum_{i=1}^{N}
\left(
\mathbf{1}[\Delta_i>0]
+\frac{1}{2}\mathbf{1}[\Delta_i=0]
\right).
\end{equation}
Unlike mean controlled fidelity, selectivity depends only on
the direction of the comparison, preventing large normalized
scores from dominating the result.

\clearpage
\section{Additional Results}
\label{app:results}

\subsection{MUG exact variance decomposition}
\label{app:variance_decomposition}
Tables~\ref{tab:residual} and~\ref{tab:residual-by-dataset} report the empirical completeness residual defined in Eq.~\ref{eq:residual}. MUG yields the lowest aggregate residuals, with a mean dataset median of $7.98\times10^{-6}$ and a mean dataset P95 of $3.69\times10^{-5}$, and maintains near-zero residuals across all six datasets. Applying $\operatorname{ReLU}$ or taking absolute values produces similar median residuals but consistently larger P95 values, indicating that discarding signed contributions primarily degrades completeness in the tails of the molecule-level distribution. In contrast, input saliency yields residuals on the order of $10^{3}$—approximately eight orders of magnitude larger than those of MUG—confirming that it does not provide an additive decomposition of predictive variance.

\begin{table}[t]
\caption{\textbf{Aggregate completeness residuals.}
Completeness residual $r(\G)$ (Eq.~\ref{eq:residual}) for MUG and alternative attribution variants. We compute the median and P95 separately within each dataset and report their equally weighted means across the six datasets. Results use a GCN backbone, a scaffold split, five seeds, and $T=800$ MC-dropout samples. $^{\dagger}$Input saliency is included as a non-decomposition negative control.}
\label{tab:residual}
\centering
\scriptsize
\setlength{\tabcolsep}{4pt}
\renewcommand{\arraystretch}{1.15}

\begin{adjustbox}{max width=\linewidth}
\begin{tabular}{lcc}
\toprule
Attribution
& \makecell{Mean of dataset\\medians $\downarrow$}
& \makecell{Mean of dataset\\P95 values $\downarrow$} \\
\midrule

\textbf{MUG}
& $\mathbf{(7.98 \pm 0.27)\times10^{-6}}$
& $\mathbf{(3.69 \pm 0.25)\times10^{-5}}$ \\

$\operatorname{ReLU}(\mathrm{MUG})$
& $(8.10 \pm 0.27)\times10^{-6}$
& $(5.71 \pm 2.57)\times10^{-5}$ \\

$|\mathrm{MUG}|$
& $(8.10 \pm 0.27)\times10^{-6}$
& $(7.25 \pm 5.06)\times10^{-5}$ \\

Input saliency$(\sigma^2)^{\dagger}$
& $(2.29 \pm 0.09)\times10^{3}$
& $(4.21 \pm 0.23)\times10^{3}$ \\

\bottomrule
\end{tabular}
\end{adjustbox}
\end{table}

\begin{table*}[t]
\caption{\textbf{Per-dataset completeness residuals.}
For each dataset and seed, we compute the median and P95 of the molecule-level completeness residuals. Values are the mean $\pm$ standard deviation across five random seeds. Results use a GCN backbone, a scaffold split, and $T=800$ MC-dropout samples. $^{\dagger}$Input saliency is included as a non-decomposition negative
control.}
\label{tab:residual-by-dataset}
\centering
\scriptsize
\setlength{\tabcolsep}{2.5pt}
\renewcommand{\arraystretch}{1.15}

\begin{adjustbox}{max width=\textwidth}
\begin{tabular}{llcccccc}
\toprule
Attribution
& Statistic
& Caco2
& Lipophilicity
& AqSolDB
& BBBP
& Tox21
& CYP3A4 \\
\midrule

\multirow{2}{*}{\textbf{MUG}}
& Median
& $\mathbf{(3.50\pm0.12)\times10^{-5}}$
& $\mathbf{(3.46\pm0.26)\times10^{-6}}$
& $\mathbf{(7.10\pm0.71)\times10^{-6}}$
& $\mathbf{(1.68\pm0.34)\times10^{-6}}$
& $\mathbf{(2.01\pm0.21)\times10^{-7}}$
& $\mathbf{(4.31\pm0.64)\times10^{-7}}$ \\
& P95
& $\mathbf{(1.20\pm0.13)\times10^{-4}}$
& $\mathbf{(2.61\pm0.33)\times10^{-5}}$
& $\mathbf{(4.86\pm0.38)\times10^{-5}}$
& $\mathbf{(1.77\pm0.19)\times10^{-5}}$
& $\mathbf{(3.36\pm0.42)\times10^{-6}}$
& $\mathbf{(6.11\pm0.77)\times10^{-6}}$ \\
\addlinespace

\multirow{2}{*}{$\operatorname{ReLU}(\mathrm{MUG})$}
& Median
& $(3.50\pm0.12)\times10^{-5}$
& $(3.55\pm0.24)\times10^{-6}$
& $(7.64\pm0.55)\times10^{-6}$
& $(1.70\pm0.35)\times10^{-6}$
& $(2.18\pm0.21)\times10^{-7}$
& $(4.93\pm1.13)\times10^{-7}$ \\
& P95
& $(1.20\pm0.13)\times10^{-4}$
& $(2.80\pm0.33)\times10^{-5}$
& $(7.30\pm2.11)\times10^{-5}$
& $(1.88\pm0.15)\times10^{-5}$
& $(7.95\pm6.28)\times10^{-6}$
& $(9.51\pm15.13)\times10^{-5}$ \\
\addlinespace

\multirow{2}{*}{$|\mathrm{MUG}|$}
& Median
& $(3.50\pm0.12)\times10^{-5}$
& $(3.55\pm0.24)\times10^{-6}$
& $(7.64\pm0.55)\times10^{-6}$
& $(1.70\pm0.35)\times10^{-6}$
& $(2.18\pm0.21)\times10^{-7}$
& $(4.93\pm1.13)\times10^{-7}$ \\
& P95
& $(1.20\pm0.13)\times10^{-4}$
& $(2.82\pm0.32)\times10^{-5}$
& $(7.64\pm2.49)\times10^{-5}$
& $(1.88\pm0.15)\times10^{-5}$
& $(8.59\pm7.63)\times10^{-6}$
& $(1.83\pm3.04)\times10^{-4}$ \\
\addlinespace

\multirow{2}{*}{Input saliency$(\sigma^2)^{\dagger}$}
& Median
& $(1.63\pm0.22)\times10^{3}$
& $(2.13\pm0.13)\times10^{3}$
& $(2.73\pm0.21)\times10^{3}$
& $(1.37\pm0.11)\times10^{3}$
& $(2.67\pm0.30)\times10^{3}$
& $(3.18\pm0.20)\times10^{3}$ \\
& P95
& $(1.83\pm0.21)\times10^{3}$
& $(4.24\pm0.51)\times10^{3}$
& $(4.52\pm0.33)\times10^{3}$
& $(3.60\pm0.92)\times10^{3}$
& $(5.45\pm0.39)\times10^{3}$
& $(5.60\pm0.51)\times10^{3}$ \\
\bottomrule
\end{tabular}
\end{adjustbox}
\end{table*}

\subsection{Comparison with Integrated Gradients}
\label{app:ig-comparison}

\paragraph{Final-layer equivalence.}
We numerically verified the equivalence between zero-baseline
Integrated Gradients and variance-rescaled MUG on all test molecules
across the six datasets. After aggregation over stochastic passes
and feature channels, the maximum absolute difference between
IG atom attributions and $\frac{T}{2}\Emug_m$ was below
$6.4\times10^{-8}$, consistent with the theoretical identity
up to floating-point precision.

\paragraph{Input-level comparison.}
We additionally compared Integrated Gradients with the input-level
gradient--input variant, denoted $\mathrm{MUG}_{\mathrm{input}}$,
using predictive variance as the common attribution target.
Table~\ref{tab:ig-input} reports controlled occlusion fidelity.
MUG achieves higher classification fidelity, whereas IG achieves
higher regression fidelity; neither method consistently
outperforms the other.

\begin{table}[t]
\centering
\caption{Input-level uncertainty attribution.
Values are three-task macro-averages of $\Delta\mathrm{Fid}$
within regression and classification. Higher is better.}
\label{tab:ig-input}
\begin{tabular}{lcc}
\toprule
Method & Regression & Classification \\
\midrule
$\mathrm{IG}_{\mathrm{input}}$  & $\mathbf{0.398}$ & 0.376 \\
$\mathrm{MUG}_{\mathrm{input}}$ & 0.380 & $\mathbf{0.418}$ \\
\bottomrule
\end{tabular}
\end{table}

\subsection{Computational cost}
\label{app:computational_cost}

\begin{figure}[t]
  \centering
  \includegraphics[width=1\linewidth]{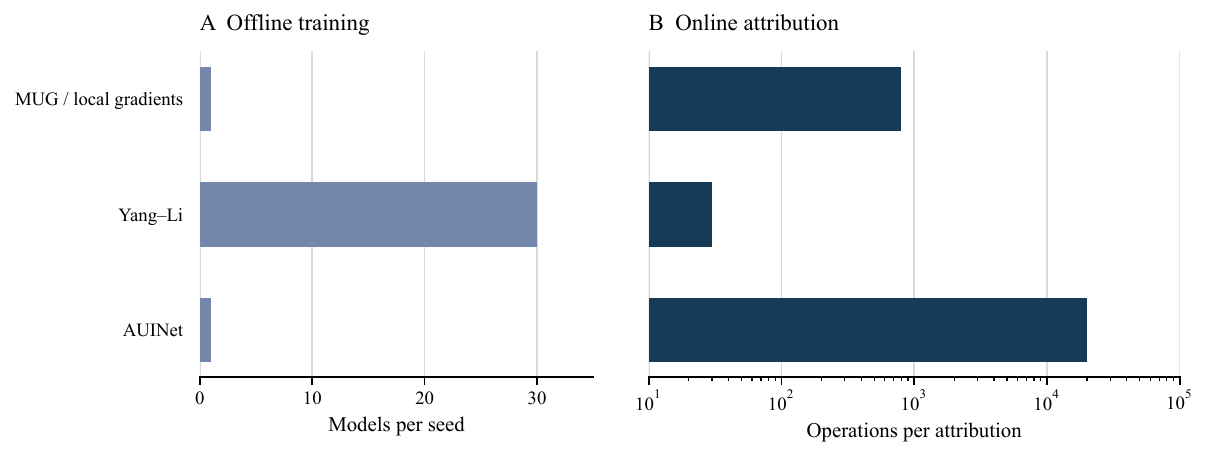}
  \caption{\textbf{Offline and online computational requirements.} The left panel reports the number of independently trained models per dataset and seed. The right panel reports method-specific operations for one atom attribution on a logarithmic scale. For the MUG / local gradients methods, values count MC forward--backward sample equivalents with $T=800$; Yang--Li uses $E=30$ ensemble-member forward passes. AUINet averages 10 uncertainty estimates, each comprising 10 refinement iterations with 200 MC-dropout samples, resulting in $10\times10\times200=20,000$ internal sample updates.}
  \label{fig:computational_cost}
\end{figure}

Figure~\ref{fig:computational_cost} summarizes the offline training and online attribution requirements of MUG in comparison with competing methods.
In terms of offline training (Figure~\ref{fig:computational_cost}, left panel), MUG utilizes standard GNN architectures with Monte-Carlo dropout, requiring only a single model to be trained per dataset and seed. In contrast, deep ensemble methods such as \citet{yang2023explainable} require training $E=30$ independently initialized models, scaling offline compute linearly with ensemble size.
For online inference and attribution (Figure~\ref{fig:computational_cost}, right panel), MUG derives exact signed atom-level contributions through a single backward pass of the predictive variance across the $T=800$ stochastic forward passes. This incurs substantially lower overhead than iterative explanation frameworks; for example, AUINet~\citep{qian2026atomic} performs $10$ repeated refinement loops of $200$ MC passes ($20{,}000$ sample updates total), requiring over $25\times$ more compute. MUG thus achieves provable completeness and high fidelity without necessitating ensemble retraining or computationally intensive optimization at test time.

\clearpage
\subsection{What the model has not seen: localized uncertainty around unseen atom types}
\label{app:unseen-atoms}

\begin{figure}[t]
  \centering
  \includegraphics[width=0.8\linewidth]{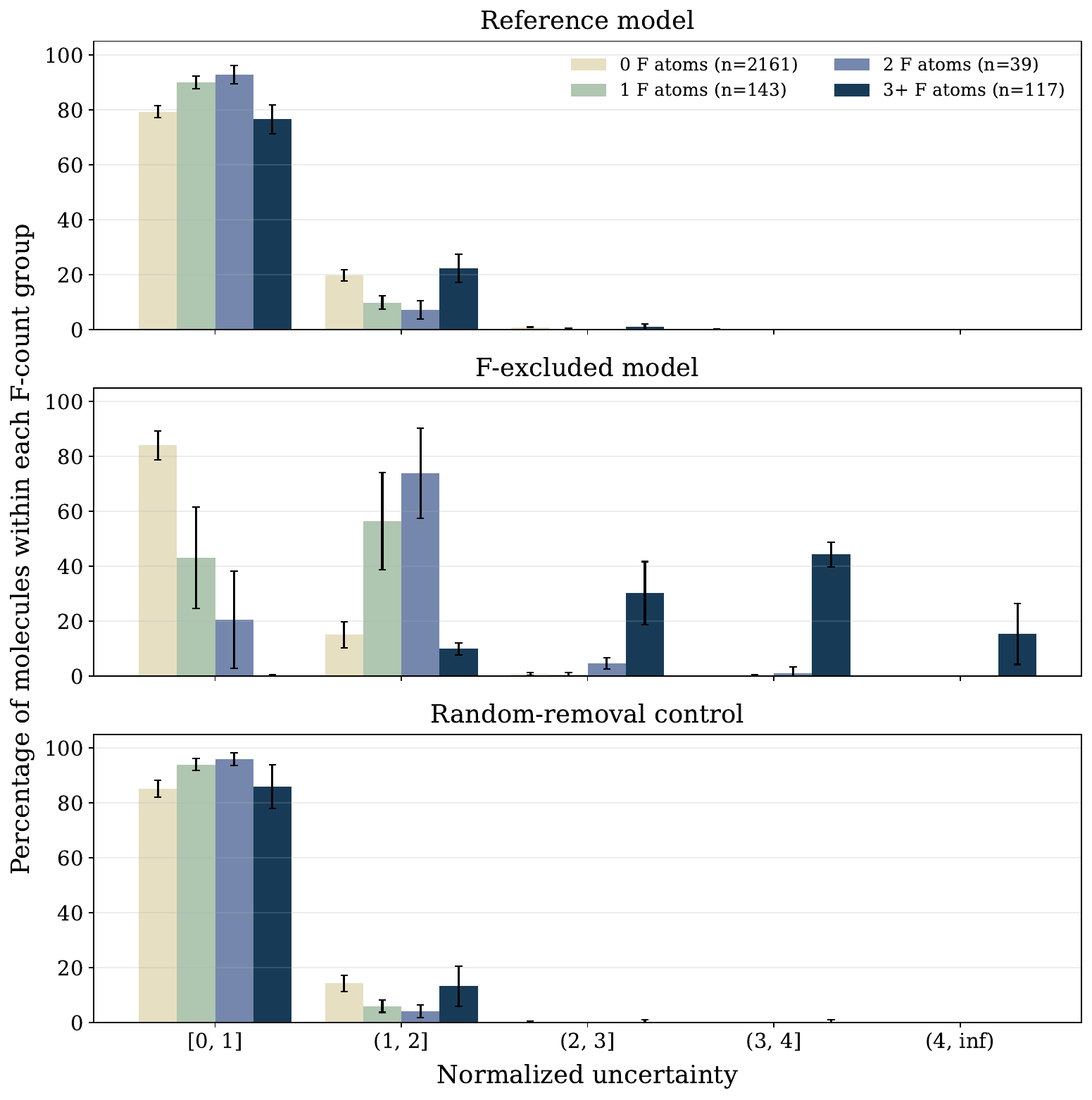}
  \caption{\textbf{Excluding fluorine-containing molecules from training selectively increases uncertainty for fluorinated test molecules.} Distribution of normalized epistemic uncertainty in the CYP3A4 test set, stratified by the number of fluorine atoms in each molecule. Predictive standard deviations are normalized by the pooled 80th percentile obtained from the reference models. Bars show the mean percentage of molecules in each uncertainty interval, and error bars denote $\pm$ one standard deviation across five random seeds. Under fluorine exclusion, fluorinated molecules shift toward higher uncertainty intervals, with the strongest shift for molecules containing three or more fluorine atoms. This pattern is absent in the reference model and the random-removal control, indicating that it results from the systematic exclusion of fluorine-containing training molecules rather than from the reduced training-set size. Group sizes are reported in the legend.}
\label{fig:CYP3A4_uncertainty_histogram}
\end{figure}

Figure~\ref{fig:CYP3A4_uncertainty_histogram} shows the distribution of uncertainty assigned to entire molecules under three training scenarios. The reference model is trained on the complete CYP3A4 training set. The F-excluded model is trained after removing all fluorine-containing molecules, whereas the random-removal control is trained after removing the same number of randomly selected molecules. The reference and random-removal models exhibit similar uncertainty distributions. In contrast, the F-excluded model shows a large distributional shift for fluorinated molecules, with the magnitude of the shift increasing with the number of fluorine atoms in a molecule.

\begin{figure}[t]
  \centering
  \includegraphics[width=0.8\linewidth]{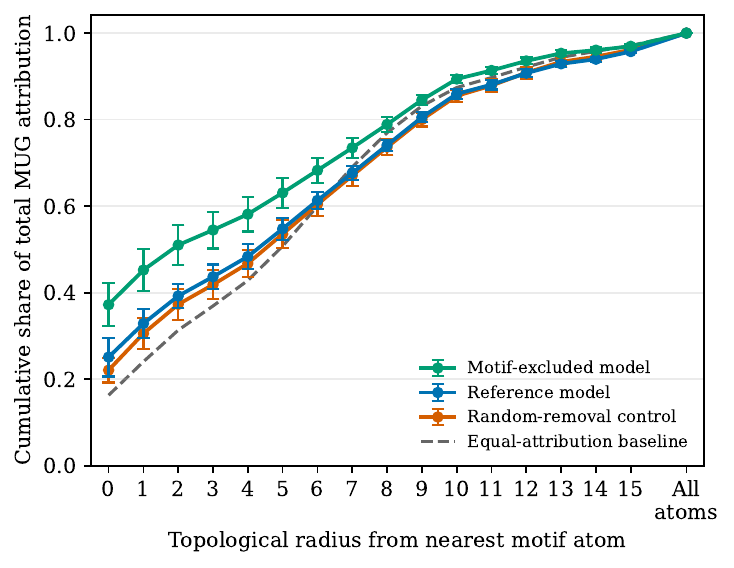}
 \caption{\textbf{Models trained without sulfone-containing molecules concentrate uncertainty around sulfone groups in the test set.} This result is shown for the Lipophilicity dataset. Curves represent cumulative MUG attribution within $r$ bonds of the nearest sulfone-group atom.}
\label{fig:Lipo_Sulfone_cumulative_distance}
\end{figure}

We next test whether the same behavior extends from an unseen atom type to an unseen molecular motif. We exclude sulfone-containing molecules from the Lipophilicity training set and compare the resulting model with the reference and random-removal models. Figure~\ref{fig:Lipo_Sulfone_cumulative_distance} shows that the motif-excluded model assigns a larger fraction of its MUG attribution directly to sulfone-group atoms and their immediate neighborhoods. The separation is greatest at short topological distances and decreases as the radius expands, demonstrating that the additional uncertainty is localized around the withheld motif.

\begin{figure}[t]
  \centering
  \includegraphics[width=0.8\linewidth]{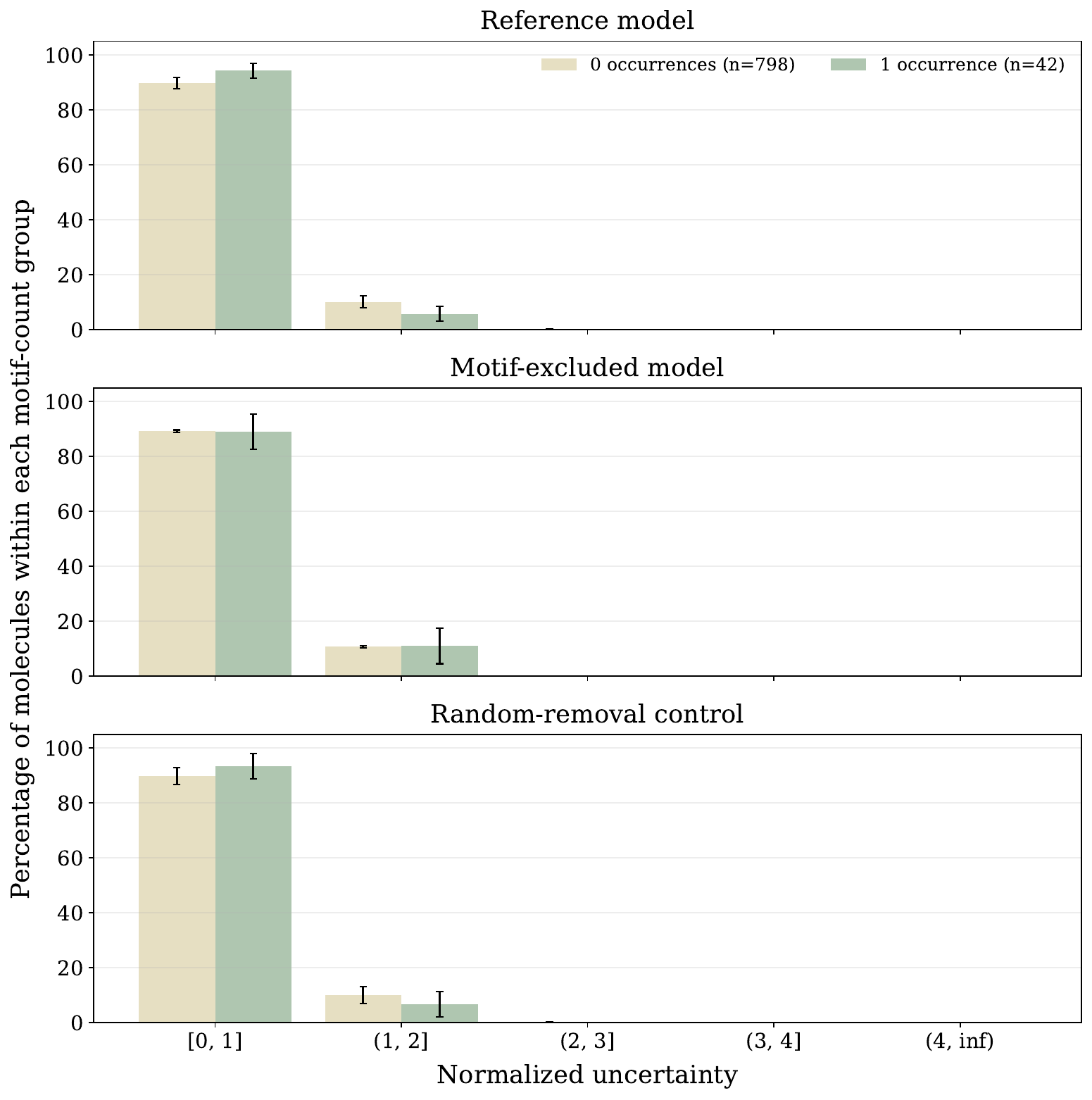}
  \caption{\textbf{Excluding sulfone-containing molecules from training selectively increases uncertainty for sulfone-containing test molecules.} Distribution of normalized epistemic uncertainty in the Lipophilicity test set. Predictive standard deviations are normalized by the pooled 80th percentile obtained from the reference models. Bars show the mean percentage of molecules in each uncertainty interval, and error bars denote $\pm$ one standard deviation across five random seeds.}
\label{fig:Lipo_Sulfone_uncertainty_histogram}
\end{figure}

At the molecule level, sulfone exclusion produces a smaller shift than fluorine exclusion. Sulfone-containing test molecules move modestly from the lowest normalized uncertainty interval toward the next interval (Fig.~\ref{fig:Lipo_Sulfone_uncertainty_histogram}). We hypothesize that excluding a molecular motif creates a less unfamiliar chemical environment than excluding an entire atom type. In the atom-exclusion setting, the model encounters an atom type that was absent from the training data. In the motif-exclusion setting, the individual atom types are known to the model, and only their specific arrangement and bonding topology are unseen.

\clearpage
\subsection{Occlusion Fidelity of Uncertainty Attributions}
\label{app:occlusion}
\paragraph{Evaluation protocol.}
We provide implementation details for the comparisons in \S\ref{sec:faithful}. For each molecule with $M$ atoms, we rank the atom-level scores on the unmodified graph and separately mask the $k=\lceil0.1M\rceil$ highest- and lowest-ranked atoms. Scores are ranked by their signed values, without taking absolute values. Masking sets the selected input atom-feature vectors to zero while retaining all atoms, bonds, and bond-only features. For the bond-message representations used by Yang \& Li and AUINet, we also zero the corresponding source-atom features embedded in outgoing directed-bond feature vectors. We then recompute uncertainty on each masked graph without retraining the model.

\paragraph{Yang \& Li.}
We use the authors' released implementation of \citet{yang2023explainable}. Each ensemble comprises $E=30$ independently trained members optimized using the released heteroscedastic Gaussian loss. After training, we apply the authors' post-hoc recalibration procedure, jointly fine-tuning the variance heads while keeping all remaining model parameters fixed. Evaluation is restricted to the three regression datasets, Caco2, Lipophilicity, and AqSolDB, because the released implementation supports only regression. 

\paragraph{AUINet.}
We use the released AUINet implementation of \citet{qian2026atomic}. Classification uses binary cross-entropy, whereas our regression adapter uses a Gaussian negative log-likelihood with a positive scale obtained through a softplus transformation. We use ten refinement iterations with 200 internal MC-dropout samples per iteration and average $R=10$ repeated uncertainty estimates. Atom-level uncertainty is computed from the representation variances returned at the final refinement iteration: we take the square root of each coordinate-wise variance and then average over hidden coordinates and repetitions. Following the molecule-level aggregation described in the AUINet paper, molecular uncertainty is defined as the mean of these atom-level scores.

\paragraph{Detailed results.} Detailed occlusion results are reported separately for Caco2 (Table~\ref{tab:appendix-all-metrics-caco2}), Lipophilicity (Table~\ref{tab:appendix-all-metrics-lipophilicity}), AqSolDB (Table~\ref{tab:appendix-all-metrics-aqsoldb}), BBBP (Table~\ref{tab:appendix-all-metrics-bbbp}), Tox21 (Table~\ref{tab:appendix-all-metrics-tox21}), and CYP3A4 (Table~\ref{tab:appendix-all-metrics-cyp3a4}). These tables extend the main comparison by reporting both the magnitude of uncertainty changes and their directional consistency across test molecules.

\begin{table*}[t]
\setlength{\aboverulesep}{0.3ex}
\setlength{\belowrulesep}{0.3ex}
\caption{\textbf{All occlusion-fidelity metrics on Caco2.}
Cells report mean $\pm$ sample standard deviation over five seeds.
Best five-seed means are bold and second-best are underlined.}
\label{tab:appendix-all-metrics-caco2}
\centering
\scriptsize
\setlength{\tabcolsep}{2.4pt}
\renewcommand{\arraystretch}{1.50}
\begin{adjustbox}{max width=\textwidth}
\begin{tabular}{lccccccc}
\toprule
Atom attribution
& $\Delta\mathrm{Fid}\,\uparrow$
& $\mathrm{Fid}^{\downarrow}\,\uparrow$
& \makecell{Top decrease\\rate (\%) $\uparrow$}
& \makecell{Bottom non-decrease\\rate (\%) $\uparrow$}
& \makecell{Selectivity \\ rate (\%) $\uparrow$}
& \makecell{Strong directional \\ rate (\%) $\uparrow$}
& \makecell{Mean\\direction $\uparrow$} \\
\midrule
Random
& $0.003 \pm 0.004$
& $0.047 \pm 0.017$
& $78.1 \pm 8.8$
& $22.4 \pm 7.7$
& $52.1 \pm 1.7$
& $15.4 \pm 2.3$
& $0.042 \pm 0.034$ \\

Degree
& $0.165 \pm 0.073$
& $0.096 \pm 0.054$
& $87.0 \pm 17.0$
& $\underline{85.9 \pm 6.7}$
& $91.8 \pm 10.3$
& $\underline{75.2 \pm 20.1}$
& $0.835 \pm 0.206$ \\

Saliency
& $\mathbf{0.212 \pm 0.067}$
& $\mathbf{0.134 \pm 0.044}$
& $92.6 \pm 10.9$
& $\mathbf{87.7 \pm 5.1}$
& $\mathbf{96.0 \pm 5.9}$
& $\mathbf{81.0 \pm 14.4}$
& $\mathbf{0.921 \pm 0.119}$ \\

GNNExplainer
& $0.016 \pm 0.009$
& $0.051 \pm 0.016$
& $80.7 \pm 7.9$
& $27.3 \pm 7.7$
& $58.0 \pm 5.1$
& $20.8 \pm 3.5$
& $0.160 \pm 0.102$ \\

Yang \& Li (aleatoric)
& $0.097 \pm 0.018$
& $0.073 \pm 0.017$
& $85.5 \pm 11.6$
& $78.1 \pm 12.1$
& $89.9 \pm 8.7$
& $65.1 \pm 14.5$
& $0.798 \pm 0.174$ \\

Yang \& Li (epistemic)
& $-0.134 \pm 0.111$
& $-0.268 \pm 0.123$
& $6.6 \pm 5.2$
& $69.2 \pm 5.3$
& $25.9 \pm 12.5$
& $4.3 \pm 3.0$
& $-0.481 \pm 0.250$ \\

Yang \& Li (total)
& $0.014 \pm 0.037$
& $-0.015 \pm 0.034$
& $45.1 \pm 18.4$
& $71.3 \pm 12.8$
& $61.0 \pm 16.4$
& $37.6 \pm 18.6$
& $0.220 \pm 0.328$ \\

AUINet
& $0.036 \pm 0.011$
& $0.054 \pm 0.015$
& $\mathbf{99.7 \pm 0.7}$
& $23.1 \pm 15.5$
& $82.6 \pm 10.7$
& $22.9 \pm 15.4$
& $0.653 \pm 0.215$ \\

\midrule
MUG
& $\underline{0.194 \pm 0.051}$
& $\underline{0.132 \pm 0.040}$
& $\underline{92.7 \pm 9.5}$
& $76.8 \pm 2.3$
& $\underline{94.2 \pm 7.5}$
& $71.3 \pm 8.8$
& $\underline{0.884 \pm 0.151}$ \\

\bottomrule
\end{tabular}
\end{adjustbox}
\end{table*}
\begin{table*}[t]
\setlength{\aboverulesep}{0.3ex}
\setlength{\belowrulesep}{0.3ex}
\caption{\textbf{All occlusion-fidelity metrics on Lipophilicity.}
Cells report mean $\pm$ sample standard deviation over five seeds.
Best five-seed means are bold and second-best are underlined.}
\label{tab:appendix-all-metrics-lipophilicity}
\centering
\scriptsize
\setlength{\tabcolsep}{2.4pt}
\renewcommand{\arraystretch}{1.50}
\begin{adjustbox}{max width=\textwidth}
\begin{tabular}{lccccccc}
\toprule
Atom attribution
& $\Delta\mathrm{Fid}\,\uparrow$
& $\mathrm{Fid}^{\downarrow}\,\uparrow$
& \makecell{Top decrease\\rate (\%) $\uparrow$}
& \makecell{Bottom non-decrease\\rate (\%) $\uparrow$}
& \makecell{Selectivity \\ rate (\%) $\uparrow$}
& \makecell{Strong directional \\ rate (\%) $\uparrow$}
& \makecell{Mean\\direction $\uparrow$} \\
\midrule
Random
& $0.001 \pm 0.006$
& $-0.010 \pm 0.017$
& $53.5 \pm 6.1$
& $46.2 \pm 6.6$
& $49.1 \pm 0.7$
& $22.9 \pm 1.1$
& $-0.018 \pm 0.014$ \\

Degree
& $0.125 \pm 0.150$
& $-0.050 \pm 0.052$
& $41.4 \pm 6.7$
& $58.0 \pm 11.1$
& $52.5 \pm 10.1$
& $24.6 \pm 6.9$
& $0.049 \pm 0.203$ \\

Saliency
& $\underline{0.176 \pm 0.010}$
& $\underline{0.125 \pm 0.022}$
& $79.7 \pm 4.7$
& $\underline{71.8 \pm 5.0}$
& $83.6 \pm 3.1$
& $\underline{56.6 \pm 1.8}$
& $0.672 \pm 0.061$ \\

GNNExplainer
& $0.007 \pm 0.005$
& $-0.006 \pm 0.018$
& $55.0 \pm 6.1$
& $47.2 \pm 6.9$
& $52.1 \pm 1.1$
& $24.0 \pm 2.2$
& $0.042 \pm 0.021$ \\

Yang \& Li (aleatoric)
& $0.133 \pm 0.008$
& $0.120 \pm 0.008$
& $\underline{92.0 \pm 1.7}$
& $61.6 \pm 7.4$
& $\mathbf{93.4 \pm 0.7}$
& $54.9 \pm 6.0$
& $\mathbf{0.868 \pm 0.015}$ \\

Yang \& Li (epistemic)
& $-0.024 \pm 0.081$
& $-0.204 \pm 0.074$
& $21.0 \pm 4.7$
& $\mathbf{88.1 \pm 2.7}$
& $48.6 \pm 10.5$
& $17.2 \pm 3.8$
& $-0.029 \pm 0.210$ \\

Yang \& Li (total)
& $0.066 \pm 0.016$
& $0.037 \pm 0.018$
& $62.9 \pm 6.9$
& $69.3 \pm 3.0$
& $71.1 \pm 6.0$
& $41.5 \pm 4.0$
& $0.422 \pm 0.121$ \\

AUINet
& $-0.008 \pm 0.005$
& $0.029 \pm 0.007$
& $\mathbf{92.6 \pm 5.3}$
& $0.9 \pm 0.9$
& $40.3 \pm 5.7$
& $0.8 \pm 0.8$
& $-0.195 \pm 0.115$ \\

\midrule
MUG
& $\mathbf{0.190 \pm 0.017}$
& $\mathbf{0.153 \pm 0.025}$
& $84.4 \pm 3.7$
& $70.3 \pm 9.3$
& $\underline{87.7 \pm 1.6}$
& $\mathbf{59.1 \pm 5.6}$
& $\underline{0.754 \pm 0.033}$ \\

\bottomrule
\end{tabular}
\end{adjustbox}
\end{table*}
\begin{table*}[t]
\setlength{\aboverulesep}{0.3ex}
\setlength{\belowrulesep}{0.3ex}
\caption{\textbf{All occlusion-fidelity metrics on AqSolDB.}
Cells report mean $\pm$ sample standard deviation over five seeds.
Best five-seed means are bold and second-best are underlined.}
\label{tab:appendix-all-metrics-aqsoldb}
\centering
\scriptsize
\setlength{\tabcolsep}{2.4pt}
\renewcommand{\arraystretch}{1.50}
\begin{adjustbox}{max width=\textwidth}
\begin{tabular}{lccccccc}
\toprule
Atom attribution
& $\Delta\mathrm{Fid}\,\uparrow$
& $\mathrm{Fid}^{\downarrow}\,\uparrow$
& \makecell{Top decrease\\rate (\%) $\uparrow$}
& \makecell{Bottom non-decrease\\rate (\%) $\uparrow$}
& \makecell{Selectivity \\ rate (\%) $\uparrow$}
& \makecell{Strong directional \\ rate (\%) $\uparrow$}
& \makecell{Mean\\direction $\uparrow$} \\
\midrule
Random
& $-0.008 \pm 0.009$
& $-0.037 \pm 0.050$
& $50.6 \pm 5.2$
& $48.0 \pm 4.4$
& $49.4 \pm 1.2$
& $24.0 \pm 1.0$
& $-0.012 \pm 0.024$ \\

Degree
& $0.261 \pm 0.202$
& $0.001 \pm 0.193$
& $69.9 \pm 11.2$
& $88.7 \pm 2.8$
& $79.4 \pm 10.9$
& $65.0 \pm 9.8$
& $0.589 \pm 0.218$ \\

Saliency
& $\underline{0.296 \pm 0.035}$
& $\mathbf{0.151 \pm 0.039}$
& $\mathbf{86.1 \pm 4.4}$
& $83.1 \pm 2.9$
& $\mathbf{89.5 \pm 4.0}$
& $\underline{72.1 \pm 3.7}$
& $\mathbf{0.791 \pm 0.079}$ \\

GNNExplainer
& $0.026 \pm 0.010$
& $-0.022 \pm 0.052$
& $55.2 \pm 5.5$
& $52.6 \pm 4.6$
& $55.2 \pm 1.8$
& $28.4 \pm 0.9$
& $0.103 \pm 0.037$ \\

Yang \& Li (aleatoric)
& $0.025 \pm 0.043$
& $-0.178 \pm 0.112$
& $18.4 \pm 13.0$
& $\mathbf{96.2 \pm 2.3}$
& $57.4 \pm 12.5$
& $16.9 \pm 11.7$
& $0.147 \pm 0.251$ \\

Yang \& Li (epistemic)
& $-0.043 \pm 0.056$
& $-0.092 \pm 0.070$
& $32.7 \pm 14.4$
& $61.6 \pm 10.7$
& $42.1 \pm 12.1$
& $14.8 \pm 5.8$
& $-0.159 \pm 0.242$ \\

Yang \& Li (total)
& $-0.015 \pm 0.043$
& $-0.185 \pm 0.100$
& $14.9 \pm 10.0$
& $\underline{91.6 \pm 4.2}$
& $47.1 \pm 12.1$
& $12.0 \pm 7.5$
& $-0.057 \pm 0.241$ \\

AUINet
& $-0.028 \pm 0.018$
& $0.009 \pm 0.015$
& $61.1 \pm 12.1$
& $8.1 \pm 2.3$
& $37.3 \pm 12.1$
& $6.1 \pm 2.5$
& $-0.255 \pm 0.243$ \\

\midrule
MUG
& $\mathbf{0.304 \pm 0.061}$
& $\underline{0.151 \pm 0.064}$
& $\underline{84.5 \pm 6.0}$
& $89.6 \pm 1.9$
& $\underline{88.8 \pm 6.1}$
& $\mathbf{76.0 \pm 5.2}$
& $\underline{0.776 \pm 0.121}$ \\

\bottomrule
\end{tabular}
\end{adjustbox}
\end{table*}
\begin{table*}[t]
\setlength{\aboverulesep}{0.3ex}
\setlength{\belowrulesep}{0.3ex}
\caption{\textbf{All occlusion-fidelity metrics on BBBP.}
Cells report mean $\pm$ sample standard deviation over five seeds.
Best five-seed means are bold and second-best are underlined.}
\label{tab:appendix-all-metrics-bbbp}
\centering
\scriptsize
\setlength{\tabcolsep}{2.4pt}
\renewcommand{\arraystretch}{1.50}
\begin{adjustbox}{max width=\textwidth}
\begin{tabular}{lccccccc}
\toprule
Atom attribution
& $\Delta\mathrm{Fid}\,\uparrow$
& $\mathrm{Fid}^{\downarrow}\,\uparrow$
& \makecell{Top decrease\\rate (\%) $\uparrow$}
& \makecell{Bottom non-decrease\\rate (\%) $\uparrow$}
& \makecell{Selectivity \\ rate (\%) $\uparrow$}
& \makecell{Strong directional \\ rate (\%) $\uparrow$}
& \makecell{Mean\\direction $\uparrow$} \\
\midrule
Random
& $0.005 \pm 0.013$
& $-0.003 \pm 0.029$
& $62.2 \pm 5.6$
& $38.3 \pm 3.7$
& $51.8 \pm 1.9$
& $19.9 \pm 2.2$
& $0.035 \pm 0.038$ \\

Degree
& $0.082 \pm 0.048$
& $0.019 \pm 0.050$
& $67.7 \pm 7.3$
& $\mathbf{57.2 \pm 2.5}$
& $65.6 \pm 3.3$
& $38.5 \pm 2.4$
& $0.311 \pm 0.066$ \\

Saliency
& $\mathbf{0.179 \pm 0.015}$
& $\underline{0.108 \pm 0.016}$
& $\underline{84.1 \pm 3.8}$
& $\mathbf{57.2 \pm 5.5}$
& $\underline{84.7 \pm 1.8}$
& $\mathbf{48.3 \pm 3.7}$
& $\underline{0.695 \pm 0.036}$ \\

GNNExplainer
& $0.023 \pm 0.011$
& $0.009 \pm 0.026$
& $65.1 \pm 6.2$
& $41.3 \pm 5.5$
& $52.9 \pm 3.2$
& $24.4 \pm 2.4$
& $0.057 \pm 0.064$ \\

Yang \& Li (aleatoric)
& --
& --
& --
& --
& --
& --
& -- \\

Yang \& Li (epistemic)
& --
& --
& --
& --
& --
& --
& -- \\

Yang \& Li (total)
& --
& --
& --
& --
& --
& --
& -- \\

AUINet
& $0.035 \pm 0.006$
& $0.070 \pm 0.008$
& $\mathbf{100.0 \pm 0.0}$
& $0.0 \pm 0.0$
& $\mathbf{92.6 \pm 1.7}$
& $0.0 \pm 0.0$
& $\mathbf{0.853 \pm 0.034}$ \\

\midrule
MUG
& $\underline{0.175 \pm 0.013}$
& $\mathbf{0.121 \pm 0.027}$
& $82.4 \pm 4.3$
& $\underline{53.9 \pm 9.1}$
& $82.8 \pm 2.1$
& $\underline{44.5 \pm 6.4}$
& $0.655 \pm 0.041$ \\

\bottomrule
\end{tabular}
\end{adjustbox}
\end{table*}
\begin{table*}[t]
\setlength{\aboverulesep}{0.3ex}
\setlength{\belowrulesep}{0.3ex}
\caption{\textbf{All occlusion-fidelity metrics on Tox21.}
Cells report mean $\pm$ sample standard deviation over five seeds.
Best five-seed means are bold and second-best are underlined.}
\label{tab:appendix-all-metrics-tox21}
\centering
\scriptsize
\setlength{\tabcolsep}{2.4pt}
\renewcommand{\arraystretch}{1.50}
\begin{adjustbox}{max width=\textwidth}
\begin{tabular}{lccccccc}
\toprule
Atom attribution
& $\Delta\mathrm{Fid}\,\uparrow$
& $\mathrm{Fid}^{\downarrow}\,\uparrow$
& \makecell{Top decrease\\rate (\%) $\uparrow$}
& \makecell{Bottom non-decrease\\rate (\%) $\uparrow$}
& \makecell{Selectivity \\ rate (\%) $\uparrow$}
& \makecell{Strong directional \\ rate (\%) $\uparrow$}
& \makecell{Mean\\direction $\uparrow$} \\
\midrule
Random
& $0.006 \pm 0.003$
& $-0.025 \pm 0.019$
& $53.7 \pm 3.2$
& $47.0 \pm 2.7$
& $50.9 \pm 1.0$
& $22.7 \pm 1.2$
& $0.017 \pm 0.020$ \\

Degree
& $\mathbf{0.332 \pm 0.110}$
& $0.092 \pm 0.021$
& $67.3 \pm 3.5$
& $69.7 \pm 7.9$
& $71.8 \pm 6.1$
& $49.6 \pm 7.3$
& $0.436 \pm 0.121$ \\

Saliency
& $0.216 \pm 0.046$
& $\mathbf{0.133 \pm 0.015}$
& $\mathbf{80.4 \pm 2.6}$
& $\underline{70.1 \pm 6.6}$
& $\underline{84.3 \pm 2.7}$
& $\underline{56.2 \pm 4.9}$
& $\underline{0.686 \pm 0.054}$ \\

GNNExplainer
& $0.014 \pm 0.020$
& $-0.019 \pm 0.004$
& $54.2 \pm 1.7$
& $48.4 \pm 2.6$
& $51.6 \pm 2.9$
& $24.1 \pm 1.0$
& $0.033 \pm 0.057$ \\

Yang \& Li (aleatoric)
& --
& --
& --
& --
& --
& --
& -- \\

Yang \& Li (epistemic)
& --
& --
& --
& --
& --
& --
& -- \\

Yang \& Li (total)
& --
& --
& --
& --
& --
& --
& -- \\

AUINet
& $-0.030 \pm 0.026$
& $0.017 \pm 0.021$
& $65.0 \pm 27.9$
& $1.8 \pm 1.4$
& $28.6 \pm 17.6$
& $1.3 \pm 1.0$
& $-0.428 \pm 0.351$ \\

\midrule
MUG
& $\underline{0.221 \pm 0.043}$
& $\underline{0.120 \pm 0.025}$
& $\underline{79.9 \pm 3.0}$
& $\mathbf{79.6 \pm 3.8}$
& $\mathbf{84.8 \pm 2.5}$
& $\mathbf{63.7 \pm 4.0}$
& $\mathbf{0.697 \pm 0.050}$ \\

\bottomrule
\end{tabular}
\end{adjustbox}
\end{table*}
\begin{table*}[t]
\setlength{\aboverulesep}{0.3ex}
\setlength{\belowrulesep}{0.3ex}
\caption{\textbf{All occlusion-fidelity metrics on CYP3A4.}
Cells report mean $\pm$ sample standard deviation over five seeds.
Best five-seed means are bold and second-best are underlined.}
\label{tab:appendix-all-metrics-cyp3a4}
\centering
\scriptsize
\setlength{\tabcolsep}{2.4pt}
\renewcommand{\arraystretch}{1.50}
\begin{adjustbox}{max width=\textwidth}
\begin{tabular}{lccccccc}
\toprule
Atom attribution
& $\Delta\mathrm{Fid}\,\uparrow$
& $\mathrm{Fid}^{\downarrow}\,\uparrow$
& \makecell{Top decrease\\rate (\%) $\uparrow$}
& \makecell{Bottom non-decrease\\rate (\%) $\uparrow$}
& \makecell{Selectivity \\ rate (\%) $\uparrow$}
& \makecell{Strong directional \\ rate (\%) $\uparrow$}
& \makecell{Mean\\direction $\uparrow$} \\
\midrule
Random
& $0.001 \pm 0.007$
& $-0.070 \pm 0.028$
& $43.8 \pm 2.9$
& $56.5 \pm 3.1$
& $49.5 \pm 0.8$
& $22.5 \pm 1.1$
& $-0.011 \pm 0.017$ \\

Degree
& $-0.241 \pm 0.103$
& $-0.346 \pm 0.109$
& $22.5 \pm 7.5$
& $71.4 \pm 5.1$
& $34.5 \pm 8.1$
& $12.9 \pm 4.3$
& $-0.309 \pm 0.162$ \\

Saliency
& $\underline{0.110 \pm 0.019}$
& $\mathbf{0.068 \pm 0.025}$
& $\mathbf{76.1 \pm 3.7}$
& $\underline{76.7 \pm 5.6}$
& $\mathbf{80.8 \pm 2.1}$
& $\underline{57.5 \pm 3.0}$
& $\mathbf{0.617 \pm 0.043}$ \\

GNNExplainer
& $0.013 \pm 0.007$
& $-0.064 \pm 0.029$
& $45.0 \pm 3.5$
& $57.7 \pm 3.3$
& $51.7 \pm 1.1$
& $24.0 \pm 0.6$
& $0.034 \pm 0.022$ \\

Yang \& Li (aleatoric)
& --
& --
& --
& --
& --
& --
& -- \\

Yang \& Li (epistemic)
& --
& --
& --
& --
& --
& --
& -- \\

Yang \& Li (total)
& --
& --
& --
& --
& --
& --
& -- \\

AUINet
& $-0.023 \pm 0.011$
& $0.012 \pm 0.009$
& $66.8 \pm 14.7$
& $1.4 \pm 2.1$
& $27.2 \pm 13.6$
& $1.0 \pm 1.6$
& $-0.456 \pm 0.272$ \\

\midrule
MUG
& $\mathbf{0.119 \pm 0.027}$
& $\underline{0.063 \pm 0.036}$
& $\underline{75.7 \pm 2.9}$
& $\mathbf{83.6 \pm 3.9}$
& $\underline{79.1 \pm 2.7}$
& $\mathbf{63.0 \pm 2.6}$
& $\underline{0.583 \pm 0.055}$ \\

\bottomrule
\end{tabular}
\end{adjustbox}
\end{table*}

\clearpage
\subsection{Details of Prediction and Uncertainty Attribution}
\label{app:distinct}
\subsubsection{Attribution comparison and fidelity metrics}
\label{app:distinct-metrics}

We compare prediction and uncertainty attribution separately for each molecule. Let $\mathbf{a}^{\mathrm{Pred}}_i$ and
$\mathbf{a}^{\mathrm{MUG}}_i$ denote the atom-level prediction and uncertainty attribution vectors for molecule $i$. Their agreement is measured using the Spearman correlation between absolute attribution values:
\begin{equation}
\rho_i =
\rho_{\mathrm{Spearman}}
\left(
    \left|\mathbf{a}^{\mathrm{Pred}}_i\right|,
    \left|\mathbf{a}^{\mathrm{MUG}}_i\right|
\right).
\end{equation}

Absolute values are used because attribution signs refer to different model
outputs and are therefore not directly comparable. We additionally measure
whether the most important atom sets of the two methods are disjoint:
\begin{equation}
D_i =
\mathbb{I}
\left[
    T_i^{\mathrm{Pred}}
    \cap
    T_i^{\mathrm{MUG}}
    =
    \varnothing
\right],
\end{equation}
where $T_i^{\mathrm{Pred}}$ and $T_i^{\mathrm{MUG}}$ contain the atoms with
the largest absolute attribution, including ties. Thus, $D_i=1$ indicates that prediction and uncertainty attribution select different top atoms.

For prediction fidelity, atoms are ranked by absolute attribution. We mask the $k=\lceil0.1M_i\rceil$ most and least important atoms separately and measure the corresponding absolute changes in the predictive mean:
\begin{equation}
D^{\mathrm{top}}_i =
\left|
    \mu_i-\mu_i^{\mathrm{top}}
\right|,
\qquad
D^{\mathrm{bottom}}_i =
\left|
    \mu_i-\mu_i^{\mathrm{bottom}}
\right|.
\end{equation}

Prediction fidelity is aggregated within each dataset $d$ and seed $s$ using a ratio of sums:
\begin{equation}
\Delta\mathrm{Fid}^{\mathrm{Pred}}_{d,s}
=
\frac{
    \sum_{i\in(d,s)}
    \left(
        D^{\mathrm{top}}_i-D^{\mathrm{bottom}}_i
    \right)
}{
    \sum_{i\in(d,s)}
    \left(
        |\mu_i|+\varepsilon
    \right)
}.
\end{equation}
A positive value indicates that masking highly attributed atoms changes the predictive mean more strongly than masking atoms with low attribution. Unlike uncertainty fidelity, prediction fidelity is aggregated using a ratio of sums. This prevents molecules with near-zero predictive means from producing disproportionately large normalized scores and dominating the dataset-level result. The same instability was substantially less pronounced for uncertainty fidelity because the predictive standard deviation is non-negative and near-zero denominators had little influence on the aggregate results.

\subsubsection{Dataset-level results}
\label{app:distinct-datasets}

Tables~\ref{tab:distinct-ranking-datasets}, \ref{tab:distinct-prediction-fidelity-datasets}, and \ref{tab:distinct-uncertainty-fidelity-datasets} report results separately for each dataset. Dataset-level values are means $\pm$ standard deviations over five seeds. The macro-average is computed by first averaging the six datasets within each seed and then reporting the mean and standard deviation over seeds.

\begin{table*}[t]
\centering
\small
\setlength{\tabcolsep}{5pt}
\caption{
\textbf{Dataset-level agreement between prediction and uncertainty attribution.}
Each Grad$\times$Input variant is compared with final-layer MUG($\sigma^2$). Spearman correlation is calculated between absolute atom-importance rankings. Top disagreement is the fraction of molecules for which the highest-importance atom sets are disjoint. Dataset-level values are mean $\pm$ standard deviation over five seeds.
}
\label{tab:distinct-ranking-datasets}
\begin{tabular}{lcccc}
\toprule
& \multicolumn{2}{c}{Grad$\times$Input, final layer}
& \multicolumn{2}{c}{Grad$\times$Input, input layer} \\
\cmidrule(lr){2-3}
\cmidrule(lr){4-5}
Dataset
& Mean $\rho$ $\downarrow$
& Disagreement $\uparrow$
& Mean $\rho$ $\downarrow$
& Disagreement $\uparrow$ \\
\midrule
AqSolDB
& $0.614 \pm 0.019$ & $(71.7 \pm 2.9)\%$
& $0.381 \pm 0.020$ & $(81.0 \pm 3.4)\%$ \\
BBBP
& $0.190 \pm 0.047$ & $(72.6 \pm 2.4)\%$
& $0.268 \pm 0.022$ & $(78.2 \pm 1.4)\%$ \\
CYP3A4
& $0.506 \pm 0.030$ & $(73.7 \pm 3.2)\%$
& $0.371 \pm 0.029$ & $(79.9 \pm 1.9)\%$ \\
Caco2
& $0.869 \pm 0.021$ & $(56.7 \pm 2.4)\%$
& $0.630 \pm 0.051$ & $(82.3 \pm 3.6)\%$ \\
Lipophilicity
& $0.038 \pm 0.127$ & $(71.5 \pm 2.8)\%$
& $0.337 \pm 0.037$ & $(75.2 \pm 4.4)\%$ \\
Tox21
& $0.201 \pm 0.107$ & $(78.8 \pm 5.4)\%$
& $0.271 \pm 0.024$ & $(84.8 \pm 2.1)\%$ \\
\midrule
Macro-average
& $\mathbf{0.403 \pm 0.024}$
& $\mathbf{(70.8 \pm 0.6)\%}$
& $\mathbf{0.376 \pm 0.012}$
& $\mathbf{(80.2 \pm 1.2)\%}$ \\
\bottomrule
\end{tabular}
\end{table*}

\begin{table*}[t]
\centering
\small
\setlength{\tabcolsep}{6pt}
\caption{
\textbf{Dataset-level prediction fidelity.}
Atoms are ranked by absolute attribution. Positive values indicate that masking highly attributed atoms changes the predictive mean more strongly than masking atoms with low attribution. Dataset-level values are reported as mean $\pm$ standard deviation over five seeds.
}
\label{tab:distinct-prediction-fidelity-datasets}
\begin{tabular}{lccc}
\toprule
Dataset
& Grad$\times$Input($\mu$), final
& Grad$\times$Input($\mu$), input
& MUG($\sigma^2$), final \\
\midrule
AqSolDB
& $+0.183 \pm 0.032$
& $+0.404 \pm 0.036$
& $+0.114 \pm 0.040$ \\
BBBP
& $+0.367 \pm 0.047$
& $+0.535 \pm 0.042$
& $+0.228 \pm 0.027$ \\
CYP3A4
& $+0.487 \pm 0.039$
& $+0.634 \pm 0.094$
& $+0.408 \pm 0.112$ \\
Caco2
& $+0.109 \pm 0.015$
& $+0.137 \pm 0.019$
& $+0.100 \pm 0.012$ \\
Lipophilicity
& $+0.213 \pm 0.007$
& $+0.302 \pm 0.028$
& $+0.215 \pm 0.021$ \\
Tox21
& $+0.198 \pm 0.039$
& $+0.486 \pm 0.096$
& $+0.190 \pm 0.023$ \\
\midrule
Macro-average
& $+0.259 \pm 0.005$
& $\mathbf{+0.417 \pm 0.023}$
& $+0.209 \pm 0.025$ \\
\bottomrule
\end{tabular}
\end{table*}

\begin{table*}[t]
\centering
\small
\setlength{\tabcolsep}{6pt}
\caption{
\textbf{Dataset-level uncertainty fidelity.}
Atoms are ranked using signed attribution scores. For each molecule, $\Delta\mathrm{Fid}_{\sigma}$ compares the predictive standard deviation after masking the lowest- and highest-ranked atoms, normalized by the baseline predictive standard deviation. Positive values indicate that masking atoms with high uncertainty attribution reduces predictive uncertainty more strongly than masking bottom-ranked atoms. Dataset-level values are reported as mean $\pm$ standard deviation over five seeds.
}
\label{tab:distinct-uncertainty-fidelity-datasets}
\begin{tabular}{lccc}
\toprule
Dataset
& Grad$\times$Input($\mu$), final
& Grad$\times$Input($\mu$), input
& MUG($\sigma^2$), final \\
\midrule
AqSolDB
& $-0.285 \pm 0.026$
& $-0.386 \pm 0.038$
& $+0.306 \pm 0.059$ \\
BBBP
& $-0.040 \pm 0.038$
& $+0.034 \pm 0.048$
& $+0.173 \pm 0.013$ \\
CYP3A4
& $+0.059 \pm 0.024$
& $+0.431 \pm 0.164$
& $+0.115 \pm 0.027$ \\
Caco2
& $-0.203 \pm 0.062$
& $-0.252 \pm 0.045$
& $+0.192 \pm 0.048$ \\
Lipophilicity
& $-0.091 \pm 0.024$
& $-0.241 \pm 0.039$
& $+0.188 \pm 0.020$ \\
Tox21
& $-0.042 \pm 0.031$
& $-0.040 \pm 0.063$
& $+0.222 \pm 0.043$ \\
\midrule
Macro-average
& $-0.100 \pm 0.015$
& $-0.075 \pm 0.029$
& $\mathbf{+0.199 \pm 0.026}$ \\
\bottomrule
\end{tabular}
\end{table*}

\clearpage
\subsection{Details of MUG Highlights Training-Unseen Substructures}
\label{app:seenvsunseen}

\begin{table*}[t]
\centering
\caption{\textbf{Unseen molecular fragments receive larger MUG attributions.} Test molecules are decomposed into BRICS fragments and classified as seen when the exact canonical fragment occurs in the training set and unseen otherwise. Atom counts are medians across fragment occurrences. Attributions are reported as mean $\pm$ std across five seeds.}
\label{tab:brics-seen-unseen-across-seeds_app}
\small

\begin{tabular}{llccc}
\toprule
Dataset
& Group
& Median atoms
& \shortstack{Mean MUG ($\times 10^{-4}$)}
& \shortstack{Mean MUG / atom ($\times 10^{-5}$)} \\
\midrule

\multirow{2}{*}{BBBP}
& Seen   & $3$  & $0.697 \pm 0.112$ & $1.789 \pm 0.324$ \\
& Unseen & $10$ & $4.594 \pm 0.901$ & $8.213 \pm 1.643$ \\
\addlinespace

\multirow{2}{*}{CYP3A4}
& Seen   & $3$  & $0.986 \pm 0.242$ & $2.475 \pm 0.582$ \\
& Unseen & $13$ & $3.948 \pm 0.968$ & $3.661 \pm 0.953$ \\
\addlinespace

\multirow{2}{*}{Caco2}
& Seen   & $3$  & $0.104 \pm 0.004$ & $0.229 \pm 0.007$ \\
& Unseen & $15$ & $0.453 \pm 0.022$ & $0.298 \pm 0.015$ \\
\addlinespace

\multirow{2}{*}{Lipophilicity}
& Seen   & $4$  & $0.192 \pm 0.018$ & $0.490 \pm 0.057$ \\
& Unseen & $11$ & $0.711 \pm 0.060$ & $0.717 \pm 0.065$ \\
\addlinespace

\multirow{2}{*}{AqSolDB}
& Seen   & $3$  & $0.169 \pm 0.015$ & $0.431 \pm 0.026$ \\
& Unseen & $12$ & $0.964 \pm 0.140$ & $0.709 \pm 0.098$ \\
\addlinespace

\multirow{2}{*}{Tox21}
& Seen   & $3$  & $0.474 \pm 0.071$ & $1.074 \pm 0.158$ \\
& Unseen & $11$ & $2.777 \pm 0.518$ & $2.603 \pm 0.538$ \\

\bottomrule
\end{tabular}
\end{table*}

\begin{table*}[t]
\centering
\caption{\textbf{Unseen molecular fragments receive larger MUG attributions.} BRICS fragment statistics for exact seen, similar seen, and unseen
test fragments at a Tanimoto similarity threshold of $0.7$.
Attributions are reported as mean $\pm$ std across five seeds.}
\label{tab:brics-exact-similar-unseen-across-seeds}
\small
\begin{tabular}{llccc}
\toprule
Dataset
& Group
& Median atoms
& \shortstack{Mean MUG ($\times 10^{-4}$)}
& \shortstack{Mean MUG / atom ($\times 10^{-5}$)} \\
\midrule

\multirow{3}{*}{BBBP}
& Exact seen   & $3$  & $0.697 \pm 0.112$ & $1.789 \pm 0.324$ \\
& Similar seen & $11$ & $1.701 \pm 0.149$ & $1.330 \pm 0.153$ \\
& Unseen       & $10$ & $4.884 \pm 0.977$ & $8.901 \pm 1.794$ \\
\addlinespace

\multirow{3}{*}{CYP3A4}
& Exact seen   & $3$  & $0.986 \pm 0.242$ & $2.475 \pm 0.582$ \\
& Similar seen & $13$ & $4.456 \pm 1.430$ & $5.896 \pm 2.581$ \\
& Unseen       & $13$ & $3.887 \pm 0.925$ & $3.392 \pm 0.812$ \\
\addlinespace

\multirow{3}{*}{Caco2}
& Exact seen   & $3$    & $0.104 \pm 0.004$ & $0.229 \pm 0.007$ \\
& Similar seen & $9$    & $0.316 \pm 0.023$ & $0.336 \pm 0.035$ \\
& Unseen       & $16.5$ & $0.464 \pm 0.023$ & $0.295 \pm 0.014$ \\
\addlinespace

\multirow{3}{*}{Lipophilicity}
& Exact seen   & $4$  & $0.192 \pm 0.018$ & $0.490 \pm 0.057$ \\
& Similar seen & $10$ & $0.516 \pm 0.044$ & $0.555 \pm 0.044$ \\
& Unseen       & $11$ & $0.745 \pm 0.064$ & $0.745 \pm 0.070$ \\
\addlinespace

\multirow{3}{*}{AqSolDB}
& Exact seen   & $3$  & $0.169 \pm 0.015$ & $0.431 \pm 0.026$ \\
& Similar seen & $10$ & $0.777 \pm 0.129$ & $0.609 \pm 0.108$ \\
& Unseen       & $12$ & $0.987 \pm 0.141$ & $0.721 \pm 0.097$ \\
\addlinespace

\multirow{3}{*}{Tox21}
& Exact seen   & $3$  & $0.474 \pm 0.071$ & $1.074 \pm 0.158$ \\
& Similar seen & $8$  & $1.620 \pm 0.249$ & $2.023 \pm 0.276$ \\
& Unseen       & $11$ & $2.904 \pm 0.550$ & $2.667 \pm 0.568$ \\

\bottomrule
\end{tabular}
\end{table*}

Dataset-level results are provided in Table~\ref{tab:brics-seen-unseen-across-seeds_app}. Table~\ref{tab:brics-exact-similar-unseen-across-seeds} presents a more detailed analysis that introduces an additional category, \emph{similar seen}, comprising fragments that do not occur exactly in the training set but have a Tanimoto similarity of at least $0.7$ to a training fragment. For the non-normalized scores, we observe the ordering \emph{exact seen $<$ similar seen $<$ unseen} in five of the six datasets. This result supports the hypothesis that the model assigns higher uncertainty contributions to less familiar structures. For the atom-normalized scores, however, this ordering does not hold in three datasets. In BBB Martins, similar-seen fragments receive lower attributions than exact-seen fragments, whereas in CYP3A4 Veith and Caco2 Wang, unseen fragments receive lower attributions than similar-seen fragments.

\clearpage
\subsection{Details Of Scope And Limits Of The Completeness Guarantee}
\label{app:scope}

Table~\ref{tab:ablations} empirically delineates the scope of Theorem~\ref{thm:completeness}. Homogeneous readouts and heads yield small residuals of \(10^{-6}\)–\(10^{-5}\), consistent with finite-precision numerical error, whereas attention pooling, biased ReLU heads, input-level attribution, independently biased ensemble members, and probability-space targets violate the theorem's assumptions and produce substantially larger residuals. By contrast, changing the ensemble size or variance normalization does not affect completeness. These results also emphasize that completeness and occlusion fidelity are distinct properties: a method may rank influential atoms effectively even when its attributions do not form an exact decomposition of predictive variance.

\begin{table}[h]
\caption{\textbf{Ablations with a GCN backbone.}
Results are averaged over the six tasks, except for the probability target,
which is evaluated over the three classification tasks.
Rows marked $\dagger$ are those where
Theorem~\ref{thm:completeness} \emph{predicts} a nonzero residual;
every other row should sit at numerical precision.}
\label{tab:ablations}
\centering
\small
\begin{tabular}{llcc}
\toprule
Ablation & Setting & Residual $\downarrow$ & $\Delta\mathrm{Fid}\uparrow$ \\
\midrule
\multirow{4}{*}{Readout $\rho$ (A1)}
& mean pool
& $1.26\times10^{-5}$ & $0.158$ \\
& sum pool
& $4.62\times10^{-6}$ & $0.122$ \\
& max pool
& $1.08\times10^{-5}$ & $0.098$ \\
& attention pool$^\dagger$
& $2.96\times10^{-1}$ & $0.022$ \\
\midrule
\multirow{3}{*}{Head $\psi$ (A2)}
& linear
& $1.27\times10^{-5}$ & $0.158$ \\
& bias-free ReLU MLP
& $1.24\times10^{-5}$ & $0.286$ \\
& ReLU MLP with biases$^\dagger$
& $6.60\times10^{-2}$ & $0.305$ \\
\midrule
\multirow{2}{*}{Attribution layer}
& last GCN layer
& $1.26\times10^{-5}$ & $0.158$ \\
& input $\times$ gradient$^\dagger$
& $1.96\times10^{-1}$ & $0.316$ \\
\midrule
\multirow{4}{*}{Ensemble size $T$}
& $T=5$
& $9.90\times10^{-6}$ & $0.073$ \\
& $T=10$
& $8.76\times10^{-6}$ & $0.112$ \\
& $T=30$
& $1.25\times10^{-5}$ & $0.158$ \\
& $T=100$
& $8.10\times10^{-6}$ & $0.183$ \\
\midrule
\multirow{4}{*}{Uncertainty source (A5)}
& MC dropout (shared head)
& $1.25\times10^{-5}$ & $0.158$ \\
& deep ensemble, per-member bias$^\dagger$
& $4.85\times10^{-2}$ & $0.386$ \\
& deep ensemble, tied bias
& $5.39\times10^{-5}$ & $0.402$ \\
& deep ensemble, bias-free head
& $4.46\times10^{-5}$ & $0.402$ \\
\midrule
\multirow{2}{*}{Variance normalization}
& $\nicefrac{1}{(T-1)}$
& $1.30\times10^{-5}$ & $0.158$ \\
& $\nicefrac{1}{T}$
& $1.30\times10^{-5}$ & $0.158$ \\
\midrule
\multirow{2}{*}{Attribution target (classification)}
& logit
& $1.25\times10^{-5}$ & $0.158$ \\
& probability$^\dagger$
& $1.04$ & $402.781$ \\
\bottomrule
\end{tabular}
\end{table}

\clearpage
\subsection{Why the Rectified Variant Is Not Complete}
\label{app:relu}

\begin{table}[t]
\centering
\small
\caption{
\textbf{Negative attributions and completeness residuals versus
the number of MC-dropout passes.}
Results are six-task macro-averages using a GCN backbone and
scaffold splits.
Within each dataset, we compute the fraction of test atoms with
strictly negative MUG attributions and the fraction of molecules
containing at least one such atom.
For each method, we average the molecule-level completeness
residual $r(\G)$ (Eq.~\ref{eq:residual}) within each dataset,
then average equally across datasets.
Under the mean-pooling and linear-head architecture used here,
Grad-CAM (Eq.~\ref{eq:gradcam}) applied to predictive variance equals
$\mathrm{ReLU}(\mathrm{MUG})$.
}
\label{tab:negative-ablation}
\begin{tabular}{lcccc}
\toprule
$T$
& \shortstack{Negative\\atoms (\%)}
& \shortstack{Molecules with $\geq 1$\\negative atom (\%)}
& \shortstack{Mean MUG\\residual $\downarrow$}
& \shortstack{Mean Grad-CAM\\residual $\downarrow$} \\
\midrule
5
& $27.8 \pm 0.2$ & $95.5 \pm 0.2$
& $(2.66 \pm 0.30)\times10^{-5}$
& $(2.93 \pm 0.09)\times10^{-1}$ \\
10
& $19.7 \pm 0.2$ & $89.9 \pm 0.6$
& $(1.53 \pm 0.10)\times10^{-5}$
& $(9.81 \pm 0.14)\times10^{-2}$ \\
30
& $8.9 \pm 0.2$ & $69.1 \pm 1.0$
& $(1.90 \pm 0.08)\times10^{-5}$
& $(1.63 \pm 0.03)\times10^{-2}$ \\
100
& $2.5 \pm 0.1$ & $30.6 \pm 1.2$
& $(1.25 \pm 0.06)\times10^{-5}$
& $(1.56 \pm 0.11)\times10^{-3}$ \\
200
& $1.0 \pm 0.1$ & $14.5 \pm 0.7$
& $(1.24 \pm 0.07)\times10^{-5}$
& $(3.55 \pm 0.29)\times10^{-4}$ \\
500
& $0.3 \pm 0.0$ & $4.4 \pm 0.6$
& $(1.63 \pm 0.06)\times10^{-5}$
& $(5.85 \pm 0.84)\times10^{-5}$ \\
1000
& $0.1 \pm 0.0$ & $1.8 \pm 0.3$
& $(1.54 \pm 0.03)\times10^{-5}$
& $(2.62 \pm 0.22)\times10^{-5}$ \\
10000
& $0.0 \pm 0.0$ & $0.3 \pm 0.2$
& $(1.18 \pm 0.07)\times10^{-5}$
& $(1.41 \pm 0.05)\times10^{-5}$ \\
\bottomrule
\end{tabular}
\end{table}

Applying a ReLU to $E_m$ (Eq.~\ref{eq:gradcam}), as Grad-CAM does, is not without consequence here. Lemma~\ref{lem:deviation} gives $\Emug_m \propto \mathrm{Cov}_t(f_t, p^{(t)}_m)$ with $p^{(t)}_m$ atom $m$'s contribution to $f_t$, so an atom anti-correlating with the consensus receives a negative share, and clipping makes $\sum_m \mathrm{ReLU}(\Emug_m) \ne \sum_m \Emug_m$ whenever such a share is present. How often this occurs depends on $T$: few passes make the covariances noisy and negative shares common; large $T$ reduces their prevalence in our experiments. We observe negative shares in $95.50\%$ of molecules at $T{=}5$ against $0.3\%$ at $T{=}10000$ (Table~\ref{tab:negative-ablation})—rectification degrades gracefully, but does not preserve the completeness guarantee in general. Input saliency is further removed still: it norms the rectified gradient with respect to the \emph{input} features, discarding sign, collapsing channels, never multiplying by activations.

\clearpage
\subsection{Details of application: uncertainty-guided fragment library design}
\label{app:active_learning}

\subsubsection{Dataset construction and evaluation protocol}

\paragraph{Product library.}
The study uses a fixed library of acid--amine products derived from Enamine's Essential Fragment Library \citep{enamine_fragments}. Each library record contains the product SMILES and the SMILES of its two source building blocks: an acid-side fragment $A$ and an amine-side fragment $B$. The supplied product table contains 13,284 records. We canonicalize the product and building-block SMILES with RDKit and deduplicate by canonical product SMILES, retaining the first record for each product. This yields 13,176 distinct products associated with 91 distinct acid-side and 120 distinct amine-side building blocks. There are 195 distinct building-block structures in total, because 16 occur in both roles. Canonicalization preserves stereochemical information; no additional salt stripping or tautomer standardization is applied.

\paragraph{Docking targets.}
We dock the library against two structurally unrelated targets: human cyclin-dependent kinase 6 (CDK6) in complex with abemaciclib (PDB \texttt{5L2S}, X-ray diffraction, 2.27~\AA; \citealp{chen2016spectrum}), and the ST171-bound serotonin 5-HT$_{1\mathrm{A}}$ receptor--G$_\mathrm{i}$ protein complex (PDB \texttt{8PJK}, cryo-electron microscopy, 2.40~\AA; \citealp{ullrich2025serotonin}). The two pockets differ in character: a solvent-exposed ATP cleft of a soluble kinase, and a buried orthosteric site inside the helical bundle of a membrane receptor.

\paragraph{Receptor preparation.}
Both deposited structures were processed with Maestro \citep{schrodinger_maestro}, which added explicit hydrogens and removed all crystallographic waters, ions, cofactors, lipids and the co-crystallised ligand; the prepared receptors therefore contain protein atoms only. For \texttt{5L2S} we retain chain~A (residues 11--301), the single protein chain of the biological assembly. For \texttt{8PJK} we retain only the receptor chain~R and discard the G$_\mathrm{i}$ heterotrimer (chains A, B and G); chain~R comprises the two ordered segments 31--230 and 323--415 that flank the disordered third intracellular loop, each terminated with acetyl and $N$-methylamide caps so that the chain breaks do not introduce spurious charged termini.

Each prepared receptor was converted to PDBQT with \texttt{prepare\_receptor4.py} from AutoDockTools (MGLTools 1.5.7; \citealp{morris2009autodock}), which assigns AutoDock~4 atom types and Gasteiger partial charges and merges non-polar hydrogens into their parent carbons. The resulting receptors hold 2{,}571 atoms including 464 polar hydrogens for \texttt{5L2S}, and 2{,}804 atoms including 496 polar hydrogens for \texttt{8PJK}. Side chains are not sampled: the receptor is held rigid in every docking run, so a compound's score depends only on its own conformational search.

\paragraph{Search box.}
Both targets use a cubic $20\times20\times20$~\AA{} search box, centred at $(21.986,\,38.630,\,-9.235)$ for \texttt{5L2S} and $(162.258,\,170.326,\,143.499)$ for \texttt{8PJK}, in \AA{} in the coordinate frame of the prepared receptor. For \texttt{5L2S} the box encloses 51 residues spanning the ATP cleft, including the glycine-rich loop (Val16--Lys29), the catalytic Lys43, the hinge region (Phe98--Thr107) and Asp163 of the DFG motif. For \texttt{8PJK} it encloses 68 residues of the orthosteric pocket formed between transmembrane helices~3, 5, 6 and 7, including the conserved aminergic anchor Asp116, the \mbox{Cys357--Trp358--Leu359--Pro360} (CWxP) motif that carries the Trp358 toggle switch, and the aromatic cluster Phe361/Phe362. The box is thus centred on the pharmacologically relevant site in both cases, and is large enough to accommodate the full extent of the acid--amine products without restricting their placement.

\paragraph{Surrogate model and training.}
All strategies use the same three-layer GCN, with 128 hidden channels per layer. Each graph-convolution layer is followed by dropout with probability 0.2 and a ReLU activation. Global mean pooling and a linear output head produce a scalar docking-score prediction. 

At round 0 and after every acquired batch, a new model is trained from scratch on all labels in $L_r$, with a fresh optimizer and scheduler. Training uses mean squared error on docking scores in their original units, AdamW with learning rate $10^{-3}$ and weight decay $5\times10^{-4}$, batch size 32, and 50 epochs. The learning rate is halved after 30 epochs.

\paragraph{Acquisition setup.}
At round $r$, let $L_r$ denote the labelled training set and $U_r$ the remaining unlabelled acquisition pool. We sample 500 compounds uniformly without replacement from $U_r$ to form the candidate set $C_r$, then acquire a batch of 25 compounds. For a compound $G$, $\mu_r(G)$ and $\sigma_r(G)$ denote the predictive mean and sample standard deviation estimated from $T=800$ MC-dropout passes.

\subsubsection{Acquisition methods}

Lower docking scores are preferred. All methods acquire 25 distinct compounds per round.

\paragraph{Random molecules.}
Select 25 compounds uniformly without replacement from $C_r$.

\paragraph{Greedy.}
Select the 25 candidates with the lowest predictive means $\mu_r(G)$.

\paragraph{UCB.}
Select the 25 candidates with the lowest $\mu_r(G)-\sigma_r(G)$, combining favourable predictions with higher uncertainty.

\paragraph{Shared fragment-based acquisition.}
Fragment methods visit seed compounds from $C_r$ in a method-specific order and choose an acid-side ($A$) or amine-side ($B$) building block. They retrieve compounds with the same canonical building-block SMILES on that side from the full pool $U_r$. At most 200 available partners are sampled uniformly for ranking, and up to five are acquired per selected fragment. Repeated fragment keys and already selected compounds are skipped. Selection continues until the batch is full. MUG-based methods rank partners by increasing $\mu_r(G)$, whereas Random fragments ranks them randomly.

\paragraph{Random fragments.}
Visit candidates in random order, choose side $A$ or $B$ with equal probability, and select partners randomly using the shared fragment procedure.

\paragraph{MUG.}
Let $E_{r,m}(G)$ be the signed MUG attribution of atom $m$, $V(G)$ the product's atom set, and $I_F(G)$ the atoms mapped to building block $F\in\{A,B\}$. Define the normalized fragment attribution $q_{r,F}(G)$ (the empirical round-$r$ counterpart of $\hat{E}_F$ in Eq.~\ref{eq:fragment-attribution}):
\[
q_{r,F}(G)=
\frac{\sum_{m\in I_F(G)}E_{r,m}(G)}
     {\sum_{m\in V(G)}E_{r,m}(G)},
\qquad
c_r(G)=\max_{F\in\{A,B\}}q_{r,F}(G).
\]
Empty mappings are omitted from the maximum; if neither mapping is available, $c_r(G)=0$. A nonpositive denominator yields zero scores for available fragments.

Let $R_r$ denote ascending ranks among candidates, scaled to $[0,1]$. MUG visits seeds in descending order of
\[
S_r(G)=\tfrac12 R_r\!\left(-\mu_r(G)\right)
      +\tfrac12 R_r\!\left(c_r(G)\right).
\]
For each seed, it chooses the available fragment with the larger attribution and acquires partners using the shared procedure.

\paragraph{MUG (random fragment).}
Use the same seed-ranking and partner-selection rules as MUG, but choose side $A$ or $B$ with equal probability. This ablation isolates the contribution of attribution-guided fragment choice while retaining MUG-based seed ranking.

\paragraph{Additional results.}
Table~\ref{tab:docking_8pjk} reports results for \texttt{8PJK}. MUG achieves the best mean docking score and hit rate, increasing the hit rate from 42.2\% to 52.3\% compared with random fragment choice.

\begin{table}[t]
\caption{\textbf{Uncertainty-guided library design for 8PJK.}
50 initial compounds, followed by 50 rounds of 25 acquisitions. Hits score $\leq -9.913$ kcal/mol
(top 10\% of the docked library). Results are mean $\pm$ SD over five seeds. Best means are bold and second-best means are underlined.}
\label{tab:docking_8pjk}
\centering
\small
\begin{tabular}{lccc}
\toprule
Acquisition
& Avg.\ score (kcal/mol) $\downarrow$
& Best score (kcal/mol) $\downarrow$
& Hit rate $\uparrow$ \\
\midrule
Random molecules
& $-8.849 \pm 0.008$
& $-11.838 \pm 0.137$
& $0.103 \pm 0.007$ \\
Greedy
& $\underline{-9.758 \pm 0.045}$
& $\mathbf{-12.360 \pm 0.000}$
& $\underline{0.428 \pm 0.020}$ \\
UCB
& $-9.728 \pm 0.028$
& $\underline{-12.320 \pm 0.055}$
& $0.416 \pm 0.013$ \\
Random fragments
& $-8.807 \pm 0.018$
& $-11.900 \pm 0.118$
& $0.093 \pm 0.010$ \\
MUG (random fragment)
& $-9.718 \pm 0.041$
& $\mathbf{-12.360 \pm 0.000}$
& $0.422 \pm 0.012$ \\
\midrule
MUG
& $\mathbf{-9.935 \pm 0.024}$
& $\mathbf{-12.360 \pm 0.000}$
& $\mathbf{0.523 \pm 0.010}$ \\
\bottomrule
\end{tabular}
\end{table}

\begin{figure}[t]
\centering
\includegraphics[width=\linewidth]{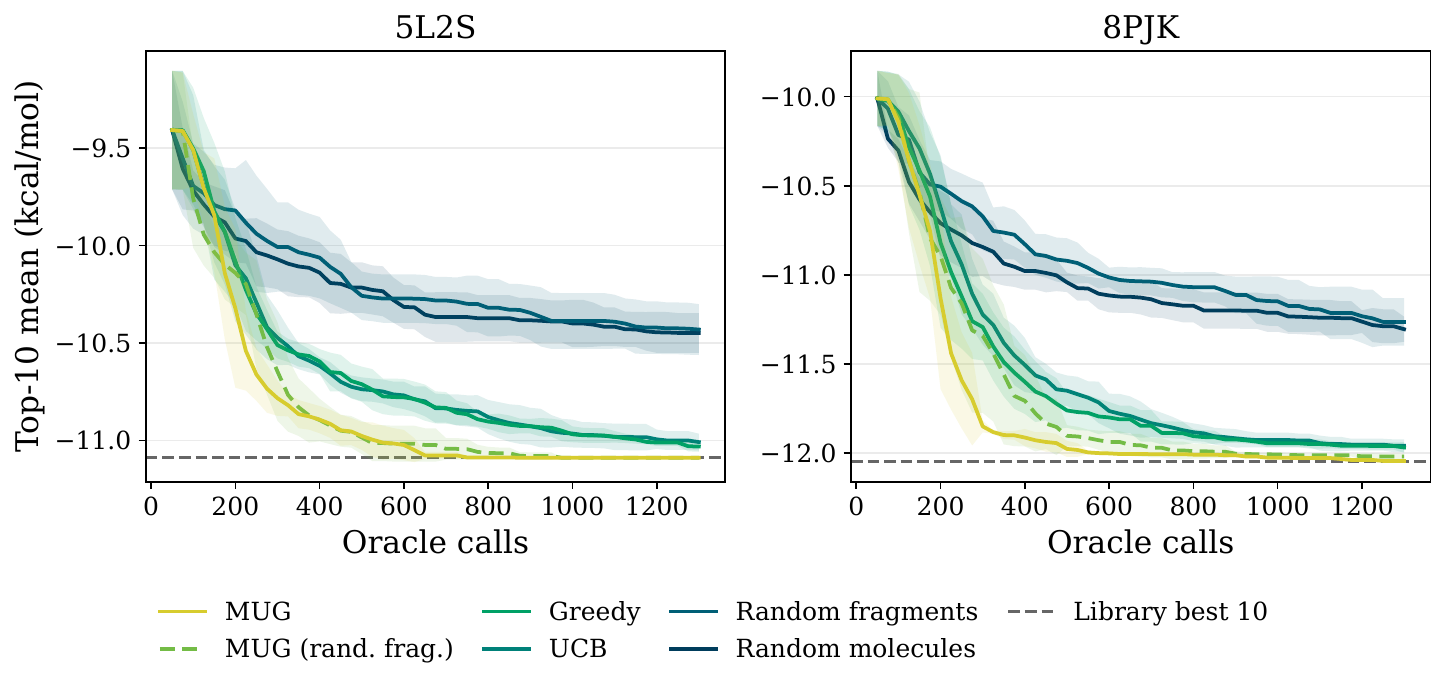}
\caption{\textbf{Mean docking score of the 10 best compounds acquired so far (lower is better).}
Mean $\pm$ SD over five seeds. The gray dashed line marks the library's top-10 mean.
MUG (rand.\ frag.) is MUG with the fragment chosen at random.}
\label{fig:al_top10_both}
\end{figure}

\begin{figure}[t]
\centering
\includegraphics[width=\linewidth]{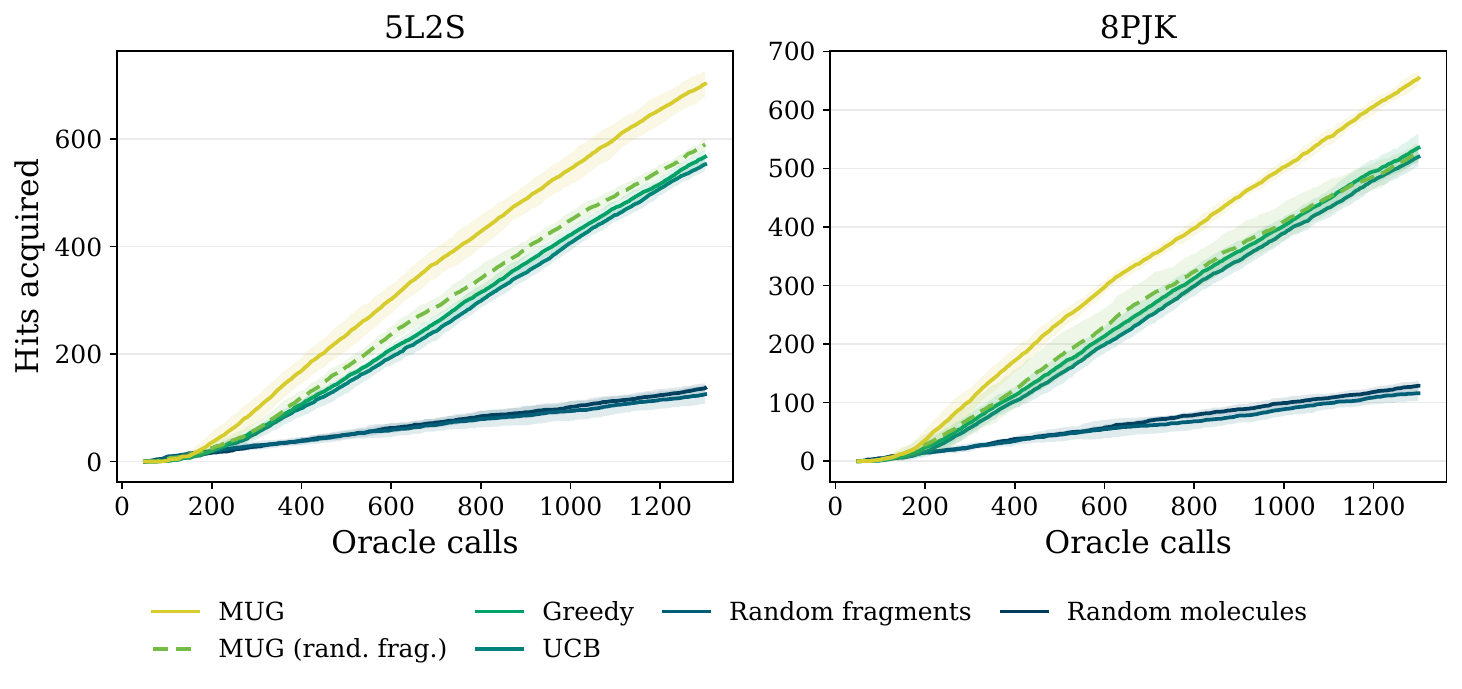}
\caption{\textbf{Cumulative number of hits acquired against oracle calls.}
Hits score at or below the top 10\% of the docked library
($-9.193$ kcal/mol for \texttt{5L2S}, $-9.913$ kcal/mol for \texttt{8PJK}).
Mean $\pm$ SD over five seeds. Dividing the endpoint by the 1{,}250 acquired compounds
recovers the hit rate in Tables~\ref{tab:docking_5l2s} and~\ref{tab:docking_8pjk}.}
\label{fig:al_hits_both}
\end{figure}

\begin{figure}[t]
\centering
\includegraphics[width=\linewidth]{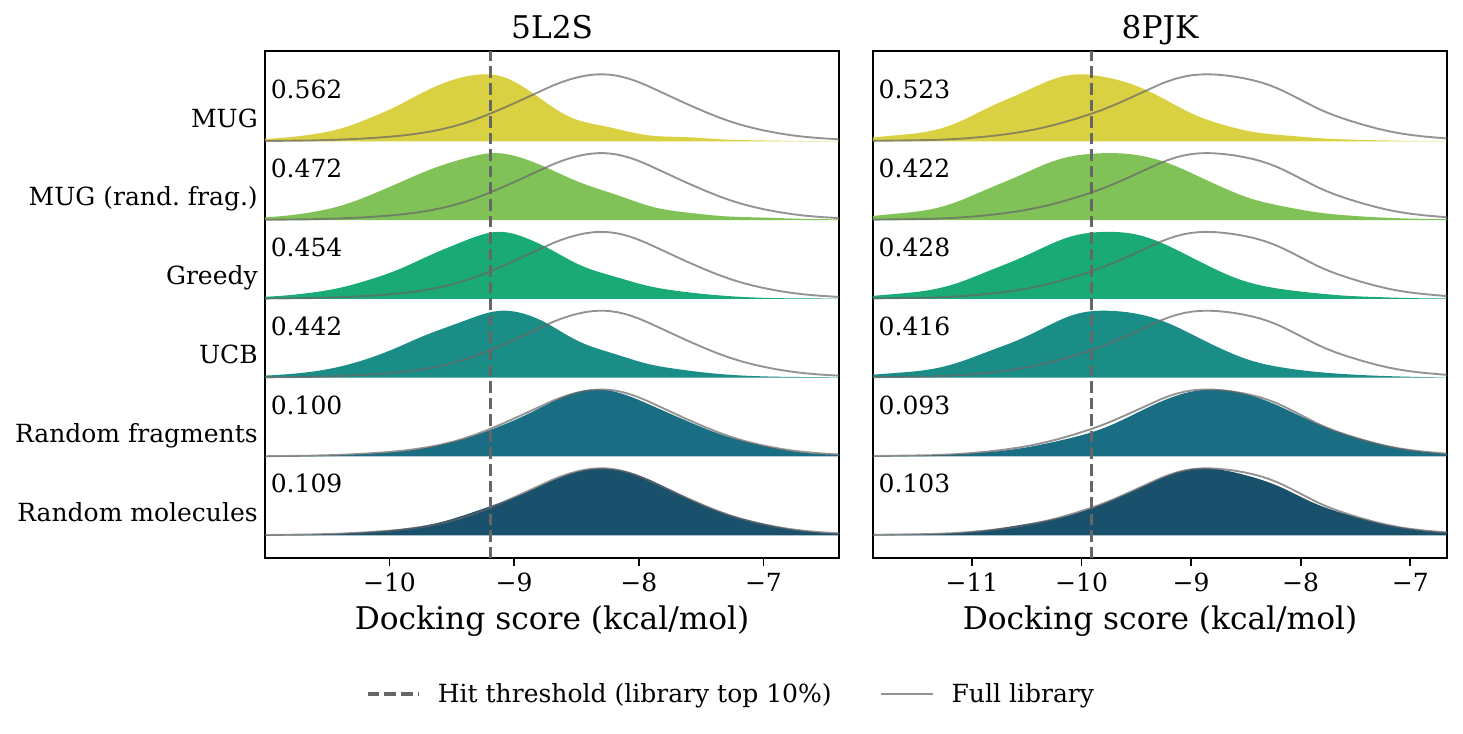}
\caption{\textbf{Docking-score distribution of the 1{,}250 acquired compounds.}
Kernel density estimates pooled over five seeds; the gray outline repeats the full docked
library and the dashed line marks the hit threshold. The number on each row is that rule's
hit rate.}
\label{fig:al_score_distribution_both}
\end{figure}

\begin{figure}[t]
\centering
\includegraphics[width=\linewidth]{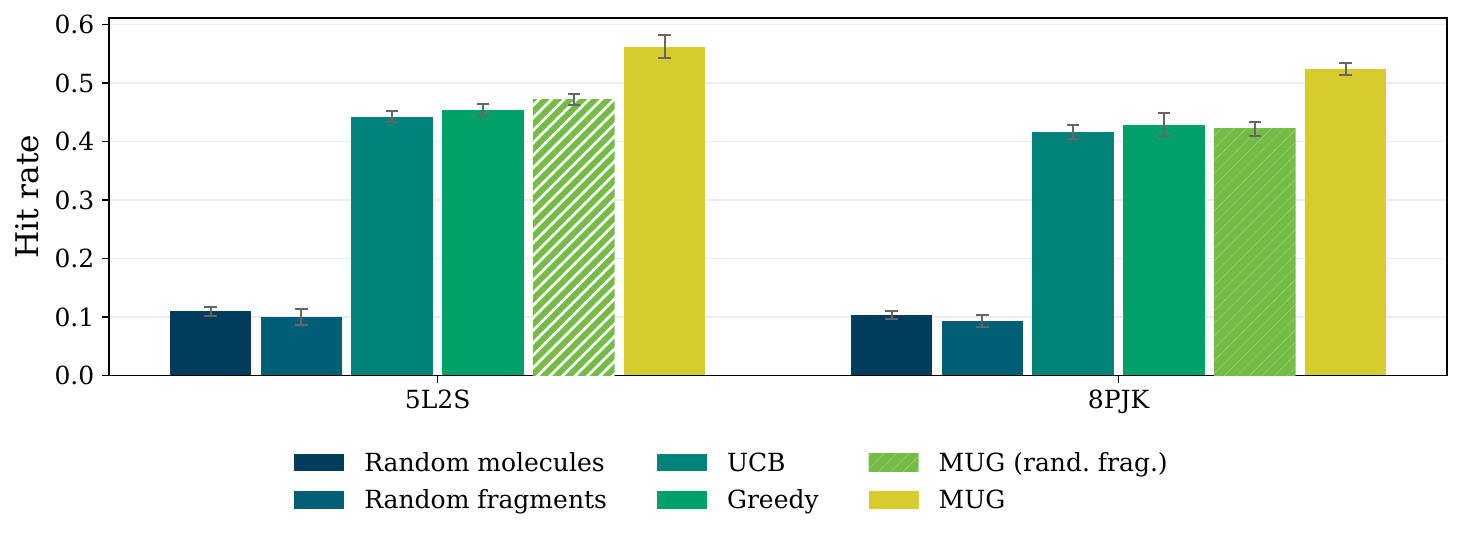}
\caption{\textbf{Hit rate by target.} The hit-rate column of
Tables~\ref{tab:docking_5l2s} and~\ref{tab:docking_8pjk} shown together;
mean $\pm$ SD over five seeds.}
\label{fig:al_hitrate_both}
\end{figure}

\begin{figure}[t]
\centering
\includegraphics[width=\linewidth]{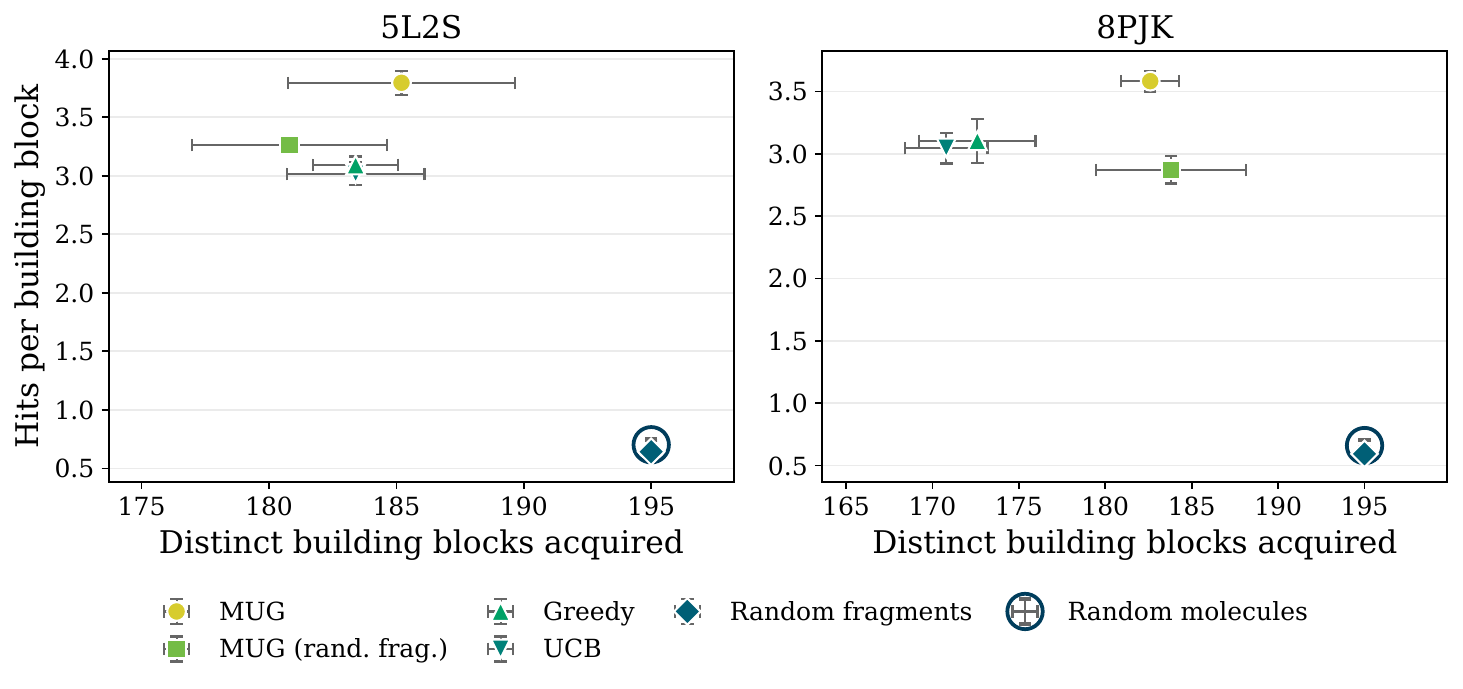}
\caption{\textbf{Fragment economy of the acquired compounds.}
Distinct acid- and amine-side building blocks present among the 1{,}250 acquired
compounds, against the number of hits obtained per building block touched. This is
defined for every rule, since each product is one acid plus one amine; the
non-fragment rules do not steer this count. Mean $\pm$ SD over five seeds. The two
random rules coincide at all 195 building blocks, so their markers are superimposed
(the hollow circle marks Random molecules).}
\label{fig:al_fragment_economy_both}
\end{figure}

\paragraph{Acquisition trajectories.}
Figures~\ref{fig:al_top10_both}--\ref{fig:al_fragment_economy_both} illustrate how the campaign endpoints reported in Tables~\ref{tab:docking_5l2s} and~\ref{tab:docking_8pjk} evolve across acquisition rounds for both target proteins (\texttt{5L2S} and \texttt{8PJK}) and all six acquisition rules.

First, Figure~\ref{fig:al_top10_both} tracks the mean docking score of the top-10 compounds discovered as a function of oracle evaluations. Across both targets, MUG reaches the overall library's top-10 benchmark significantly faster than baseline methods, matching the ground-truth top-10 mean within approximately 650 evaluations for \texttt{5L2S} and 800 evaluations for \texttt{8PJK}, whereas Greedy and UCB policies fail to attain this threshold even after the full 1{,}250 queries.

Second, Figure~\ref{fig:al_hits_both} plots the cumulative number of confirmed hits discovered throughout the campaign. MUG maintains a consistently steeper discovery trajectory from early rounds onwards, ultimately uncovering over 700 hits for \texttt{5L2S} and over 650 hits for \texttt{8PJK}.

Third, Figure~\ref{fig:al_score_distribution_both} displays kernel density estimates of docking scores across the 1{,}250 acquired compounds. Relative to random sampling and greedy selection, MUG shifts the entire score distribution leftward toward more favorable binding affinities, placing a larger density of compounds beyond the dashed hit threshold (yielding hit rates of $56.2\%$ on \texttt{5L2S} and $52.3\%$ on \texttt{8PJK}).

Fourth, Figure~\ref{fig:al_hitrate_both} summarizes overall hit rates across targets, highlighting that MUG consistently achieves the highest hit rates across structurally distinct binding pockets ($56.2\%$ on \texttt{5L2S} and $52.3\%$ on \texttt{8PJK}), outperforming Greedy ($45.4\%$ and $42.8\%$) and fragment-randomized selection ($47.2\%$ and $42.2\%$).

Finally, Figure~\ref{fig:al_fragment_economy_both} evaluates fragment economy by comparing the number of unique building blocks explored against the number of hits discovered per building block. While uniform random policies indiscriminately sample all 195 building blocks with low hit yields, MUG selectively focuses acquisitions on high-performing building blocks identified by uncertainty attributions, achieving substantially higher hit rates per building block without collapsing chemical diversity.

\end{document}